%% file: crashdefnet_whitepaper.tex
\pdfoutput=1
\documentclass[11pt,a4paper]{article}

\usepackage{subcaption}
\usepackage{amsmath}
\usepackage{xcolor}
\definecolor{darkGreen}{rgb}{0,0.5,0}
\usepackage{graphicx, booktabs}
\graphicspath{{figures/}}
\usepackage{tikz}
\usetikzlibrary{arrows.meta,positioning,fit,calc}
\definecolor{vizblue}{HTML}{2A78D6}
\definecolor{vizblueL}{HTML}{CDE2FB}
\definecolor{vizorange}{HTML}{EB6834}
\definecolor{vizink}{HTML}{52514E}
\definecolor{vizmuted}{HTML}{898781}
\definecolor{vizfill}{HTML}{F0EFEC}
\tikzset{
	box/.style={draw=vizink, line width=0.4pt, fill=vizfill, rounded corners=1.5pt, align=center,
		font=\scriptsize, inner sep=3pt,
		execute at begin node={\hyphenpenalty=10000\exhyphenpenalty=10000}},
	model/.style={box, fill=vizblueL, draw=vizblue},
	flow/.style={-{Stealth[length=4pt]}, line width=0.5pt, draw=vizink},
	note/.style={font=\scriptsize, text=vizink, align=center},
}
\usepackage{array}
\newcolumntype{L}[1]{>{\raggedright\arraybackslash}p{#1}}
\usepackage{mathpazo}
\usepackage[scaled=0.92]{helvet}
\usepackage{microtype}
\usepackage{xurl}
\usepackage[a4paper,margin=2.5cm]{geometry}
\usepackage[numbers,sort&compress]{natbib}
\usepackage{float}
\usepackage{lscape}
\usepackage{amssymb}
\usepackage[colorlinks=true,allcolors=blue!50!black]{hyperref}
\hypersetup{pdftitle={CrashDefNet: Autoregressive Crash Prediction on Finite Element Meshes
	with Contact and Material State in the Loop}, pdfauthor={Felix Stocker}}
\newcommand{\keyfigure}[2]{\begin{minipage}[t]{0.228\linewidth}\raggedright
	{\color{vizblue}\rule{\linewidth}{1.2pt}}\par\vspace{1.2mm}
	{\color{vizblue}\fontsize{17}{20}\selectfont\bfseries #1}\par\vspace{0.8mm}
	{\footnotesize\color{vizink}#2}\end{minipage}}

\newcommand{\pending}[1]{\par\noindent\fcolorbox{orange}{orange!8}{\parbox{0.96\linewidth}{\footnotesize\textbf{To write:} #1}}\par}
\newcommand{\figpending}[2]{\fcolorbox{gray}{gray!8}{\parbox[c][#1][c]{0.9\linewidth}{\centering\footnotesize Figure: #2}}}
\newcommand{\open}[1]{\textcolor{red}{[open: #1]}}
\newcommand{\scaledef}[2]{\expandafter\def\csname scale@#1\endcsname{#2}}
\newcommand{\scaleval}[1]{\ifcsname scale@#1\endcsname\csname scale@#1\endcsname\else\open{#1}\fi}
\IfFileExists{figures/scaling_values.tex}{\input{figures/scaling_values.tex}}{}
\newcommand{\mainmodel}{CDN-B135}
\newcommand{\rtmodel}{CDN-B135-RT}

\newcommand{\datacredit}{Model: adapted from the OpenRadioss Bumper Beam example, \textcopyright~2022 Altair
	Engineering Inc., CC~BY-NC~4.0 \cite{altair2022bumperbeam}; data
	\cite{stocker_openradioss_bumperbeam_doe135_2026}.}

\begin{document}

\thispagestyle{plain}
\noindent{\sffamily\footnotesize\color{vizmuted}December 2026}\par
\vspace{5mm}
\noindent{\fontsize{30}{34}\selectfont\bfseries CrashDefNet}\par
\vspace{3mm}
\noindent\begin{minipage}{\linewidth}\raggedright\Large
	Autoregressive Crash Prediction on Finite Element Meshes with Contact and Material State
	in the Loop
\end{minipage}\par
\vspace{5mm}
\noindent{\color{vizblue}\rule{\linewidth}{0.8pt}}\par
\vspace{2.5mm}
\noindent{\large Felix Stocker}\par
\vspace{0.8mm}
\noindent{\small\itshape Independent researcher, Ingolstadt, Germany}\par
\vspace{0.3mm}
\noindent{\small\href{mailto:felix.stocker@sto-eng.de}{felix.stocker@sto-eng.de}\hfill
	{\sffamily\footnotesize\href{https://github.com/stofe94/crash-def-net}{Code}\hspace{0.6em}{\color{vizmuted}\textperiodcentered}\hspace{0.6em}\href{https://huggingface.co/datasets/stofe94/OpenRadioss-BumperBeam-DoE135}{Data}}}\par
\vspace{7mm}

\noindent{\sffamily\footnotesize\bfseries\color{vizblue}ABSTRACT}\par
\vspace{1.5mm}
\noindent Learned surrogates can predict a crash step by step on the finite element mesh, each state from
	the one before, with contact taken from the predicted geometry and the predicted material state
	fed back. Their
	autoregressive rollouts accumulate errors. A comparison of temporal prediction strategies by
	Akhare et al.\ on a design of experiments of an OpenRadioss bumper beam in a pole impact (135
	runs) reports the highest accuracy for time-conditional prediction, competitive accuracy at minimal
	training overhead for one-shot prediction, and an unstable autoregressive rollout over 50 steps.
	This paper takes up this point on the same design. It presents CrashDefNet, open research software for learned crash simulation developed for the autoregressive scheme, and the physical modelling of the data it is built on: contact edges
	between the nodes of the shells, rebuilt from the predicted positions at every step; the signed
	distance to the analytic pole; the membrane and bending stress and the plastic strain, fed back
	as the state of the material; thickness and yield stress on nodes and mesh edges; and the
	vehicle as a rigid body. A MeshGraphNet-Transformer with 0.51~M parameters is trained on single
	steps with input noise, scheduled sampling over three steps and loss terms on edge stretch and
	vehicle velocity, in 7.3~h on one GPU. From the undeformed state it predicts the whole impact,
	50 steps of 2~ms, in about 8~s per run. The validation error falls over the training, and in all 14 test runs the rollout does not diverge: over the 50 steps the error stays below the displacement the run has reached; the vehicle springs back in all 9 test runs in which it does in the simulation. Measured on graphs built from copies of its states, training and rollout steps fit graphs of 2.4~M nodes on one 16~GB GPU in subgraphs with activation checkpointing and bfloat16, with memory and time growing linearly with the nodes, and three GPUs train an epoch 2.6 times as fast as one. Dataset, code and configurations are public.\par
\vspace{3mm}
{\centering\small Webpage: \url{https://stofe94.github.io/crash-def-net/}\par}
\vspace{5mm}

\noindent\keyfigure{50 steps}{of 2~ms from the undeformed state, without divergence in all 14 test runs}\hfill
\keyfigure{9 of 9}{test runs in which the vehicle springs back, as in the simulation, on average 4.2~ms from its time}\hfill
\keyfigure{8 s}{per predicted run; 0.51~M parameters, trained in 7.3~h on one GPU}\hfill
\keyfigure{2.4 M}{nodes per training and rollout step on one 16~GB GPU (memory measurement)}\par
\vspace{6mm}

\par
\vspace{4mm}

\section{Introduction}\label{sec:intro}
	The assessment of crashworthiness in vehicle development traditionally relies on high-fidelity
	finite element (FE) simulations \cite{nabian2025crash}. For a body in white of about 400{,}000
	nodes, simulated as a reduced vehicle subsystem, a run takes from minutes to over an hour on a
	high-performance computing cluster \cite{nabian2025crash,akhare2026crash}. A full vehicle costs far more: a single run ``takes hours or days on
	hundreds to thousands of CPU cores'' \cite{holzschuh2026crashtral} (Abstract). And design
	studies need many runs:
	designs of experiments over thicknesses, materials, geometry and load cases. A model that
	gives the result of a run within seconds is therefore of great interest, and surrogate models
	that predict the outcome of a run from its inputs are an active field. Classical
	metamodels map design parameters to scalar responses such as the absorbed energy or the peak
	acceleration \cite{fang2005metamodeling}; learned models predict force curves and deformation fields
	\cite{kohar2021crash}. Kohar et al.\ predict the force--displacement curve and the deformed mesh of crush
	tubes under axial impact from the FE mesh alone. They describe
	the study as ``one of, if not the first, to predict and visualize a deformed structural response or FE
	mesh of crashworthiness without knowing the explicit design parameters of the geometry''
	\cite{kohar2021crash} (Sec.~5.3, 6).

	Two paradigms predict fields: operator learning, which maps the inputs of a run to its
	states, and learned simulators, which advance the state step by step. They differ in how
	they predict in time, not necessarily in the architecture. Operator learning learns the mapping from the input of a problem
	to its solution
	\cite{lu2021deeponet,li2021fno}; the states
	of a crash are then predicted from the initial state and the design parameters, all at once or
	for a requested time \cite{akhare2026crash}. Transformers for fields on general
	geometries, such as Transolver, GeoTransolver and FLARE, were evaluated mainly in this form
	\cite{wu2024transolver,adams2025geotransolver,puri2025flare}, but they serve both: Akhare et al.\
	compare their time schemes on one architecture, GeoTransolver \cite{akhare2026crash}
	(Sec.~6.1), and the physics attention of Transolver also works in learned simulators, as a
	layer added to a graph network \cite{wu2024transolver} (App.~E.4) and in MGN-T (below). Recent crash examples predict the trajectory or the
	final state of vehicles and components directly from the undeformed state
	\cite{elrefaie2026carcrashnet,li2026maskmorph}. Crashtral of Holzschuh et al., trained on
	``the largest crash dataset to date'', 55{,}049 simulations of ten vehicles in a frontal impact
	into a rigid wall, predicts for a requested time the displacements of the whole vehicle together
	with ``the von Mises stress and the maximum through-thickness effective plastic strain'',
	directly from the undeformed state; a transformer with ``full self-attention'' works on patches
	of elements, of which ``each patch becomes one token'' \cite{holzschuh2026crashtral}. Learned simulators instead
	advance the state step by step, on particles or on the mesh: a graph network takes the current state and
	predicts the next one, and the prediction becomes the input of the following step
	\cite{battaglia2018relational,sanchezgonzalez2020learning,pfaff2021learning}. The
	MeshGraphNet-Transformer (MGN-T) of Iparraguirre et al.\ replaces the deep stack of message passing
	steps of MeshGraphNets by three blocks with a physics-attention transformer as global processor,
	against the limited reach of message passing, and simulates the impact of a body in white with about
	100{,}000 nodes \cite{iparraguirre2026mgnt}.

	Step-by-step prediction follows the physics of a crash. Each state follows from the previous
	one. Contact arises from the current geometry, so contact edges can be built from the predicted
	positions at every step \cite{pfaff2021learning,allen2023fignet,yu2024hcmt}, as
	autoregressive crash models do \cite{iparraguirre2026mgnt,curtosi2026crash}.
	The plastic state of the material depends on the loading path
	\cite{mozaffar2019plasticity,bakhshan2026plasticity}, so it can be carried forward as part of the
	state, as MGN-T does with the plastic hardening \cite{iparraguirre2026mgnt}. Loading and
	unloading follow one another as well: when the load is released, ``the elastic component of the
	deformation will recover, while the plastic deformation remains''. For stretch bending, a forming
	process with contact, loading and springback, Tao et al.\ build these two stages into their model
	of the final shape: neural operators and transformers such as Transolver, while ``generally
	effective for problems in fluid mechanics or simple solid mechanics'', ``tend to underperform in
	our problem, which involves non-smooth boundary conditions (solid contacts) and multi-stage
	processes (unloading and loading)'' \cite{tao2025ladeep} (Sec.~1, Fig.~3). In a rollout the
	stages follow one another as the states do, each step with the contact of its own geometry.
	Nor does a rollout fix the length of a prediction. Li et al.\ compare both ways on a flow problem. The variant of
	their Fourier neural operator that advances in time ``can propagate the solution to any arbitrary
	time'' in fixed increments; the variant that maps the first states to the whole trajectory is fixed to
	its time interval, ``but can transfer the solution to an arbitrary time-discretization'', and they
	find it ``more expressive and easier to train''. With sufficient data the latter has the lowest
	error, with insufficient data the former, where all compared methods exceed 15~\%
	\cite{li2021fno} (Sec.~5.3).

	The price is error accumulation. A model trained on simulated states meets its own, slightly
	wrong predictions in a rollout. This mismatch between training and inference ``can yield
	errors that can accumulate quickly along the generated sequence'' \cite{bengio2015scheduled};
	for learned simulators, ``the fact that its inputs are outside the training distribution may
	lead it to make more substantial errors, and thus rapidly accumulate further error''
	\cite{sanchezgonzalez2020learning}. Known remedies are noise on the training inputs
	\cite{sanchezgonzalez2020learning,pfaff2021learning}, scheduled sampling and the pushforward
	trick, which train on the model's own predictions \cite{bengio2015scheduled,brandstetter2022message},
	and training unrolled over several steps \cite{list2022turbulence,list2025unrolled,lam2023graphcast}.
	A related limit is the reach of message passing: a local step passes information over a few
	mesh edges, while the load of a crash travels through the whole structure
	\cite{fortunato2022multiscale,tesan2026underreaching}. The two limits differ in kind: error
	accumulation arises over the sequence of steps, the reach within a single step
	(Sec.~\ref{sec:model}, \ref{sec:pros-cons}). And a rollout can stay stable long after
	it has stopped being accurate \cite{lippe2023pderefiner}.

	For crash, autoregressive rollouts have been reported on a body in white over 45 steps, with a
	relative RMSE of the positions of 0.31~\% \cite{iparraguirre2026mgnt} (their Table~4). They have been described as accurate and stable for a
	Transolver with rollout training on a body in white
	over 14 steps \cite{nabian2025crash}, as ``much more stable over time'' for
	hybrid mesh--attention models, compared with local and global ones, on a full vehicle in a lateral pole impact over 15 steps
	\cite{curtosi2026crash}, and, on B-pillars, with ``stable temporal predictions'' over 12
	steps \cite{li2026regunet} and a bounded error of the scalar responses \cite{li2026batno}.

	The starting point of this work is the study of Akhare et al.\ \cite{akhare2026crash}. On a common
	architecture it compares autoregressive rollout, teacher forcing, one-shot and time-conditional
	prediction for crash, and it states the trade-off between them: the rollout strategies ``strictly
	obey physical causality'' but ``are susceptible to cumulative error during inference'', while
	one-shot and time-conditional prediction ``ignore strict causality but are immune to such drift''
	(Sec.~4.5). On their design of experiments of the OpenRadioss bumper beam, the time-conditional
	formulation ``achieves the highest predictive accuracy'', and one-shot prediction ``provides a
	robust balance, delivering competitive accuracy across both datasets with minimal training
	overhead'' (Sec.~6.1). On a car over 14 steps, the autoregressive rollout has the lowest validation
	error of the three strategies compared (Table~2). For long horizons they report a limit of the
	autoregressive rollout: on the car, the model ``becomes divergent for extended rollouts ($T = 25$)'',
	and ``The autoregressive (AR) rollout was found to exhibit significant instability for the bumper
	beam case ($T = 50$)'' (Sec.~6.1).

	This work takes up this point, with another training: their autoregressive strategy unrolls the whole
	trajectory from the initial condition in training \cite{akhare2026crash} (Sec.~4.1), the one of this work trains on single
	steps with noise and scheduled sampling (Sec.~\ref{sec:training}, \ref{sec:open-points}). The code of their study and a recipe for the bumper beam design are
	public in PhysicsNeMo \cite{nvidia_physicsnemo_example,nvidia_physicsnemo_openradioss}, and the
	present work builds on that. It develops this one point further and does not rank the approaches; Section~\ref{sec:comparison} places the results next to theirs. On this design, the autoregressive rollout of CrashDefNet does not diverge over the whole impact, in all 14 test runs, and dataset, code and
	configurations are public, so the result can be reproduced. The method is built on the way the physics of the crash enters the data and the model, which this work describes in detail.

	This paper presents CrashDefNet and its state on one public benchmark; the evaluations that go beyond it are named in the outlook (Sec.~\ref{sec:conclusion}). Based on this overview, this work pursues five objectives:
	\begin{enumerate}
		\item Show that the autoregressive rollout of CrashDefNet does not diverge over the whole impact, 50 steps of 2~ms from the undeformed state, on the public bumper beam design: the validation error falls over the training, and the rollout does not diverge in any test run.
		\item Describe concretely how and why the physics of the crash enters the data and the model:
		contact, material state, element properties and the vehicle.
		\item Quantify accuracy and physical plausibility and place them next to the published results on this design.
		\item Provide the complete workflow, the data and the configurations openly and reproducibly.
		\item Measure how the graph processing scales beyond the component: the GPU memory of one sample and the time of a step over the size of the graph, and the training time over several GPUs,
		with the same predictions when a graph is split into subgraphs.
	\end{enumerate}

	Section~\ref{sec:benchmark} describes the benchmark, Section~\ref{sec:data} the data and their
	physical modelling, Section~\ref{sec:method} the graph, the model, its training and the
	rollout, Section~\ref{sec:results} the results on the 14 test runs, and
	Section~\ref{sec:scalability} how memory and time scale with the size of the graph and the
	number of GPUs. All results come from
	one model, \mainmodel, an MGN-T with 0.51~M parameters trained in 7.3~h on one GPU; a variant
	trained by rollout training on the same data is shown for comparison
	(Sec.~\ref{sec:rt-comparison}).

\section{Benchmark: the bumper beam design of experiments}\label{sec:benchmark}
\begin{figure}[htbp]
		\centering
		\includegraphics[width=\linewidth]{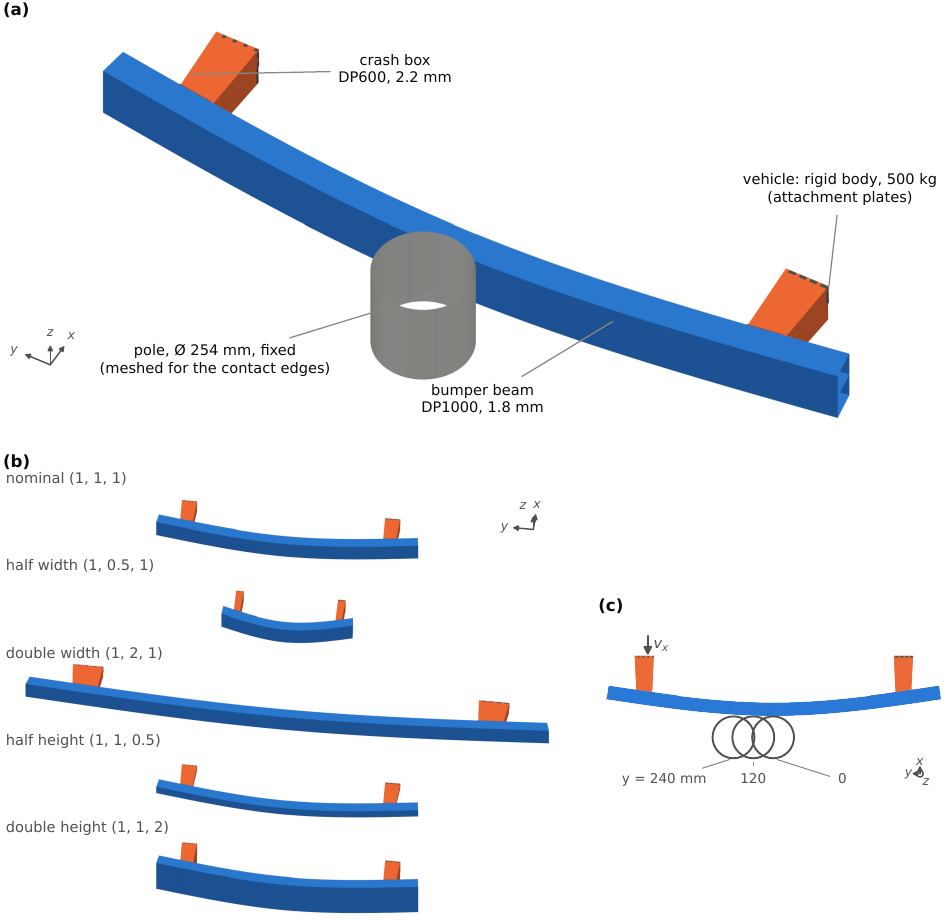}
		\caption{The bumper beam benchmark. (a) Model at rest with the pole as meshed for
		CrashDefNet (nominal geometry, pole at $y=0$; the pole is cut above and below the
		structure). (b) The five geometry variants $(s_x, s_y, s_z)$ at one scale. (c) Top view
		with the three pole positions; the vehicle moves towards the pole. The small axes show the
	global coordinates of the model, here and in the other renderings. \datacredit}
		\label{fig:benchmark}
	\end{figure}

	The benchmark is the Bumper Beam example of OpenRadioss \cite{altair2022bumperbeam}, a front
	bumper system in a pole impact (Fig.~\ref{fig:benchmark}). The bumper beam, built from five
	parts (DP1000, 1.8~mm), is mounted on two crash boxes, each made of two U-shaped sheets (DP600,
	2.2~mm) that overlap at the sides, by 20~mm in the nominal geometry, and are joined there by spot
	welds. All parts are shells with five integration points through the thickness and
	Johnson--Cook plasticity (\texttt{/MAT/PLAS\_JOHNS}), the steel of the beam with a failure
	criterion (\texttt{/FAIL/BIQUAD}). The parts are joined by spot welds, modelled as 78 spring beams, and by
	tied contacts; self-contact of the structure is active (friction 0.2). The rear ends of the
	crash boxes are held by a rigid body of 500~kg that represents the vehicle and can only
	translate in $x$. Structure and vehicle start with an initial velocity in $-x$ towards a fixed
	analytic cylinder, the pole: diameter 254~mm, axis along $z$ at $x=-170$~mm, friction 0.2. The
	simulation covers 100~ms with mass scaling to a time step of about 1~$\mu$s, i.e.\ about
	$10^5$ cycles.

	The design of experiments follows Akhare et al.\ \cite{akhare2026crash} (Sec.~5.1), with the
	dataset generation recipe of PhysicsNeMo \cite{nvidia_physicsnemo_openradioss}, whose default values
	have the same factors and levels and give the five geometries: a full factorial design of four factors with 5, 3, 3 and 3 levels, 135 runs
	(Table~\ref{tab:doe}). The geometry scale acts on the coordinates of all nodes, so it stretches
	or compresses beam and crash boxes in width ($y$) or height ($z$) at constant mesh topology. The
	thickness factor scales all four shell properties, and the velocity applies to structure and
	vehicle alike, while the pole is fixed (in the source and the recipe: the velocity of the impactor). The pole position is not scaled with the geometry: in the narrow variant
	($s_y=0.5$) the pole at $y=240$~mm only grazes the beam.

	\begin{table}[htbp]
		\centering
		\caption{Design of experiments, full factorial, 135 runs (factors and levels as in \cite{akhare2026crash}, Sec.~5.1; geometries of the recipe).}
		\label{tab:doe}
		\begin{tabular}{L{4.2cm}L{6.5cm}L{3.5cm}}
			\toprule
			Factor & Levels & Applied to \\
			\midrule
			Geometry scale $(s_x, s_y, s_z)$ & (1,1,1), (1,0.5,1), (1,1,0.5), (1,2,1), (1,1,2) & all nodes \\
			Initial velocity $v_x$ & $-3$, $-5$, $-7$~m/s & structure and rigid body \\
			Shell thickness factor & 0.7, 1.0, 1.3 & all four shell properties \\
			Pole position $y$ & 0, 120, 240~mm (not scaled) & rigid wall \\
			\bottomrule
		\end{tabular}
	\end{table}

	The 135 runs cover very different courses of the impact. In the low-energy runs
	($v_x=-3$~m/s) the crash boxes stop the vehicle and it springs back; in the high-energy runs the
	structure is crushed by up to 600~mm. The largest nodal displacement of a run ranges from 24 to
	660~mm (median 216~mm). The vehicle reverses its direction in 76 of the 108 training runs and in
	9 of the 14 test runs (Sec.~\ref{sec:generation}); 26~\% of the training steps move backwards,
	and in 4.3~\% the structure is out of reach of the pole (free flight). A surrogate of this design has to
	reproduce loading, unloading and separation, not only the crush.

\section{Data}\label{sec:data}
	\subsection{Generation}\label{sec:generation}
	The 135 runs were computed for this work with the last official Linux build of OpenRadioss
	(\texttt{latest-20260728}), double-precision engine, one thread per run on an AMD EPYC 7402P,
	26 to 49~min per run. Crashtral computes its 55{,}049 full-vehicle simulations with the same
	release \cite{holzschuh2026crashtral} (Sec.~4). The template deck is the OpenRadioss example, unchanged; the generator, the
	PhysicsNeMo recipe \cite{nvidia_physicsnemo_openradioss}, writes the factors of the design into the decks of every run; Supplementary S4 lists the
	differences from the recipe. The two that change the data: the starter reads the shell
	property flags of the template deck, and the animation output is written every 2~ms, 51 states
	from 0 to 100~ms. Akhare et al.\ report $T=50$ time steps \cite{akhare2026crash}.
	All runs terminate normally. In 48 of them, between 1 and 39 of the 13{,}598 shells of the beam fail by the failure criterion of the material model (\texttt{/FAIL/BIQUAD}) and their stress is set to zero;
	the first failure of a run comes between 9 and 80~ms. Among them are 7 test runs, with 4 to 12 failed shells each. The dataset (6.9~GB packed, 17~GB unpacked,
	with the decks of every run and the run report) is published on Hugging Face under CC BY-NC 4.0, the
	licence of the template model \cite{stocker_openradioss_bumperbeam_doe135_2026}.

	The runs are divided at random (seed 42) into 108 training, 13 validation and 14 test runs.
	The validation runs contain all five geometries. The test runs contain three of them (six runs
	with the nominal geometry, five at half height, three at half width); nine of them have
	$v_x=-5$~m/s. Every test run is a new combination of factor levels that occur in training: the
	test measures interpolation within the design, not extrapolation beyond it
	(Sec.~\ref{sec:generalisation}). Akhare et al.\ give their split as 80/10/10~\%
	\cite{akhare2026crash}; the assignment of the runs is not part of their paper.

	\subsection{Export to the graph}\label{sec:export}
	The export of CrashDefNet turns every state of a run into a graph whose nodes are the nodes of
	the finite element mesh. Four parts of it are specific to this benchmark.

	\paragraph{Pole as a mesh.} The pole is an analytic surface in the deck and has no nodes.
	Before the export, a script of CrashDefNet adds it to every run as a quadrilateral shell mesh of
	the cylinder at the run's pole position: 10~mm elements like the structure, 600~mm high,
	$80 \times 61 = 4{,}880$ nodes, at rest. The pole then acts on the structure through contact
	edges (Sec.~\ref{sec:graph}) like any other contact partner. In addition, every node receives
	its signed distance to the analytic cylinder of the deck and the radial unit normal, the
	distance clipped to $\pm 100$~mm. A clipped distance to the walls is used as node input in learned particle simulation
	\cite{sanchezgonzalez2020learning} (SM~B.2) and, following it, in learned rigid-body contact
	\cite{allen2022contact}.

	\paragraph{Components.} Beam, crash boxes and spot welds are deformable. The vehicle is a free
	rigid body whose motion results from the impact (Sec.~\ref{sec:rigid}). The pole is an actuator
	with prescribed motion, here at rest. Loss and metrics cover every node except the pole. A
	sample has 18{,}712 nodes: 13{,}832 of the structure, among them 109 of the vehicle and 156 of
	the spot welds (78 beams of two nodes), and 4{,}880 of the pole. Mesh edges join the nodes of every shell edge and
	spot-weld beam and every tied node with the nearest node of its surface: 37{,}320 undirected
	edges, median length 9.97~mm.

	\paragraph{Inputs from deck and results.} The starter deck provides per node the shell
	thickness, the yield stress of the Johnson--Cook law (parameter $a$ of the part) and the initial
	velocity. The d3plot provides per state the positions and, from the shells, the von Mises
	stress and the equivalent plastic strain, both averaged over the integration points and then at
	each node over the shells around it. From the stress tensor at the integration points the export
	derives two more fields: the mean stress of the membrane part (signed, tension positive) and the
	von Mises stress of the bending part. They tell tension from compression and bending from
	stretching, which the von Mises stress does not. A node without a value of a quantity, such as a
	spot-weld node without shells, gets no value instead of zero, and a flag marks it.
	Thickness and yield stress also go onto the mesh edges, as the mean over the elements next to
	each edge. Where parts of different thickness or steel share nodes, the edges keep them apart,
	which a nodal mean cannot. On this benchmark, parts of different thickness or steel share no nodes: the only parts that
	share nodes, the five of the beam profile (1{,}273 nodes), have the same thickness and steel. Table~\ref{tab:features} lists all features.

	\paragraph{Initial state, samples, normalisation.} Velocity means here, as in MeshGraphNets,
	the change of the position of a node over one output interval, with the time counted in
	steps. MeshGraphNets integrates its output with a forward-Euler step of $\Delta t = 1$
	(Sec.~3.1); for the deforming plate it predicts the velocity and integrates it once to the
	next position, and for cloth it adds the change of position since the previous state,
	$\mathbf{x}_t-\mathbf{x}_{t-1}$, as a ``velocity estimate'' to the node features
	\cite{pfaff2021learning} (Sec.~4). CrashDefNet does both: the velocity input at
	state $t$ is $\mathbf{x}_t-\mathbf{x}_{t-1}$ and the target $\mathbf{x}_{t+1}-\mathbf{x}_t$, a
	displacement in mm per 2~ms step. A rollout starts from the undeformed state
	at 0~ms. It has no previous state, so its velocity input is the initial velocity of the deck times the output interval:
	$-6$, $-10$ or $-14$~mm per 2~ms step. Every run gives 50 samples (inputs at states 0 to 49,
	targets at 1 to 50), 5{,}400 for training. Every input and target column is standardised with
	mean and standard deviation over the training split, the changes of the targets as well
	(Sec.~\ref{sec:model}). The data keep the units of the simulation (mm, ms, kg, stress in GPa);
	results are reported in mm and MPa.

	\begin{table}[htbp]
		\centering
		\caption{Graph per sample (18{,}712 nodes: 13{,}832 structure, 4{,}880 pole).}
		\label{tab:features}
		\begin{tabular}{L{3.2cm}L{11.3cm}}
			\toprule
			Element & Features \\
			\midrule
			Node inputs (25) & node type, one-hot (3); prescribed velocity of the actuator over the next step, zero here, as the pole is at rest (3); previous velocity (3); previous von Mises stress, plastic strain, mean stress and bending stress (4) and flags for nodes without them (4); thickness and yield stress with flags (4); signed distance to the pole and its normal (4) \\
			Mesh edges (37{,}320) & relative position and length at rest and in the current state (8); thickness and yield stress of the adjacent elements with flags (4) \\
			Contact edges & relative position and length in the current state (4); distance of the receiver from the sender's shell surface along its normal, and the clearance between the two shell surfaces, that distance minus half of each shell thickness (2); radius 20~mm \\
			Targets (7) & velocity to the next state (3); von Mises stress, plastic strain, mean stress, bending stress at the next state (4) \\
			\bottomrule
		\end{tabular}
	\end{table}

	\subsection{Physical modelling}\label{sec:physics}
	The features of the graph are chosen so that the model sees the quantities that govern the
	crash, in the form in which they act. A learned simulator can only reproduce what its inputs
	carry: if the contact of two shells, the sign of a stress or the mass of the vehicle is not in
	the graph, the model has to infer it from positions and velocities, step after step, from its
	own predictions. Table~\ref{tab:physics} lists what CrashDefNet brings into the graph and why;
	Sections~\ref{sec:export} and \ref{sec:graph}--\ref{sec:training} give the details.

	\begin{table}[htbp]
		\centering
		\footnotesize
		\setlength{\tabcolsep}{4pt}
		\caption{How the physics of the crash enters CrashDefNet.}
		\label{tab:physics}
		\begin{tabular}{L{2.7cm}L{5.8cm}L{6.5cm}}
			\toprule
			Physics & In the graph & Why (motivation) \\
			\midrule
			Forces through the sheets & mesh edges with relative position and length at rest and in the current state; thickness and yield stress of the adjacent elements (Sec.~\ref{sec:graph}) & Stretch and rotation of the sheet are its deformation. Membrane stiffness grows with the thickness, bending stiffness with its cube, and the yield stress sets where plasticity begins. \\
			\addlinespace[0.3em]
			Contact between bodies and in folds & contact edges between nodes closer than 20~mm in the current positions, as the world edges of MeshGraphNets \cite{pfaff2021learning}, but without the pairs joined through the material within 40~mm; rebuilt at every step (Sec.~\ref{sec:graph}) & Contact arises and opens with the deformation, so it has to come from the current geometry, in the rollout the predicted one. The radius covers the motion of one step; pairs that the material already joins are no contact, and leaving them out keeps the number of edges at that of the actual contact. \\
			\addlinespace[0.3em]
			Contact of shell surfaces & contact gap: distance of the receiver from the sender's shell surface along its normal, and the clearance between the two shell surfaces, that distance minus half of each thickness (Sec.~\ref{sec:graph}) & Shells touch at their surfaces, half a thickness from the nodes. Nodes far apart along two parallel surfaces can be in contact; a negative clearance shows an overlap. \\
			\addlinespace[0.3em]
			Transmission of the load within a step & global stage of MGN-T: physics attention over the nodes of the structure with 16 tokens; the pole takes no part (Sec.~\ref{sec:model}) & Within 2~ms a longitudinal stress wave in steel travels about 10~m, while the load path is only about 1.1~m long: the whole structure feels the pole within one step, beyond the reach of the message passing stages. The coupling is not bound to the material; it is a shortcut that stands for this transmission. \\
			\addlinespace[0.3em]
			The rigid pole & the pole as a mesh at rest, acting through contact edges, and at every node the signed distance to the analytic cylinder and its normal, clipped to $\pm 100$~mm (Sec.~\ref{sec:export}) & A mesh resolves the surface only at its nodes; the analytic distance is exact everywhere, and its sign shows whether a node is inside the pole. \\
			\addlinespace[0.3em]
			State and history of the material & previous von Mises stress and equivalent plastic strain as inputs, the next ones as targets, fed back in the rollout (Sec.~\ref{sec:export}, \ref{sec:rollout}) & Plasticity depends on the loading path. The plastic strain carries the history and the hardening that the current geometry does not show. \\
			\addlinespace[0.3em]
			Tension and compression, bending and stretching & signed mean stress of the membrane part and von Mises stress of the bending part, fed back like the other fields (Sec.~\ref{sec:export}) & The von Mises stress has no sign and does not separate bending from stretching; unloading and springback depend on both. \\
			\addlinespace[0.3em]
			Design variables & thickness including the factor of the run and the yield stress of the part, at every node (Sec.~\ref{sec:export}) & The design varies the thickness by $\pm 30$~\%, and beam and crash boxes are different steels. \\
			\addlinespace[0.3em]
			Quantities a node does not have & no value and a flag, instead of zero (Sec.~\ref{sec:export}) & Zero would be a physical value: a sheet without thickness, a node without stress. \\
			\addlinespace[0.3em]
			The vehicle & a free rigid body: predicted node by node, a loss term on its mean velocity, moved as a rigid body in the rollout (Sec.~\ref{sec:rigid}) & 0.8~\% of the nodes carry 96~\% of the mass. Its velocity decides when the structure unloads and springs back. \\
			\addlinespace[0.3em]
			Membrane stiffness on a 2~ms step & a loss term on the length change of the mesh edges (Sec.~\ref{sec:training}) & The stiffness acts on the time scale of the explicit step, about 1~$\mu$s, 2{,}000 times shorter than a step of the model, which therefore has to learn its effect. \\
			\addlinespace[0.3em]
			Initial state & the undeformed state with the initial velocity of the deck as velocity input (Sec.~\ref{sec:export}) & A rollout starts from the input of the run alone, without a simulated state. \\
			\bottomrule
		\end{tabular}
	\end{table}

	\paragraph{Hardening as one scalar.} That the equivalent plastic strain is enough for the hardening
	rests on the materials of the benchmark. In all 135 decks the Johnson--Cook laws harden isotropically
	and without rate dependence (\texttt{Chard} and $c$ are 0), so at each integration point the plastic strain alone sets the
	current yield stress. The node carries its mean over the five integration points and the shells around it
	(Sec.~\ref{sec:export}), which in bending averages fibres of different plastic strain: as an input it summarises the
	hardening at the node, it does not set it exactly. In general the history is more than a scalar: for a heterogeneous material with
	distortional hardening, Mozaffar et al.\ show that ``the yield surface is distorted, shrinks/expands,
	and rotates for different deformation histories'', and reproduce it with a recurrent network that
	carries the history in its hidden state \cite{mozaffar2019plasticity}. A material with kinematic or
	distortional hardening would need further state variables as inputs and targets.

\section{CrashDefNet}\label{sec:method}
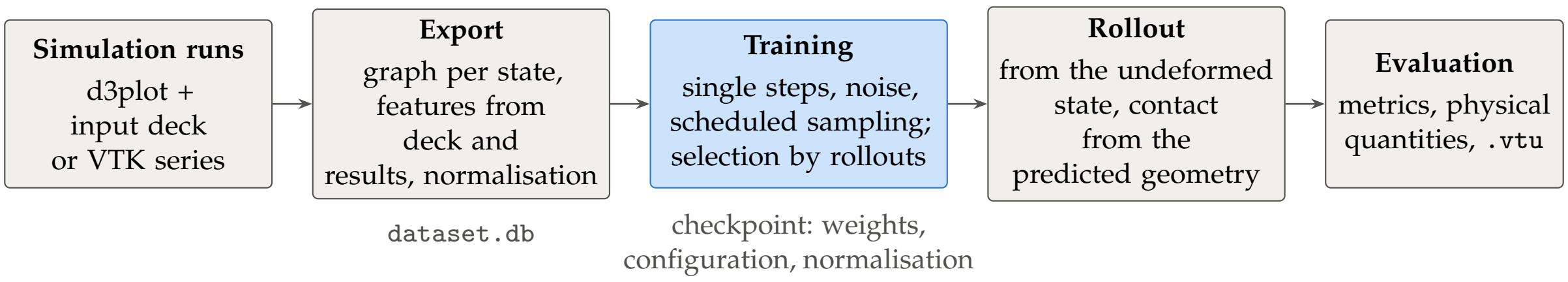
\begin{figure}[htbp]
		\centering
		\begin{tikzpicture}[node distance=4mm]
			\node[box, text width=25mm, minimum height=17mm] (raw) {\textbf{Simulation runs}\\[2pt] d3plot + input deck\\ or VTK series};
			\node[box, text width=28mm, minimum height=17mm, right=of raw] (exp) {\textbf{Export}\\[2pt] graph per state,\\ features from deck and\\ results, normalisation};
			\node[model, text width=28mm, minimum height=17mm, right=of exp] (train) {\textbf{Training}\\[2pt] single steps, noise,\\ scheduled sampling;\\ selection by rollouts};
			\node[box, text width=28mm, minimum height=17mm, right=of train] (roll) {\textbf{Rollout}\\[2pt] from the undeformed\\ state, contact from the\\ predicted geometry};
			\node[box, text width=22mm, minimum height=17mm, right=of roll] (eval) {\textbf{Evaluation}\\[2pt] metrics, physical\\ quantities, \texttt{.vtu}};
			\draw[flow] (raw) -- (exp);
			\draw[flow] (exp) -- (train);
			\draw[flow] (train) -- (roll);
			\draw[flow] (roll) -- (eval);
			\node[note, below=1.2mm of exp] {\texttt{dataset.db}};
			\node[note, below=1.2mm of train] {checkpoint: weights,\\ configuration, normalisation};
		\end{tikzpicture}
		\caption{Workflow of CrashDefNet, from the simulation runs to the evaluated rollout. Every
		stage is a command-line tool with a configuration file.}
		\label{fig:workflow}
	\end{figure}

	CrashDefNet is open research software for learned crash simulation on the finite element mesh
	\cite{stocker_crashdefnet_2026}. It exports simulation results into graphs, trains graph neural
	networks on single steps, rolls them out autoregressively and evaluates the rollouts against the
	simulation (Fig.~\ref{fig:workflow}). It is written in Python with PyTorch; every setting of the
	run in this work is in the configuration files of the repository (Supplementary S1). Its design
	follows the physical paths of the information: message passing carries it through the material
	along the mesh and between bodies where they are in contact in the current geometry. The global
	stage of MGN-T is not bound to these paths. Within each step it couples all nodes of the
	structure, also those that the material joins only over a long path, and stands for the
	transmission of the load, which within a step of 2~ms reaches the whole structure
	(Sec.~\ref{sec:model}); the pole takes no part in it.

	\begin{figure}[htbp]
		\centering
		\begin{tikzpicture}[node distance=2.4mm]
			\node[box, text width=19mm, minimum height=27mm] (state) {\textbf{state $t$}\\[3pt] positions\\ velocities\\ stress (3)\\ plastic strain};
			\node[box, text width=35mm, minimum height=27mm, right=of state] (graph) {\textbf{graph}\\[3pt] nodes: state, thickness,\\ yield stress, distance\\ to the pole\\ mesh edges: stretch,\\ element properties\\ contact edges: $<20$\,mm,\\ gap between the shells};
			\node[model, text width=9mm, minimum height=20mm, right=of graph] (enc) {en-\\coder\\[2pt] MLPs};
			\node[model, text width=16mm, minimum height=20mm, right=of enc] (mp1) {2 message\\ passing\\[2pt] mesh and\\ contact};
			\node[model, text width=17mm, minimum height=20mm, right=of mp1] (pa) {2 physics\\ attention\\[2pt] 16 tokens,\\ structure};
			\node[model, text width=16mm, minimum height=20mm, right=of pa] (mp2) {2 message\\ passing\\[2pt] mesh and\\ contact};
			\node[model, text width=9mm, minimum height=20mm, right=of mp2] (dec) {de-\\coder\\[2pt] MLP};
			\node[draw=vizblue, dashed, line width=0.4pt, rounded corners=2pt, inner sep=2pt,
				fit=(enc)(dec), label={[note, text=vizblue]above:MGN-T, 512{,}537 parameters}] (mgnt) {};
			\node[box, text width=66mm, below=4mm of mgnt.south west, anchor=north west] (update) {\textbf{update}\\[2pt]
				$\hat{\mathbf{x}}_{t+1}=\mathbf{x}_t+\hat{\mathbf{v}}_{t+1}$; vehicle: closest rigid motion;\\ pole at rest; velocity, stress and plastic strain fed back};
			\draw[flow] (state) -- (graph);
			\draw[flow] (graph) -- (enc);
			\draw[flow] (enc) -- (mp1);
			\draw[flow] (mp1) -- (pa);
			\draw[flow] (pa) -- (mp2);
			\draw[flow] (mp2) -- (dec);
			\draw[flow] (dec.south) |- (update.east);
			\coordinate (corner) at (state.south |- update.west);
			\draw[flow] (update.west) -- (corner) -- (state.south);
			\path (corner) -- (update.west) node[midway, below, note] {$t \leftarrow t+1$: graph rebuilt\\ from the predicted positions};
		\end{tikzpicture}
		\caption{One step of the rollout. The graph of every step is built from the predicted positions
		of the previous one; velocity, stress and plastic strain are fed back.}
		\label{fig:step}
	\end{figure}
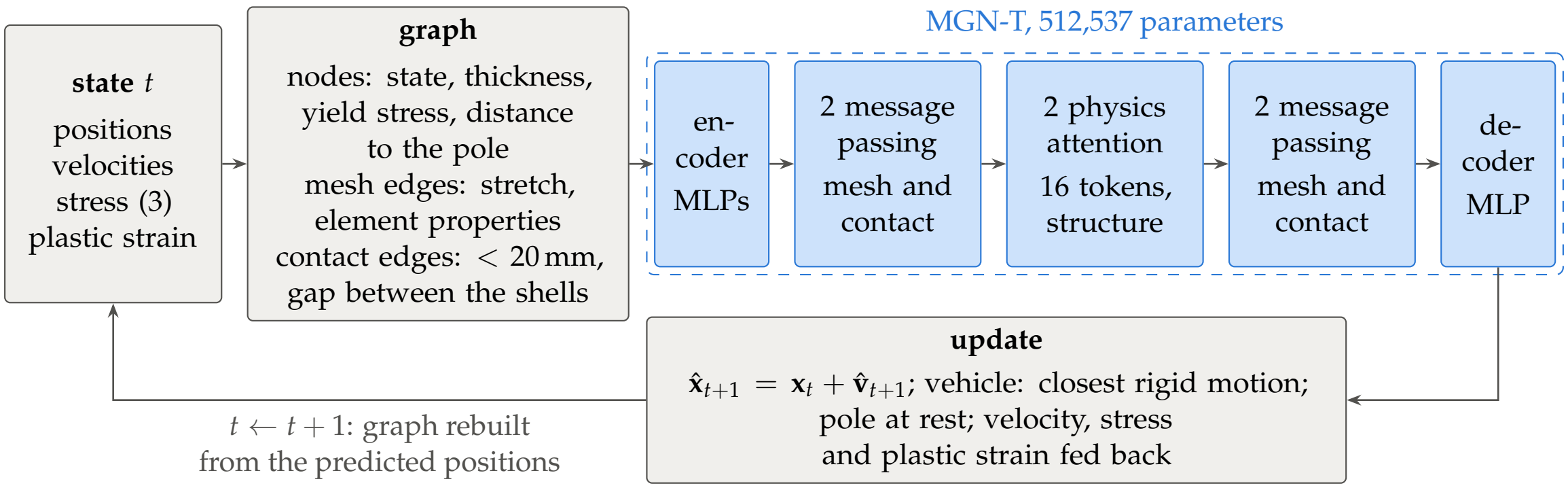

	\begin{figure}[htbp]
		\centering
		\includegraphics[width=\linewidth]{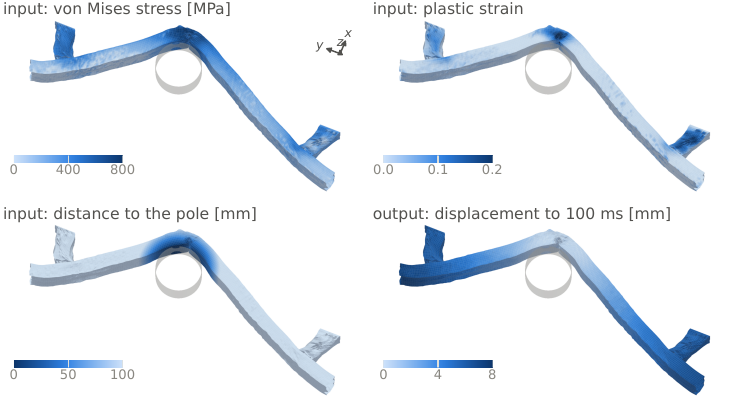}
		\caption{The step from 98 to 100~ms in the rollout of run23 ($v_x=-7$~m/s, thickness
		$\times 0.7$, nominal geometry, pole at $y=120$~mm): three of the inputs on the predicted state
		at 98~ms, and the displacement the model predicts to 100~ms. \datacredit}
		\label{fig:state}
	\end{figure}

	\subsection{Graph and contact}\label{sec:graph}
	Figure~\ref{fig:step} shows one step of the rollout, Figure~\ref{fig:state} the state it starts from
	and the displacement it predicts.

	Mesh edges stand for the coupling through the material. Their features are the relative position and
	length of the two nodes at rest and in the current state, as in MeshGraphNets
	\cite{pfaff2021learning}, plus thickness and yield stress of the adjacent elements
	(Table~\ref{tab:features}). From these features the model learns the internal forces: the
	stretch and rotation of an edge are the deformation of the sheet around it, and thickness and
	yield stress set its stiffness and where plasticity begins. The forces are not computed; the
	messages along the edges carry what they depend on, and the model learns their effect on the
	motion.

	Contact edges stand for the interaction between bodies, and between parts of one body that fold onto each
	other. Battaglia et al.\ name such edges as an open question: ``it might be useful to only
	represent edges between objects that are in contact, thus requiring the ability to add or remove
	edges depending on context'' \cite{battaglia2018relational} (Sec.~5.3). For simulation on meshes they
	were introduced with MeshGraphNets: world edges between all node pairs closer than a
	radius $r_W$ in the current positions, excluding the pairs that a mesh edge already
	connects, ``to
	enable learning external dynamics such as (self-) collision and contact'', with $r_W$ ``on the
	order of the smallest mesh edge lengths'' \cite{pfaff2021learning}.

	What explicit contact contributes has been measured elsewhere. Without world edges, Pfaff et al.\ find
	the rollout error of two cloth datasets higher by 51 and 92~\%, ``as (self-)collisions are harder to
	predict without world edges'' \cite{pfaff2021learning} (Sec.~5). On a full vehicle in a pole impact,
	Curtosi et al.\ report that contact pairs rebuilt from the predicted positions lower the error of
	their MeshTransolver, averaged over the 15 steps of the rollout, from 13.60 to 4.13~mm, with the largest benefit ``when contact first becomes
	dynamically important'' \cite{curtosi2026crash} (Table~5, Sec.~6.2). For comparison, their
	geometry-aware attention models reach 3.88 and 4.12~mm without any contact pairs and without
	message passing, though they can show more local spatial noise than the hybrid models, and 3.20 and
	3.43~mm, the two best results of the study, when contact pairs and message passing are added
	\cite{curtosi2026crash} (Table~5, Sec.~4.4, 4.5, 6.1). The authors conclude that injecting
	sparse contact before the global propagation is an effective design choice on their benchmark; they
	call this conclusion empirical rather than mechanistic, as they do not claim to fully isolate all
	mechanisms behind the gain from contact \cite{curtosi2026crash} (Sec.~7.2). In this work the contribution of the contact edges is not separated
	(Sec.~\ref{sec:limitations}).

	CrashDefNet builds on the world edges of MeshGraphNets and adapts two things to crash: the
	radius and which pairs count as contact.

	\emph{The radius.} In one step of 2~ms the structure moves by up to 14~mm (at 7~m/s), more than an
	edge length of about 10~mm. With a smaller radius a node could reach the pole within one step
	before a contact edge exists. CrashDefNet uses $r=20$~mm.

	\emph{Which pairs count as contact.} With a radius of two edge lengths, the rule of
	\cite{pfaff2021learning} leaves out only the pairs joined by a mesh edge, so it also joins the neighbours in the same sheet that no mesh edge connects, such as
	the diagonals of a quadrilateral,
	whose interaction the material already carries, and their number grows with the radius and with
	the mesh density. On this benchmark they outnumber the mesh edges two to four times, the more so the flatter the elements are. CrashDefNet
	therefore connects all node pairs closer than $r$ in the current positions except the pairs
	connected through the material: those whose shortest path along the mesh edges in the rest state
	is shorter than $2r=40$~mm. What remains is contact with other bodies,
	between neighbouring parts and within a part where the structure folds, about an order of
	magnitude fewer edges (Sec.~\ref{sec:open-points}). The path through the material, not the number of mesh edges, decides, so the rule holds
	where a mesh is locally refined. Iparraguirre et al.\ name contact by Euclidean distances between
	nodes as a limitation, since it ``may include physically impossible interactions, such as contacts
	through structures'', and leave open whether only admissible contacts would predict better, ``as
	models appear to benefit from the additional contextual information'' \cite{iparraguirre2026mgnt}
	(Sec.~6.1). The rule used here leaves out the pairs along a sheet; its effect on the accuracy was not
	measured.

\begin{figure}[htbp]
		\centering
		\includegraphics[width=\linewidth]{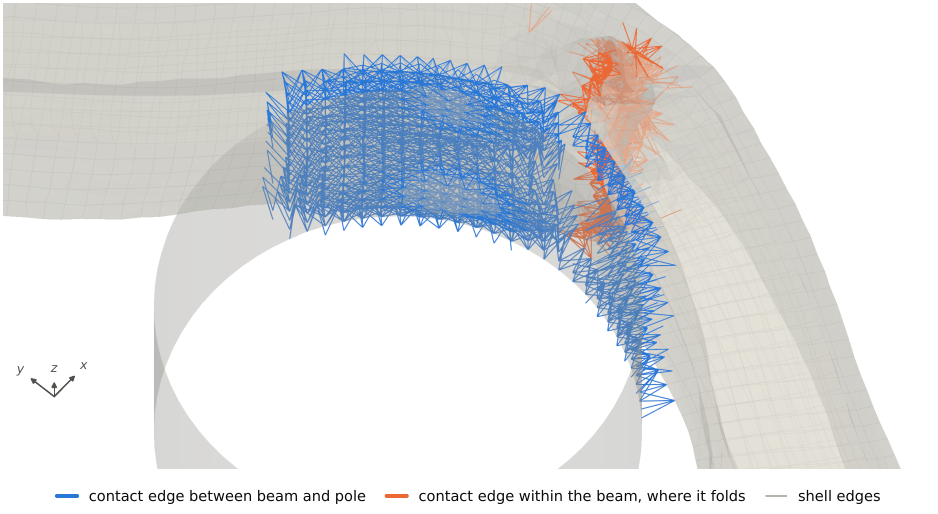}
		\caption{Contact edges of the beam at the pole in the predicted state of run23 at 98~ms: 3{,}246
		pairs of nodes between beam and pole, and the pairs within the beam where it folds.
		\datacredit}
		\label{fig:contact}
	\end{figure}

\begin{figure}[htbp]
		\centering
		\includegraphics[width=\linewidth]{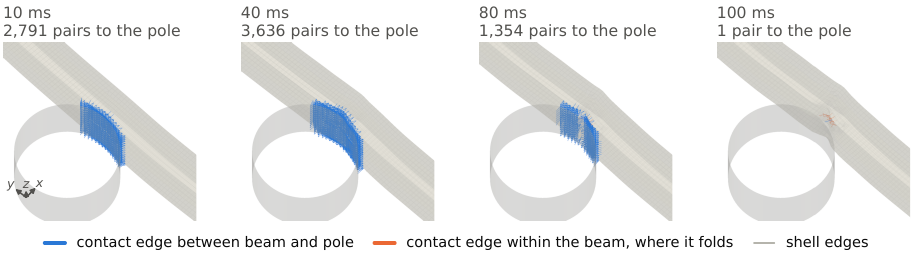}
		\caption{Contact edges of the beam over the rollout of run12 ($v_x=-3$~m/s, thickness
		$\times 1.0$, nominal geometry, pole at $y=240$~mm), in predicted states: the contact closes,
		grows and opens again when the vehicle springs back. \datacredit}
		\label{fig:contacttime}
	\end{figure}

	In the undeformed state of a run with nominal geometry and
	the pole at $y=0$ there are already about 14{,}000 directed contact edges: about 4{,}100 between
	beam and pole, which start 3~mm apart, and about 9{,}800 at the joints of the structure,
	between the two sheets of each crash box and between crash boxes and beam. These are different
	parts that lie next to each other and are joined only at points by spot welds and ties; the
	contact interface of the simulation covers them as well (all parts of beam and crash boxes
	against each other). As the structure folds, contact edges within one part follow
	(Fig.~\ref{fig:contact}). Contact edges are rebuilt at every step from the current positions, in
	training after the perturbations of the inputs (Sec.~\ref{sec:training}), in the rollout from
	the predicted positions. Where the predicted structure folds, contact arises where the
	prediction puts it; where the vehicle springs back, the contact with the pole opens again
	(Fig.~\ref{fig:contacttime}).

	Besides the relative position and distance of the two nodes \cite{pfaff2021learning}, a contact
	edge carries the contact gap: the distance of the receiver from the shell surface of the sender
	along the sender's node normal, and the clearance that remains after half of both shell
	thicknesses, negative when the shells overlap. Curtosi et al.\ already rebuild their contact
	pairs from the predicted geometry at every step, filter them by
	the shell thickness, keep the $k$ closest per node and give them distance and normal as
	features; the contact enters their model in one block before the global processor, and the
	refinement after it uses the mesh edges only \cite{curtosi2026crash}
	(Sec.~4.4, Fig.~4). In CrashDefNet the contact edges take part in every message passing
	step of both stages. The node normal is the dominant direction of the
	normals of the shells around the node, independent of their orientation
	(Supplementary S3). Two nodes that lie far apart along two parallel surfaces still have a small gap: the contact
	state of the surfaces, not only of the nodes, is an input.

	The contact search is node to node within one radius: a node near a face whose nodes are all
	farther away than $r$ has no contact edge to it. Contact edges between faces, as introduced for
	rigid bodies in \cite{allen2023fignet}, avoid this; Sec.~\ref{sec:limitations} names where it matters on this benchmark.

	\subsection{Model}\label{sec:model}
	CrashDefNet implements MeshGraphNets \cite{pfaff2021learning} and the MeshGraphNet-Transformer
	(MGN-T) of Iparraguirre et al.\ \cite{iparraguirre2026mgnt}; this work uses MGN-T. The
	architecture is theirs. CrashDefNet's implementation is independent and based on their paper,
	which names no published code; it is not affiliated with or endorsed by the authors.
	Both architectures follow the encode--process--decode
	scheme of learned simulators \cite{battaglia2018relational,sanchezgonzalez2020learning}:
	multilayer perceptrons (MLPs) encode the features of nodes, mesh edges and contact edges into
	latent vectors of size 80, a processor updates them, and an MLP decodes the node latents into
	the targets. As described in \cite{iparraguirre2026mgnt}, the processor of MGN-T has three
	stages. Two message passing steps, graph network
	blocks \cite{battaglia2018relational} with their own parameters per step, update every edge from
	its two nodes and every node from the sum of its edges, separately for mesh and contact edges.
	Two transformer blocks of physics attention \cite{wu2024transolver,luo2025transolverpp} couple
	the whole structure. Two more message passing steps refine the result locally. All MLPs have two
	hidden layers with LeakyReLU and LayerNorm, the decoder without LayerNorm. A sinusoidal encoding
	of the rest positions \cite{vaswani2017attention}, normalised per graph, with four frequencies
	per axis, tells the transformer where a node is. The sizes follow the configuration of
	\cite{iparraguirre2026mgnt} for its deforming plate example: 2 + 2 message passing steps, 2
	transformer blocks, 4 heads, 16 tokens and about 0.5~M parameters. For their larger examples
	Iparraguirre et al.\ use more tokens, 64 for a structure of about 15{,}000 nodes and 128 for the body
	in white, where the error levels off above 32 tokens and rises below this threshold
	\cite{iparraguirre2026mgnt} (Sec.~5.2, 5.3, Table~4, Fig.~8).
	For Transolver, Wu et al.\ find the number of tokens ``easy-to-tune in the range from 32 to 256'': in
	general more tokens improve the result at a higher cost, while an extremely large number lowers it
	slightly \cite{wu2024transolver} (Sec.~4.1). Akhare et al.\ use 128 tokens on the same design
	\cite{akhare2026crash} (Sec.~6.1). The 16 tokens used here lie below all of these; more were
	not tried on this benchmark.

	Physics attention, introduced with Transolver \cite{wu2024transolver} and used in MGN-T with the
	eidetic states of Transolver++ \cite{luo2025transolverpp,iparraguirre2026mgnt}, works in three
	steps: every node is assigned with learned weights to a small number of tokens
	(16 in CrashDefNet), the tokens exchange information
	by multi-head attention \cite{vaswani2017attention}, and the result is distributed back to the
	nodes. This couples every pair of nodes at a cost that grows linearly with the number of nodes.
	As in \cite{iparraguirre2026mgnt}, only the simulated structure takes part: the pole has no share
	in the tokens and acts on the structure only through the contact edges of the message passing
	stages. The model has 512{,}537 parameters. The formulas, and the choices CrashDefNet makes where
	Iparraguirre et al.\ \cite{iparraguirre2026mgnt} leave a detail open or where its implementation
	differs from their description, are in the documentation of
	CrashDefNet.\footnote{\url{https://stofe94.github.io/crash-def-net/concepts/models/}}

	Two results from other works speak for message passing around the attention. In a preliminary
	experiment on the rollout of 2{,}000 water particles, Wu et al.\ add a Transolver layer in parallel to
	the message passing of a graph network and report a position error (MSE) of 0.0069, against 0.0182
	for the graph network alone \cite{wu2024transolver} (App.~E.4, Table~14). Puri et al., whose attention
	reaches lower errors than Transolver on every dataset they compare, conclude from the poor performance of
	Transolver without convolutions that ``the inter-point communication via Transolver's built-in
	physics-attention mechanism is not enough''; with convolutions, the input projections collect
	information from neighbouring points, ``which in turn helps the physics attention learn the global
	structure'' \cite{puri2025flare}. In MGN-T the message passing stages are this local part.

	The decoder predicts per node the velocity to the next state and the four fields, each as a
	change of its previous value. The positions follow by integration: every node moves by its
	predicted velocity, with the output interval as unit of time.

	\paragraph{Reach.} For a crash, a step of 2~ms is long. A longitudinal stress wave in steel travels about
	10~m in this time, while the load path from the pole through the beam and the crash boxes to the
	vehicle is only about 1.1~m long. Within one step the whole structure therefore feels what
	happens at the pole. This holds for the longitudinal waves that carry the axial load along beam and crash
	boxes; bending waves are dispersive and much slower, in a steel sheet of 2~mm between 0.5 and 2~kHz about 100 to
	200~m/s, 0.2 to 0.4~m per step. A network that only passes messages from node to node does not reach that
	far: with 15 steps, as in MeshGraphNets, the information travels 15 mesh edges, here about
	150~mm, while the load path is about 110 edges long. Tesán et al.\ bound the number of message passing steps for
	quasi-static problems from below by the size of the domain divided by the node spacing
	\cite{tesan2026underreaching}, far more than 15 on a load path of this length. Fortunato et al.\ measure the limit on a
	flow problem: as the mesh is refined, the one-step error of MeshGraphNets stagnates at a certain
	resolution; more message passing steps move this point, ``but the fundamental issue remains'': with 25 steps, the most they could train on one GPU, the error still does not converge. With the same 25 steps on two mesh levels, their model
	``manages to track the reference spatial convergence curve closely'' \cite{fortunato2022multiscale}
	(Sec.~5).

	Two kinds of propagation have to be told apart. The structure itself moves slowly compared
	with a stress wave: at 7~m/s a node travels at most 14~mm in a step, one to two mesh edges, so
	folds and new contacts change the geometry from one state to the next only locally, and the
	rollout carries them on from step to step. The load, in contrast, is transmitted along the whole
	load path within one step, and the force that reaches the vehicle depends on the crush in the
	same step. This coupling has to be found anew in every step, so an autoregressive model needs a
	reach over the whole structure within each step as well. In MGN-T the transformer stage connects all nodes of the structure within one step; this is the reason
	its authors give for the architecture \cite{iparraguirre2026mgnt}, and the reason for using it
	here. Other published ways are coarser mesh levels
	\cite{fortunato2022multiscale,lam2023graphcast}. A purely local model was not trained on this
	design, so the benefit is not measured here.

	\subsection{Rigid body}\label{sec:rigid}
	The vehicle is a rigid body whose motion results from the impact. Its 109 nodes are free
	nodes, and the model predicts their velocity like that of every other node. They are 0.8~\% of
	the loss nodes but carry 96~\% of the mass, so the vehicle velocity, which decides when the
	structure unloads and springs back, has little weight in a loss over the nodes; a loss term on
	its mean velocity weights it explicitly (Sec.~\ref{sec:training}). In training, the predicted
	motion is not made rigid. In the rollout, the 109 predicted displacements are replaced by one
	rigid motion before the step is applied: a translation, the mean of the predicted displacements,
	and a rotation about the centroid of the vehicle, the one that best explains the remaining
	displacements in the least-squares sense. The rotation is applied exactly, not linearised, so the
	distances between the nodes of the vehicle stay as they are: the body keeps its shape, and its
	motion follows the prediction. This corresponds to the shape matching that FIGNet applies to rigid
	objects at inference \cite{allen2023fignet}. Crashtral predicts the rigid motion of every
	part directly \cite{holzschuh2026crashtral} (Sec.~3.2); Section~\ref{sec:pros-cons} sets the
	two side by side. The restriction of the deck to a translation in $x$
	is not imposed; it is not an input of the model.

	Both measures, the loss term and the rigid motion in the rollout, follow from how this
	benchmark models the vehicle: as one rigid body of a few nodes that carries almost all the mass.
	They are a tuning to this dataset, and a useful one here, since the velocity of the vehicle
	decides when the structure unloads. Where the vehicle is part of the deformable mesh, as in a
	full-vehicle model, its mass is spread over its nodes: the loss term is then not needed, and the
	rigid motion concerns only the parts that the finite element model keeps rigid.

	\subsection{Training}\label{sec:training}
	The model is trained on single steps: the inputs are the state at $t$, the targets the state at $t+1$, in
	batches of two samples. In a rollout the inputs are the model's own predictions, which drift
	from the simulated states; a model trained on simulated inputs alone meets states in the rollout
	that it has not seen in training \cite{bengio2015scheduled,brandstetter2022message,list2025unrolled}.
	Two measures bring the states of a rollout into training: noise and scheduled sampling.

	\paragraph{Noise.} Gaussian noise ($\sigma=0.05$~mm), drawn anew for every batch, is added to
	the current positions of all free nodes. The target is adjusted by the noise, so that the
	model learns to correct the perturbation
	\cite{sanchezgonzalez2020learning,pfaff2021learning}. Here the previous velocity contains the
	noise and the velocity target is reduced by it, so that the integrated target leads back to the
	simulated next position, as Pfaff et al.\ do for first-order systems
	\cite{pfaff2021learning}. Mesh-edge features, contact edges and
	distances to the pole are rebuilt from the perturbed positions. The previous von Mises stress
	receives Gaussian noise of 5~MPa, with its target unchanged.

	\paragraph{Scheduled sampling over three steps.} Every sample at $t$ carries its three
	predecessors. For a share of the samples, the model rolls out without gradients from the
	simulated state at $t-3$ over three steps, rebuilding the contact edges at every step, and the
	rolled-out state replaces the inputs at $t$ (positions, previous velocity and fields) on all
	nodes but the pole. The target stays the simulated state at $t+1$, corrected for the
	displacement, so the model learns to bring a drifted state back onto the simulated trajectory.
	The share follows a schedule as in scheduled sampling \cite{bengio2015scheduled}: none in the
	first epoch, rising linearly to 70~\% after 12 of the 25 epochs, then constant. Whole samples
	are replaced, not single nodes, so that the drift is coherent within a sample as in a rollout.
	Two studies on B-pillars use scheduled sampling on crash data: BAT-NO raises the share of its
	predictions after a warm-up to 75~\%, and reports a final-step validation error of 0.331~mm for it,
	against 0.412~mm without predictions and 0.434~mm with a share of 25~\% \cite{li2026batno}
	(App.~D); in ReGUNet the share of simulated inputs falls linearly from 1 to 0, and the error
	grows more slowly than with simulated inputs alone \cite{li2026regunet} (Sec.~5.4).
	Near the start of a run the unroll covers only the states that exist; the undeformed state keeps
	its inputs. The method is a pushforward over three steps \cite{brandstetter2022message}, with the loss
	on the last step only; in the terms of \cite{list2025unrolled} it is an unrolling without
	gradients through the unrolled steps, whose own variant accumulates the loss over the unrolled
	trajectory.

	\paragraph{Loss.} The loss is the mean squared error of the standardised targets over the loss
	nodes and the targets a node has, plus two terms with weight 1 each, in units of the standard
	deviation of the velocity change. They add the physics that a loss over node values hardly
	sees.
	\begin{itemize}
		\item \emph{Edge stretch}: for every mesh edge the change of its length during the step,
		predicted against simulated. Rotations of an edge are free, stretching is penalised. Within
		one step, neighbouring nodes change their distance by about 0.01~mm, while the velocities
		vary by about 4~mm per step (standard deviation): a loss on the velocities alone barely
		constrains the cohesion of the mesh. The membrane stiffness acts on the time scale of the
		explicit finite element step, about 1~$\mu$s, 2{,}000 times shorter than a step of the
		model; the model cannot integrate it and has to learn its effect. Crashtral uses an
		edge loss on the whole relative displacement of the two nodes of every element edge and
		diagonal
		\cite{holzschuh2026crashtral} (Sec.~3.3); Section~\ref{sec:pros-cons} compares the two.
		\item \emph{Rigid body}: the mean velocity of the vehicle, predicted against simulated
		(Sec.~\ref{sec:rigid}).
	\end{itemize}
	Loss terms on physical quantities next to the mean squared error were used for learned
	turbulence models in \cite{list2022turbulence}.

	\paragraph{Optimisation and model selection.} Adam with learning rate $2\cdot10^{-4}$, cosine
	decay per epoch to $10^{-6}$, no weight decay, gradient clipping at norm 1, 25 epochs, seed 42.
	After every epoch the model rolls out all 13 validation runs over 50 steps from the undeformed
	state. Two criteria judge it, the position error averaged over the rollout and at its last step
	(Sec.~\ref{sec:evaluation}). Every epoch is scored by the larger of its two relative excesses over
	the best value of each criterion, and the epoch with the lowest score is selected; here the last.
	Sanchez-Gonzalez et al.\ also choose the parameters of their models by full-length rollouts on validation
	trajectories during training \cite{sanchezgonzalez2020learning} (Sec.~4.3). The loss of
	single steps is a weak guide to the rollout: in the latent surrogate models of Robertson et
	al., interventions that improve long rollouts ``often degrade conventional training metrics,
	including reconstruction and one-step prediction accuracy''; added to the noise in their latent
	space, noise on the inputs of their
	dynamics model, as recommended by MeshGraphNets, lowers the error at 15 steps by a further
	20~\% and raises it at one step by about 45~\% \cite{robertson2026latent} (Abstract,
	Sec.~5.2.4).
	The model trained in this way is called \mainmodel{} in the following.

	\paragraph{Rollout training.} CrashDefNet offers a second training method, rollout training,
	which takes the gradients through the rollout itself. The difference from the training
	above: there the loss covers one step, and the three steps of scheduled sampling that lead to its
	input run without gradients; here the loss covers several steps in a row, and the gradient flows
	back through all of them, so the model also learns how the error of one step acts on the next.
	Every epoch the runs are cut, at a random
	phase, into windows of consecutive steps, so that every sample is trained once per epoch. The
	first step of a window starts from the simulated state, with the noise; every further step
	starts from the prediction of the step before, with positions, edges and fields moved along as
	in the rollout, without cutting the gradient. The loss covers every step of the window, and
	all steps but the last are recomputed in the backward pass (activation checkpointing
	\cite{chen2016sublinear}), so that the memory grows only slowly with the window. In the terms
	of \cite{list2025unrolled} this is unrolled training with gradients through the unrolled steps;
	it is related to the rollout training of \cite{nabian2025crash}, which checkpoints every time step
	as well, and the fine-tuning over
	several steps of \cite{lam2023graphcast}. A variant, \rtmodel, was trained this way on the same
	data with windows of 4 steps for comparison (Table~\ref{tab:runs},
	Sec.~\ref{sec:rt-comparison}).

	\subsection{Rollout}\label{sec:rollout}
	The rollout starts from the undeformed state at 0~ms with the initial velocity of the deck and
	predicts 50 steps of 2~ms, up to 100~ms. Every step
	\begin{enumerate}
		\item builds the graph from the current, predicted positions: mesh-edge features, contact
		edges and distances to the pole;
		\item predicts velocity and fields of all nodes;
		\item moves the free nodes by the predicted velocity and the vehicle by its closest rigid
		motion; the pole stays at rest;
		\item feeds the prediction back as the velocity and field inputs of the next step.
	\end{enumerate}
	No state of the simulation after the initial one enters the rollout.

	\subsection{Evaluation design}\label{sec:evaluation}
	The test runs are used once, with the selected model. All metrics cover the loss nodes, i.e.\
	structure and vehicle without the pole (definitions in Supplementary S6).
	\begin{itemize}
		\item \emph{Position error} per step: the root mean square over the nodes of the Euclidean
		distance between predicted and simulated position, in mm, averaged over the test runs;
		reported as mean over the 50 steps and at the last step.
		\item \emph{Displacement} per step: the same root mean square of the simulated displacement
		since the undeformed state, i.e.\ the error of a prediction that does not move. The ratio of
		error to displacement over the rollout is given per run and pooled over the runs.
		\item \emph{RMSE-1, RMSE-all, R-RMSE} as in \cite{iparraguirre2026mgnt}: squared errors per
		coordinate component averaged over nodes, components, steps and runs before the root; RMSE-1 for
		single steps from the simulated state, RMSE-all over the rollout, R-RMSE divided by the
		largest absolute value of the simulated quantity in the run.
		\item \emph{Relative L2}, per step and run as computed by the evaluation script of the PhysicsNeMo
		crash example \cite{nvidia_physicsnemo_crash}:
		$\lVert\hat{\mathbf{X}}_t-\mathbf{X}_t\rVert/\lVert\mathbf{X}_t\rVert$ over nodes and
		components on absolute coordinates, averaged over the runs and then over the steps. It depends
		on the origin of the coordinates: the nodes lie about 0.5~m from it, so a relative L2 of 0.01
		corresponds to about 5~mm of Euclidean error.
		\item \emph{Physical quantities}: velocity of the vehicle and the time of its reversal, the force on the vehicle (its mass times its acceleration), the penetration of the structure into the pole, and
		the length change of the mesh edges.
	\end{itemize}
	Stability is shown through the training, whose validation rollouts are evaluated after every
	epoch, and through the error of the test rollouts relative to the displacement each run has
	reached (Sec.~\ref{sec:stability}).

	\begin{table}[htbp]
		\centering
		\caption{The two trained models: same data, same MGN-T, same loss terms and noise, both
		trained on one NVIDIA RTX A4000 (16~GB). The results in this work are those of \mainmodel{}
		unless stated otherwise.}
		\label{tab:runs}
		\begin{tabular}{L{2.6cm}L{8.4cm}L{3.4cm}}
			\toprule
			Model & Training & Selected epoch, time \\
			\midrule
			\mainmodel & single steps with noise and scheduled sampling over three steps; 25 epochs, batch 2, learning rate $2\cdot10^{-4}$ & 25 of 25, 7.3~h \\
			\mbox{\rtmodel} & rollout training over windows of 4 steps; 50 epochs, batch 4, learning rate $2.8\cdot10^{-4}$ & 34 of 50, 8.1~h \\
			\bottomrule
		\end{tabular}
	\end{table}

\section{Results \& Discussion}\label{sec:results}
	\subsection{Accuracy over the rollout}\label{sec:accuracy}
	\begin{table}[htbp]
		\centering
		\caption{Test split, 14 runs, 50 steps from the undeformed state.}
		\label{tab:results}
		\begin{tabular}{L{8.5cm}L{5.5cm}}
			\toprule
			Metric & Value \\
			\midrule
			Position error, mean over the steps / last step & 11.5 / 18.6~mm \\
			RMS displacement of the simulation, mean / last step & 117 / 163~mm \\
			Relative L2, mean / last step & 0.0237 / 0.0379 \\
			Position RMSE-1 / RMSE-all & 0.241 / 6.76~mm \\
			Error / displacement over the rollout, pooled & 9.5~\% \\
			von Mises stress RMSE-1 / RMSE-all / R-RMSE-all & 26.1~MPa / 99.9~MPa / 11.9~\% \\
			Mesh edge length error, step 1 / 10 / 25 / 50 & 0.03 / 0.13 / 0.28 / 0.82~mm \\
			Rigid body position error, step 10 / 25 / 50 & 2.8 / 10.8 / 15.2~mm \\
			\bottomrule
		\end{tabular}
	\end{table}

\begin{figure}[htbp]
		\centering
		\includegraphics[width=\linewidth]{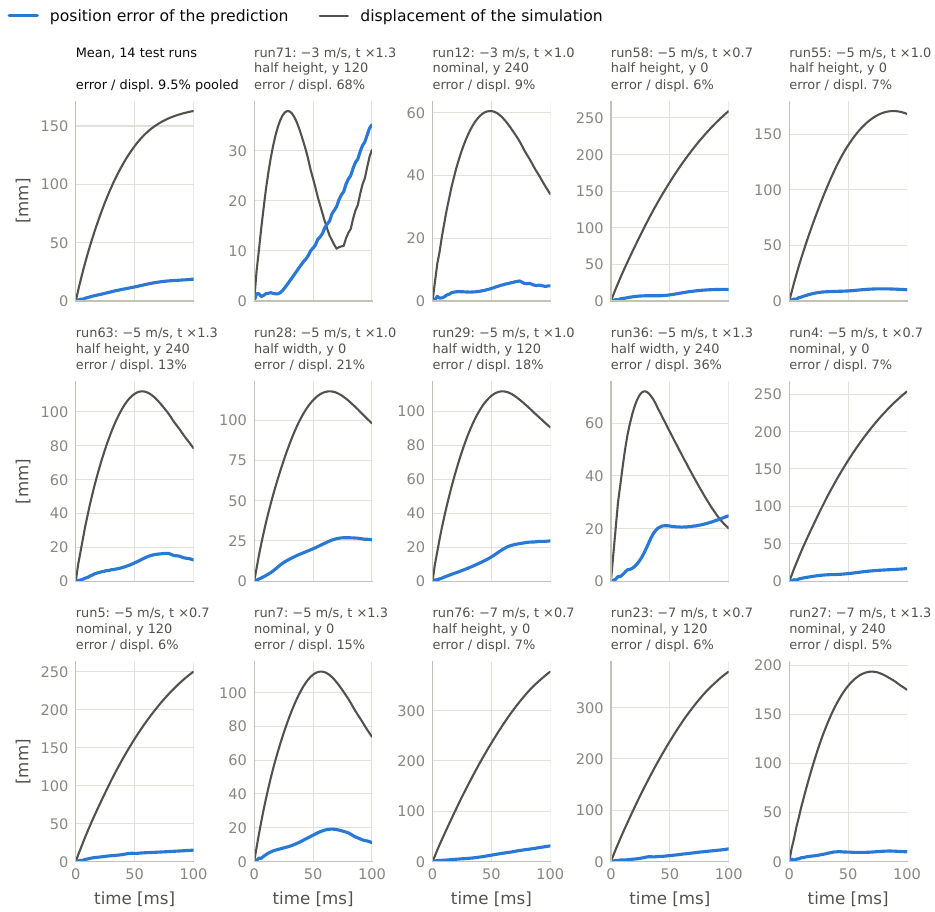}
		\caption{Position error of the prediction and displacement of the simulation since the
		undeformed state, per step: mean of the 14 test runs and every test run. The displacement
		is the error of a prediction that does not move. Titles: run, initial velocity, thickness
		factor, geometry, pole position $y$ [mm], and the ratio of the RMS error to the RMS
		displacement over the rollout. \datacredit}
		\label{fig:error}
	\end{figure}

	Table~\ref{tab:results} summarises the test metrics. Over the 50 steps the position error
	averages 11.5~mm and reaches 18.6~mm at 100~ms, when the simulated structure has moved by
	163~mm (root mean square over the nodes). Pooled over runs and steps, the error is 9.5~\% of the
	displacement; per run the ratio ranges from 5 to 68~\% (median 7.8~\%, Fig.~\ref{fig:error}).
	The error grows by about 0.5~mm per step over the first 30 steps, which hold the first contact,
	the folding of the crash boxes and the main load, and by 0.2~mm per step over the last 20. A
	single step from the simulated state has an error of 0.24~mm per component (RMSE-1), the
	rollout 6.76~mm (RMSE-all): nearly all of the rollout error is accumulated over the steps, not
	made in one of them. Validation and test agree (validation 11.4 / 20.6~mm, mean / last step).
	The error of a run hardly depends on how far it moves, so relative to the displacement it is
	largest in the runs that move least. With 14 test runs, the influence of the individual factors of
	the design can only be observed, not quantified (per-run values in Supplementary S2).

\begin{figure}[htbp]
		\centering
		\includegraphics[width=\linewidth]{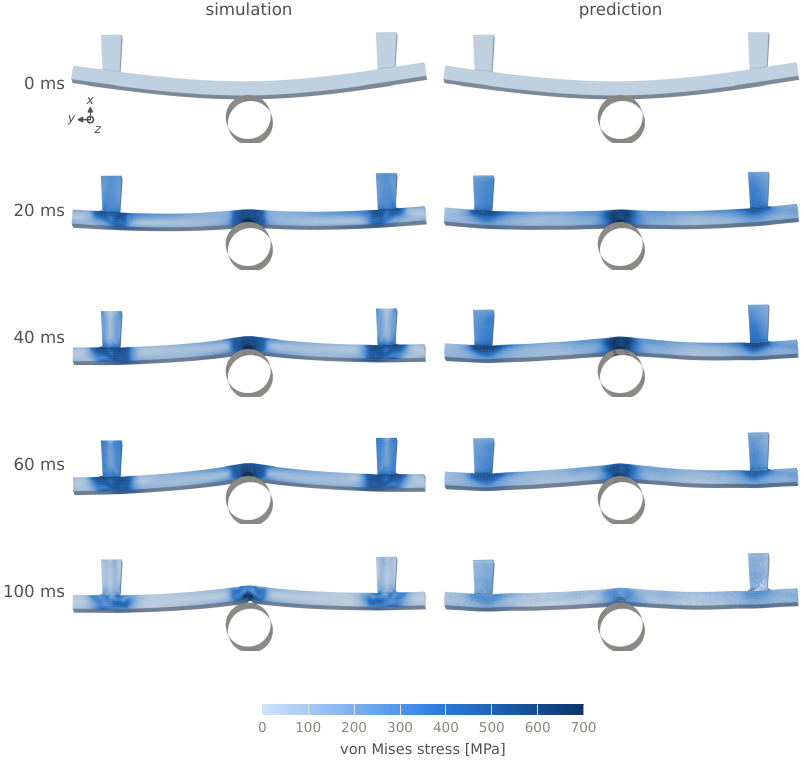}
		\caption{Simulation and prediction of run7 ($v_x=-5$~m/s, thickness $\times 1.3$, nominal
		geometry, pole at $y=0$), one of the two median test runs by the mean position error
		(12.3~mm), from above, coloured by the von Mises stress. The vehicle reverses at 58~ms in
		the simulation and at 56~ms in the prediction. \datacredit}
		\label{fig:snapshots}
	\end{figure}

	The fields are predicted along with the motion. The von Mises stress has an error of 26.1~MPa
	after a single step and 99.9~MPa over the rollout, 11.9~\% of the largest simulated stress of a
	run. Over the rollout the mean stress of the membrane part has an error of 43.2~MPa, the
	bending stress 100.5~MPa, and the equivalent plastic strain 0.016 (0.0008 after the first step,
	0.024 at 100~ms). In the median run (Fig.~\ref{fig:snapshots}) the prediction follows the
	bending of the beam around the pole, the stress distribution and the springback; the largest
	visible difference is at the joint of the crash box on the right to the beam in the rebound
	(Sec.~\ref{sec:plausibility}).

	\subsection{Stability}\label{sec:stability}
	The literature on learned simulation describes rollouts as stable in words, for mesh-based
	simulation \cite{pfaff2021learning} and for crash \cite{nabian2025crash,curtosi2026crash}; in
	\cite{li2026batno} the error of the scalar responses ``remains bounded and does not exhibit
	explosive accumulation''. Akhare et al.\ list the autoregressive rollout on the bumper beam as
	unstable and report that on a car it maintains accuracy over 14 steps and becomes divergent
	over 25 \cite{akhare2026crash} (their
	Table~2 and Sec.~6.1). Quantitative
	criteria exist for benchmarks of partial differential equations, as thresholds on the accuracy
	\cite{brandstetter2022message,list2025unrolled,lippe2023pderefiner}, and a rollout can stay stable
	long after it has stopped being accurate: ``the models we consider here are stable for much longer
	than they remain accurate to the ground truth'' \cite{lippe2023pderefiner} (App.~E.8). Robertson
	et al.\ draw the same line: beyond about 15 steps their predictions lose the exact
	correspondence with the ground truth but ``remain on the solution manifold rather than diverging
	into unrealizable states'', and ``physically plausible predictions remain usable for further
	analysis even without pointwise accuracy, while physically implausible predictions generally are
	not, regardless of their VRMSE'' \cite{robertson2026latent} (Sec.~5.2.6). This work therefore
	shows stability in two ways, and physical plausibility separately
	(Sec.~\ref{sec:plausibility}).

\begin{figure}[htbp]
		\centering
		\includegraphics[width=0.62\linewidth]{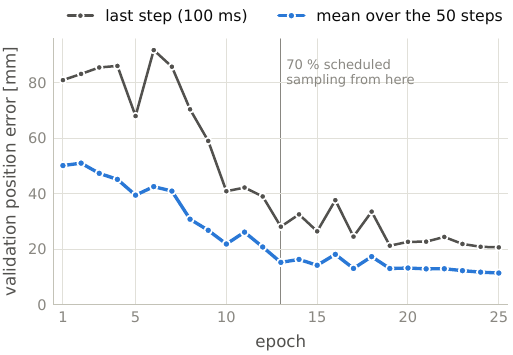}
		\caption{Position error of the rollouts of the 13 validation runs over 50 steps from the
		undeformed state, after every epoch of the training of \mainmodel. \datacredit}
		\label{fig:training}
	\end{figure}

	\paragraph{The validation error falls over the training.} After every epoch the model rolls out all 13 validation runs
	over 50 steps from the undeformed state (Fig.~\ref{fig:training}). The mean position error of
	these rollouts falls from 50.1~mm after the first epoch to 11.4~mm after the last, at the last
	step from 81.0 to 20.6~mm. Neighbouring epochs scatter, but in no epoch does a rollout grow
	towards extreme values, not even after the first, which trains on single steps without
	scheduled sampling: its error, 50 and 81~mm, is below the displacement of the validation runs,
	100~mm on average and 127~mm at the last step.

	\paragraph{The error stays below the displacement.} In this work a rollout diverges when its error exceeds the
	largest displacement the run has reached, so that the prediction has left the motion of the structure. In every test run and at every step, the error is below the largest displacement the run has reached up to that step:
	\[
		e_t < \max_{s \le t} d_s ,
	\]
	with the position error $e_t$ and the displacement $d_s$ of Supplementary S6. The largest ratio of
	the two sides in a run is 0.14 in the median run and 0.93 at worst, in run71 (Fig.~\ref{fig:error}). On average the error grows by 0.5~mm per step
	over the first 30 steps and by 0.2~mm per step over the last 20; it keeps growing in the runs
	that are still being crushed at 100~ms (run23, run76) and in run71. In the worst runs the error
	at 100~ms is about as large as the displacement that remains: run71 and run36 spring back to a
	net displacement of 30 and 20~mm and end with errors of 35 and 25~mm. The rollout is inaccurate there, not unstable. The criterion separates a rollout that does not diverge from one that does; Sections~\ref{sec:accuracy} and \ref{sec:plausibility} measure how accurate it is.

	\paragraph{What the method contributes.} The method is built against the drift of a rollout.
	Noise and scheduled sampling put drifted states into the training and teach the model to lead
	them back to the simulated trajectory (Sec.~\ref{sec:training}). Contact edges and the distance
	to the pole are rebuilt from the predicted geometry, so a drifted state receives the contact of
	its own geometry instead of that of the simulation (Sec.~\ref{sec:graph}). The fields fed back
	carry the state of the material from step to step (Sec.~\ref{sec:physics}), the loss term on
	the edge length holds the mesh together, and the vehicle stays a rigid body
	(Sec.~\ref{sec:rigid}). This work shows the result of the method as a whole; it does not
	separate the contributions of its elements.

	\subsection{Physical plausibility}\label{sec:plausibility}
\begin{figure}[htbp]
		\centering
		\includegraphics[width=\linewidth]{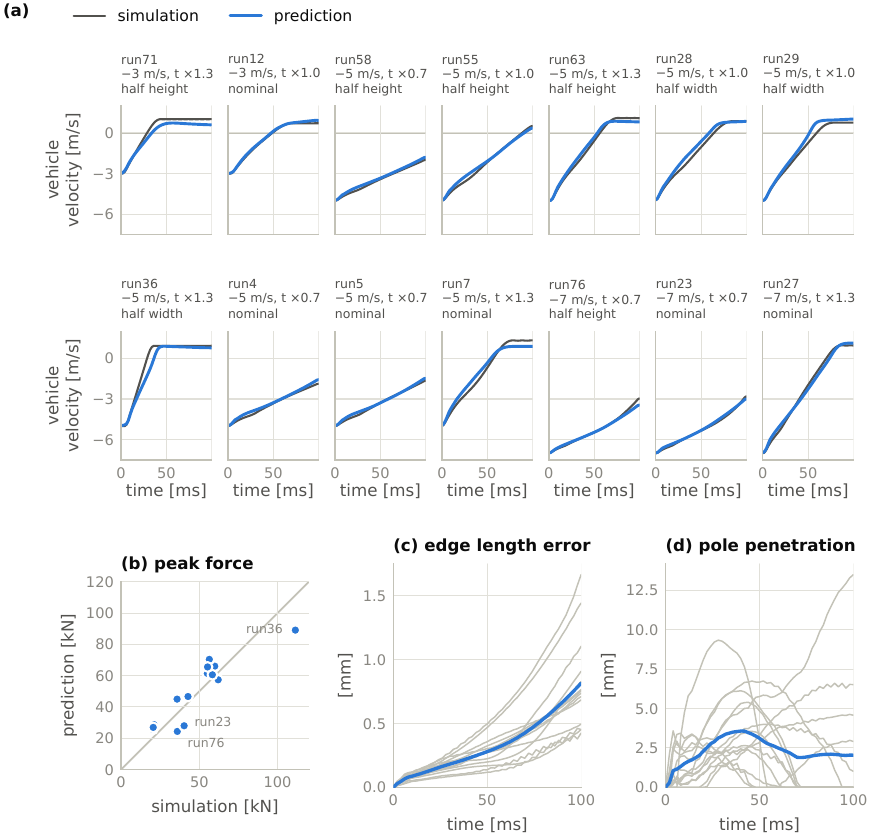}
		\caption{Physical quantities of the 14 test runs. (a) Velocity of the vehicle in $x$;
		positive: the vehicle springs back. (b) Peak force on the vehicle, the largest 10~ms
		moving mean of 500~kg times its acceleration, one point per run. (c) RMS length error of
		the mesh edges and (d) largest penetration of the structure into the pole, per step: every
		run (grey) and the mean of the runs (blue); the simulation does not penetrate. \datacredit}
		\label{fig:physics}
	\end{figure}

	\paragraph{Springback.} The vehicle reverses in all 9 test runs in which it reverses in the
	simulation and keeps moving forward in the other 5 (Fig.~\ref{fig:physics}a). The reversal
	comes on average 0.1 frames late, with a mean absolute deviation of 2.1 frames (4.2~ms). The
	velocity of the vehicle has an RMS error of 0.24~m/s, averaged over the runs. At 100~ms the rebound speed is 0.09~m/s
	too low on average, most in the thick runs with strong rebound (run7: 0.88 instead of
	1.32~m/s, run71: 0.60 instead of 1.02~m/s). In the test runs the reversal follows the thickness: the 5 runs without
	it are exactly those with the factor 0.7, so the count alone says little; the time of the reversal and the
	rebound speed carry the information.

	\paragraph{Force.} The peak force on the vehicle, the largest 10~ms moving mean of its mass
	times its acceleration, is on average 5, 13 and 6~\% too high for the thickness factors 1.3,
	1.0 and 0.7 (Fig.~\ref{fig:physics}b); its mean absolute deviation is 21~\%. Among the thin runs the two fast ones are too soft
	(run23: 28 instead of 40~kN, run76: 24 instead of 36~kN) and the three slower ones 27 to 36~\%
	too stiff. Within 10~ms the predicted force fluctuates more than the simulated one (RMS
	deviation from its 10~ms mean, averaged over the runs, 4.7 against 3.1~kN), so single frames overshoot.

	\paragraph{Mesh cohesion.} The RMS length error of the mesh edges grows from 0.03~mm after one
	step to 0.82~mm at 100~ms (Fig.~\ref{fig:physics}c). It concentrates at the joint of the crash
	boxes to the beam: in the reversing runs the crash boxes open there, at flange and spot welds,
	5 to 15 frames after the reversal. At 100~ms the 99th percentile of the length change of the
	crash-box edges is 2.7 to 8.7~mm in the prediction and 0.04 to 2.7~mm in the simulation, that
	of the beam edges 0.6 to 4.6 against 0.1 to 0.7~mm.

	\paragraph{Contact with the pole.} Summed over the 14 test runs, the number of beam nodes within
	20~mm of the pole agrees with the simulation within 7~\% at 4, 10, 20, 40 and 60~ms; at 80 and
	100~ms it is 15 and 21~\% lower. The time at which the contact opens differs from run to run, in
	both directions.

	\paragraph{Penetration.} The simulation keeps the structure outside the pole; in the
	prediction nodes enter it. The largest penetration of a run is 5.1~mm on average (1.6 to
	13.5~mm); from step 10 on it averages 1.9 to 3.6~mm per step over the runs (Fig.~\ref{fig:physics}d). The contact edges and the
	distance to the pole are inputs, but nothing in the rollout enforces the contact constraint.

	\subsection{Relation to the results of Akhare et al.}\label{sec:comparison}
	Akhare et al.\ report a relative L2 test error on their test split of the same design, the
	position error of their Fig.~5 \cite{akhare2026crash} (their Table~3); the README of the example
	they name as their code lists these values in its section ``Models'', under the heading
	``One-shot comparison'' \cite{nvidia_physicsnemo_example}. Their values are lower than the
	relative L2 of CrashDefNet (Table~\ref{tab:results}), with the one-shot models of that
	heading, which predict all states at once; they list the autoregressive rollout on this design as unstable (their Table~2). Which nodes the relative L2 covers changes its value
	(Supplementary S6), and a controlled comparison would need the time schemes trained on the same
	data, split and outputs. The results therefore stand next to each other as a placement, not as a
	ranking.

	The two set-ups differ in several respects that bear on these numbers:
	\begin{itemize}
		\item \emph{Time scheme.} One-shot and time-conditional prediction compute the states from the
		initial state and the design parameters, without feeding predictions back; in CrashDefNet every
		state follows from the predicted one before it, with contact taken from the predicted geometry.
		\item \emph{Metric.} The ratio per step and run is that of the evaluation script of the
		PhysicsNeMo crash example \cite{nvidia_physicsnemo_crash}, the example Akhare et al.\ name as
		their code \cite{akhare2026crash}; here it is averaged over the runs and then over the steps
		(Supplementary S6).
		\item \emph{Outputs.} Their paper evaluates positions, and velocity and acceleration at probe
		points of the car; the bumper beam configurations of the example predict the positions, the
		plastic strain and the von Mises stress \cite{nvidia_physicsnemo_example} (commit 22bb35e).
		CrashDefNet predicts positions, velocity and four fields.
		\item \emph{Contact.} The context projector of their model ``processes geometry, global parameters, and
		boundary conditions'' (their Sec.~2.3); in the configurations of the example the global
		parameters are the velocity, the thickness factor and the pole position. CrashDefNet rebuilds
		contact edges and the distance to the pole at every step.
		\item \emph{Data.} The same design, computed independently (Sec.~\ref{sec:generation}); both
		test splits hold 10~\% of the runs, but not necessarily the same ones, and which nodes their
		metric covers (for example the rigid body) is not stated.
		\item \emph{Model and cost.} 0.51~M parameters here, 3.7 to 5.7~M for their models in the car
		configuration (their Table~4); on the bumper beam their Table~2 gives 1 to 37~s per epoch,
		depending on the time scheme \cite{akhare2026crash}. The 25 epochs of CrashDefNet take 7.3~h on
		one GPU (Sec.~\ref{sec:cost}).
	\end{itemize}

	\subsection{Rollout training}\label{sec:rt-comparison}
	The variant \rtmodel{} shows what the second training method of CrashDefNet reaches on the same
	data (Table~\ref{tab:rt}). Its rollout does not diverge either. It is less accurate in the positions
	and in the cohesion of the mesh and enters the pole further, while the force on the vehicle
	fluctuates less than in \mainmodel{} and less than in the simulation (3.1~kN). Its single-step
	error is nearly the same, so the difference arises in the rollout, in line with the observation
	that ``one step prediction (equivalently: the loss metric) is only a weak indicator of
	long-rollout performance'' \cite{robertson2026latent}. The two trainings also
	differ in batch size, number of epochs and learning rate (Table~\ref{tab:runs}): the
	comparison shows what each reaches here, not a ranking of the two methods. Other studies find
	unrolled training with gradients the more accurate one: Nabian et al.\ for rollout training against
	one-step training, while their time-conditional model ``achieves comparable accuracy with smaller
	standard deviation'' \cite{nabian2025crash}, List et al.\ for differentiable unrolling, with an accuracy
	of non-differentiable unrolling that ``comes close'' \cite{list2025unrolled}. On B-pillars over 12
	steps, Li et al.\ compare the methods directly: scheduled sampling ``provides a robust intermediate solution,
	while full rollout training yields the best performance''; matching the training to the inference, they
	conclude, helps ``when the prediction horizon is modest and the underlying dynamics are learnable
	without severe compounding instability'' \cite{li2026regunet} (Sec.~5.4). In the prediction setups of List et al., without a numerical solver as
	here, non-differentiable unrolling ``performs better than both alternatives for smaller network
	sizes''; over the setups of their Fig.~14 it improves on one-step training by 41~\%, and gradients by a further
	30~\% \cite{list2025unrolled} (Sec.~4.2). For other domains than theirs, chaotic systems close to fluid mechanics, they see ``no inherent
	guarantee that our results will straightforwardly transfer'' \cite{list2025unrolled} (Sec.~5).

	For long horizons List et al.\ raise the number of unrolled steps in a curriculum that starts with
	one step, while their case with three steps needed none \cite{list2025unrolled} (Sec.~2.6, 3.1);
	GraphCast is trained on one step and then on 2 to 12 \cite{lam2023graphcast} (Suppl.~4.5).
	\rtmodel{} trains on windows of 4 steps from the first epoch; what a curriculum would change is not
	shown here. Its training took 13.0~GiB of GPU memory at batch 4, that of \mainmodel{} 5.2~GiB at batch 2
	(Table~\ref{tab:rt}).

	\begin{table}[htbp]
		\centering
		\caption{Test split, 14 runs: \mainmodel{} and \rtmodel{}.}
		\label{tab:rt}
		\begin{tabular}{L{8.3cm}L{2.7cm}L{2.7cm}}
			\toprule
			Metric & \mainmodel & \rtmodel \\
			\midrule
			Position error, mean over the steps / last step & 11.5 / 18.6~mm & 15.9 / 26.3~mm \\
			Relative L2, mean over the steps & 0.0237 & 0.0319 \\
			Position RMSE-1 & 0.241~mm & 0.253~mm \\
			Mesh edge length error at 100~ms & 0.82~mm & 1.20~mm \\
			Largest penetration into the pole per run, mean (max) & 5.1 (13.5)~mm & 7.2 (22.0)~mm \\
			Reversal of the vehicle, runs / mean deviation & 9 of 9 / $+0.1$ frames & 9 of 9 / $+0.9$ frames \\
			Force fluctuation within 10~ms (simulation 3.1~kN) & 4.7~kN & 2.4~kN \\
			GPU memory in training & 5.2~GiB & 13.0~GiB \\
			\bottomrule
		\end{tabular}
	\end{table}

	\subsection{Computational cost}\label{sec:cost}
	The training took 7.3~h for 25 epochs on one NVIDIA RTX A4000 (16~GB), with 5.2~GiB of GPU
	memory and 11.8~GiB of main memory. An epoch with scheduled sampling took 20~min, the first
	epoch without it 9.5~min: the three unrolled steps without gradients double the cost of an
	epoch. The rollout of the 14 test runs over 50 steps took 118~s on the same GPU, including
	writing the results, about 8~s per run. The simulations took 26 to 49~min per run on one core of
	an AMD EPYC 7402P. The ratio of the two, 26 to 49~min of simulation against 8.4~s (118~s for 14 runs) of
	prediction per run, is about 180 to 350; on different hardware, one GPU against one CPU core, it
	indicates the order of magnitude only, and the model needs the simulations of its
	training design first.

	\subsection{Relation to open points in the literature}\label{sec:open-points}
	Several works on learned crash simulation name open points that this work takes up. Each is quoted with its place in the source. Only the first concerns the same design; the others
	were raised on other data, so the results here take them up but do not settle them.

	\paragraph{The autoregressive rollout on this design.} Akhare et al.\ report: ``The
	autoregressive (AR) rollout was found to exhibit significant instability for the bumper beam
	case ($T = 50$). While accuracy is maintained for shorter trajectories in the car crash scenario
	($T = 14$), the model becomes divergent for extended rollouts ($T = 25$), indicating that AR
	unrolling is inherently unstable due to error accumulation for long-horizon dynamics prediction
	in crash events'' \cite{akhare2026crash} (Sec.~6.1). Their analysis names the mechanism a rollout
	has to deal with, error accumulation, and it is the problem the method of this work is built
	against (Sec.~\ref{sec:stability}). Their set-up and the one here differ. Their autoregressive
	strategy predicts the acceleration from the two previous states and unrolls the whole run: ``During
	training, the entire trajectory is unrolled from the initial condition $x(0)$'' (Sec.~4.1). Their
	Table~1 rates the training stability of this strategy as low. The same table gives teacher forcing,
	which trains on single steps, a high training stability but also a high error propagation at
	inference. On the bumper beam their Table~2 gives teacher forcing a validation error (MSE) of 0.3, against $4.12\times 10^{-3}$ for the time-conditional
	and $5.42\times 10^{-3}$ for the one-shot scheme \cite{akhare2026crash}. CrashDefNet trains on
	single steps as well, with noise and scheduled sampling over three steps, on the contact and
	material state of Section~\ref{sec:physics}; on the same design, with data computed independently
	with the recipe of PhysicsNeMo, the validation error falls over the training, and the rollout does not diverge over the whole impact in any of the 14 test runs (Sec.~\ref{sec:stability}). This does not contradict what
	they observed; it adds a set-up in which the autoregressive rollout on this design does not diverge, with the modelling and training described here.

	\paragraph{Single-step training and the cost of unrolling.} Nabian et al.\ find that rollout
	training and the time-conditional scheme ``achieve accurate and stable predictions'' and that
	one-step training, ``while offering a balance between efficiency and accuracy, exhibits faster
	error accumulation due to the absence of multi-step supervision'' (Analysis); rollout training
	``is computationally more intensive during training but offers superior fidelity in transient
	prediction'' \cite{nabian2025crash}. MGN-T ``is trained using teacher-forced 1-step predictions''
	and rolls out a body in white over 45 steps \cite{iparraguirre2026mgnt} (Sec.~3.4, Table~1). The
	training of \mainmodel{} in this work stays on single steps as well
	and brings the drift of the rollout into the training by scheduled sampling: for a share of
	the samples, the inputs are the model's own rollout over the three steps before, without
	gradients through it (Sec.~\ref{sec:training});
	it needs one GPU (Table~\ref{tab:resources}).

	\paragraph{Velocity and stress.} Nabian et al.\ name velocity and acceleration terms in the loss,
	and training data with stress and damage, as future work \cite{nabian2025crash} (Conclusion).
	CrashDefNet predicts the velocity and four fields of the material state at every node, with a loss
	term on the velocity of the vehicle (Sec.~\ref{sec:training}, \ref{sec:plausibility}).

	\paragraph{The history of the material.} A survey of learning in plasticity, centred on material
	modelling and characterisation, notes that the
	applications of the most frequently used approach, artificial neural networks, ``generally rely on
	non-temporal datasets for single time-step predictions, thereby neglecting history-dependent
	effects, which is inappropriate for path-dependent materials'', and that this motivates recurrent
	networks, which capture path dependency \cite{bakhshan2026plasticity} (Sec.~4.8). A single
	time-step prediction there gives the response from the current state alone. CrashDefNet is
	trained on single steps as well, but in its rollout the plastic strain is part of the state that every step passes on to the next; like the hidden state of a recurrent network, it carries the
	history of the material, here as one scalar per node, which suffices for the isotropic
	hardening of this benchmark (Sec.~\ref{sec:physics}).

	\paragraph{Long horizons and reproducibility.} CarCrashNet names ``long-horizon rollout
	prediction'' as future work (App.~B) and observes in its review of the field that
	``reproducibility remains limited: many studies rely on restricted industrial datasets or
	narrowly defined component case studies, making cross-paper comparison difficult''
	\cite{elrefaie2026carcrashnet} (App.~A). This work predicts the whole impact autoregressively
	on a public design, with dataset, code and configurations public.

	\paragraph{Contact edges at the scale of a crash.} The contact edges of MeshGraphNets, at the
	radius a crash step needs, would outnumber the mesh edges by a factor of about two to four on
	this benchmark; CrashDefNet's rule keeps 7 to 18 times fewer, measured on the simulated
	states of three test runs, undeformed and at 100~ms (Sec.~\ref{sec:graph}).

	\paragraph{Resources.} Table~\ref{tab:resources} sets the training resources of the
	autoregressive crash studies side by side. The problems differ in size, so the table shows the
	order of the resources, not a ranking.

	\begin{table}[htbp]
		\centering
		\footnotesize
		\caption{Training of autoregressive crash surrogates, as stated in the sources.}
		\label{tab:resources}
		\begin{tabular}{L{3.2cm}L{4.1cm}L{3.1cm}L{3.5cm}}
			\toprule
			Work & Training & Hardware & Problem \\
			\midrule
			This work & single steps with noise and scheduled sampling; 25 epochs, 7.3~h & one NVIDIA RTX A4000 (16~GB) & bumper beam, 18{,}712 nodes, 50 steps \\
			Iparraguirre et al.\ \cite{iparraguirre2026mgnt} & teacher-forced single steps & one NVIDIA RTX 4090 (24~GB) & body in white, about 100{,}000 nodes, 45 steps \\
			Nabian et al.\ \cite{nabian2025crash} & rollout training as main scheme; 8{,}000 epochs of about 110~s each on the original mesh (multiscale MGN: 16~s) & 8 NVIDIA H100 & body in white, FE model of about 400{,}000 nodes, MGN graph of 84{,}862 nodes, 14 steps \\
			Curtosi et al.\ \cite{curtosi2026crash} & one full rollout per optimisation step & 8 NVIDIA H100 & full vehicle, about 280{,}000 nodes, 15 steps \\
			\bottomrule
		\end{tabular}
	\end{table}

	\subsection{Interpolation within the design and geometry-aware generalisation}\label{sec:generalisation}
	\paragraph{What the test measures.} The split of Section~\ref{sec:generation} is random over a
	full factorial design, so every factor level and every geometry of the test runs occurs in
	training: each of the three test geometries 18 to 22 times. Every combination of geometry and thickness in the test occurs in training as well. For every test run, six to ten training runs differ from it
	in one factor only. The five geometries are, moreover, one mesh scaled along $y$
	or $z$, with the same elements and nodes. The test therefore measures interpolation within the
	design, new combinations of known levels on a known mesh. It does not measure how the model
	generalises to a geometry it has not seen.

	For the aims of this work, this is the appropriate test. It shows the autoregressive rollout over
	the whole impact (Sec.~\ref{sec:stability}), and it is the setting in which the results stand
	next to those of Akhare et al., who split the same design 80/10/10~\%
	\cite{akhare2026crash} (Sec.~5.1); a random split of this design puts every geometry
	into training. Showing whether a model generalises across geometry needs other data: designs whose
	geometry varies beyond the scaling of one mesh, and splits that hold out geometries or factor
	levels. On the present design, a first step would hold out whole levels, one thickness, one
	velocity or one geometry; holding out one of the outer geometries asks for extrapolation.

	\paragraph{Towards a geometry-aware model.} The goal is a geometry-aware model, one that predicts
	the deformation of a structure it has not seen in training. The deforming plate benchmark of
	MeshGraphNets \cite{pfaff2021learning} has been used for varying geometries, mesh topology and
	boundary conditions \cite{iparraguirre2026mgnt}. In the subset of its original splits that
	CrashDefNet uses (100, 30 and 20 trajectories), every trajectory has a mesh of its own, and none
	of the 20 test meshes occurs in training. Pfaff et
	al.\ report that their model ``generalizes well outside of the training distribution, with
	respect to underlying system parameters, mesh shapes, and mesh size''
	\cite{pfaff2021learning} (Sec.~5). The benchmark is
	quasi-static, a hyperelastic plate on a tetrahedral mesh deformed by a kinematic actuator; it
	carries no shells with a thickness, no material parameters, no plastic state, no initial
	velocity and no deck. The physical modelling of this work needs exactly these
	(Sec.~\ref{sec:physics}, \ref{sec:graph}): the contact gap between shell surfaces, the
	membrane and bending stress, the plastic strain, thickness and yield stress on nodes and mesh
	edges, and the vehicle as a rigid body. Testing geometry-aware generalisation with this
	modelling therefore requires crash data of its own: realistic crash load cases whose geometry
	varies, generated with decks that supply these quantities. Data of this kind exist at the
	scale of full vehicles: Crashtral simulates ten vehicles, converted from LS-DYNA to OpenRadioss,
	and varies their shape by ``smooth mesh morphing along five axes''; two of the vehicles are held
	out from pretraining \cite{holzschuh2026crashtral} (Sec.~4, 5.3.2). The paragraph \emph{Several vehicles} below returns to this.

	\paragraph{Designs of experiments and the physical modelling.} The recent work on learned crash
	simulation scales the methods towards bodies in white and full vehicles, with $10^5$ nodes
	\cite{iparraguirre2026mgnt} and more \cite{nabian2025crash,akhare2026crash,curtosi2026crash}. Its
	datasets are designs of experiments of the kind a CAE engineer runs on one vehicle. MGN-T
	varies the thicknesses of absorber and bridge of a body in white \cite{iparraguirre2026mgnt};
	the body in white of Nabian et al.\ and Akhare et al.\ varies the thicknesses of 33 front-end
	parts by $\pm 20$~\% \cite{nabian2025crash,akhare2026crash}; the full vehicle of Curtosi et al.\
	varies the pole position, two sill thicknesses and five geometric morphs
	\cite{curtosi2026crash}; the vehicle campaigns of CarCrashNet vary the impact velocity and two
	groups of thicknesses \cite{elrefaie2026carcrashnet}. The geometry of a whole vehicle varies in
	SHIFT-Crash, on which the authors of CarCrashNet test their models as well: 5{,}183 runs with six
	parameters, among them the length of the front rail and of the cabin, the width of the vehicle and the
	height of the roof, predicted from the undeformed mesh; in all of them the vehicle keeps ``the same
	underlying vehicle topology and frontal load-path architecture'' \cite{elrefaie2026carcrashnet}
	(App.~F). The other studies cited here whose geometry varies more concern single components: morphs of a
	B-pillar, predicted step by step \cite{li2026regunet,li2026batno}, and component shapes from CAD parameters or cross-sections,
	predicted in their final state \cite{li2026maskmorph,tao2025ladeep}; for an unseen
	cross-section of a stretch-bent profile, Tao et al.\ report that ``while the
	LaDEEP exhibits some zero-shot capabilities, there is room for improvement'', and that fine-tuning ``significantly
	enhances performance''
	\cite{tao2025ladeep}. The large-scale studies describe the scope of their results: the ability
	of MGN-T ``to generalise to unseen thickness
	configurations depends on the diversity and coverage of the training data'', with ``promising
	extrapolation capabilities in the moving-wall experiments'', while the performance outside the
	training distribution ``cannot be guaranteed'' \cite{iparraguirre2026mgnt}
	(Sec.~6.1); the model of Nabian et al.\ ``generalizes well to unseen parameter variations'', while
	``its capacity to
	extrapolate to radically different geometries or materials is a subject for future study''
	\cite{nabian2025crash} (Conclusion); Akhare et al.\ name the training ``across a more diverse range
	of automotive architectures and impact scenarios'' as future research \cite{akhare2026crash}
	(Sec.~7); Curtosi et al.\ report on an ``in-distribution test set''
	\cite{curtosi2026crash} (Sec.~6).

	Within such a design, the geometry and the paths along which load and contact travel change
	little from run to run, so a model can take much of the variation from the data. Data of this
	kind cannot show whether a model generalises across geometries. For a geometry-aware model, this work expects that more of the physics
	has to enter the data and the model, so that what the model learns on one structure carries
	over to the next: contact from the current geometry, the state of the material, the properties
	of elements and parts, and a prediction that follows the load path step by step. This is why CrashDefNet concentrates on the physical modelling of the deformation process and on the autoregressive rollout over the whole load case.

	\paragraph{Several vehicles.} Crashtral trains one model on several base geometries: it is
	pretrained on simulations ``of eight base vehicles'', and two further vehicles are held out
	\cite{holzschuh2026crashtral} (Sec.~1, 5.3.2). Its authors distinguish the two kinds of test:
	``Generalizing to a new vehicle therefore requires transferring the physics to a different
	structure, not interpolating between nearby designs'' \cite{holzschuh2026crashtral} (Sec.~4), and
	they adapt the model to a held-out vehicle with simulations of it. They measure a method by ``the
	factor by which fine-tuning Crashtral reduces the number of simulations needed to reach a given
	accuracy, compared with training from scratch'' \cite{holzschuh2026crashtral} (Sec.~1). Their measure compares a pretrained model with one trained from scratch.

	A measure of the same kind could later answer a different question about CrashDefNet, which is not
	studied here: does its physical modelling (Sections~\ref{sec:physics} and \ref{sec:graph}) help a
	model to carry over to a new structure? To test this, two models of this work, one with and one
	without that modelling, would be adapted to a structure not seen in training, and the number of
	simulations each needs for the same accuracy would be compared.

	\subsection{The autoregressive scheme and what it requires}\label{sec:pros-cons}
	\paragraph{Scope of this section.} CrashDefNet is developed for the autoregressive scheme. A common alternative is the time-conditional scheme, in which a model predicts every state
	directly from the undeformed state and the requested time; Crashtral works this way, and Akhare et
	al.\ find it the most accurate scheme on this design (Sec.~\ref{sec:intro}). The autoregressive
	scheme asks something else of the architecture and of the physical modelling of the data. In
	CrashDefNet, the contact search therefore runs on the predicted geometry of every step, the
	state of the material is carried forward, the training has to prepare the model for its own drift, and
	the network needs a coupling over the whole structure within each step. This section names the advantages and
	the costs of the scheme as CrashDefNet stands today. The comparison is reasoned from the
	literature and from the physics of a crash; except where a section of this work is named, it is
	not measured here, and it is meant to be tested.

	\paragraph{Advantages.} The rollout follows the physics of a crash in time
	(Sec.~\ref{sec:intro}): every state follows from the one before, the contact edges come from the
	geometry of the current state, and the state of the material is carried forward. On this design it
	does not diverge over the whole impact, and the vehicle springs back where it does in the simulation
	(Sec.~\ref{sec:stability}, \ref{sec:plausibility}). Its graph network passes information along the
	paths it takes in the structure, through the material and through contact; its global stage,
	a shortcut over the structure within the step, leaves out the pole (Sec.~\ref{sec:model}).

	\paragraph{Costs of the scheme.} Errors accumulate over the steps, and the method is built against this drift (Sec.~\ref{sec:stability}); the relative L2 that Akhare et al.\ publish on this design is lower \cite{akhare2026crash}, from models that, according to the README of their code \cite{nvidia_physicsnemo_example}, predict all states at once and feed no prediction back (Sec.~\ref{sec:comparison}).
	They report their autoregressive rollout on this design as unstable \cite{akhare2026crash}
	(Sec.~6.1), with a different architecture and training (Sec.~\ref{sec:open-points}); that of CrashDefNet does not diverge over the whole impact. Following the physics in time has a
	computational price: the steps of a run cannot be computed in parallel, and each needs a contact search on its predicted geometry; on this design a run takes about 8~s (Sec.~\ref{sec:cost}). Crashtral
	predicts every state directly from the undeformed one, ``without access to
	any simulated state and without feeding back its own predictions'' \cite{holzschuh2026crashtral}
	(App.~F): an error in one state does not carry over to the next. In turn, each state is
	predicted without the one before it: folds and contacts are represented in every predicted state,
	but not followed from one state to the next as in the rollout. Contact from the predicted geometry is open to a
	time-conditional model as well: DeFormer adds to its time-conditional predictor ``an optional corrector
	operating on contacts detected on the predicted shape''; on the PX Yaris, a full vehicle with varied thicknesses, the
	predictor lowers the position error by 20~\% against GeoTransolver, and the contact edges of the corrector ``chiefly
	suppress spurious shell crossings'' \cite{nabian2026deformer} (Abstract). They also run their architecture
	autoregressively, with contact detected on the rolled-out state, and find in a development comparison the two schemes
	comparable at a matched loss,
	while a time-conditional update ``costs about a quarter of an autoregressive one''; their runs ``show that the
	architecture runs autoregressively, not that rollout or contact inside it lowers the error''
	\cite{nabian2026deformer} (App.~D). Finally, the network needs a reach within a step that covers the transmission of the load, which local message passing alone does not provide (Sec.~\ref{sec:model}).

	\paragraph{Time scheme and network.} The time scheme and the type of network belong together. A time-conditional model that predicts a state late in the impact directly from the undeformed one needs coupling over
	the whole structure, since over that time every part acts on every other, along the load path and
	through contacts that open and close. Crashtral provides it with patch tokens that pass through
	``a stack of transformer blocks with full self-attention'' \cite{holzschuh2026crashtral}
	(Sec.~3.2).

	An autoregressive model such as CrashDefNet has to bridge only one short step at a time. Within
	this step, the slow propagation of Section~\ref{sec:model} is local, and message passing along mesh
	and contact edges follows its paths. A coupling over the whole structure is still needed, for
	the transmission of the load. In CrashDefNet both are the task of the processor of MGN-T
	(Sec.~\ref{sec:model}): two message passing steps along mesh and contact edges before and
	two after the transformer stage, whose physics attention couples the 13{,}832 nodes of the
	structure through 16 tokens, within the step and without the pole. Both approaches thus use attention over the whole
	structure, but over different time spans: Crashtral predicts the state at the requested time directly
	from the undeformed geometry, with full self-attention over the tokens of its patches and
	self-attention over those of its parts, while the
	attention of MGN-T in CrashDefNet acts within one step of 2~ms. This is the reasoning of this work for a graph
	network with a global stage in an autoregressive model; it is not measured here. MGN-T also
	serves the time-conditional scheme: Holzschuh et al.\ train it time-conditioned, as one of the
	baselines of Crashtral \cite{holzschuh2026crashtral} (App.~H.1). On the public SHIFT-Crash
	benchmark it is at size L one of the two most accurate baselines, with 7.02~mm against 7.00~mm for
	Armadillo, the architecture of Crashtral, a difference ``smaller than the variation between seeds'';
	Armadillo reaches it with 7 to 16 times fewer training FLOPs, and the bending error of the baselines
	is at least 1.5 times its own \cite{holzschuh2026crashtral} (App.~I.1). On a pickup with about one
	million elements, Armadillo is the most accurate of the models compared
	\cite{holzschuh2026crashtral} (Sec.~5.1).

	\paragraph{Physical structure in the model.} Crashtral builds the structure of the finite element
	model into its decoder: each part token ``predicts a rotation and a translation of its part'', each
	patch token ``predicts a rigid correction, composed on top of its part's motion''
	\cite{holzschuh2026crashtral} (Sec.~3.2). CrashDefNet has simpler counterparts of two elements of Crashtral, the rigid motion of its parts and its edge loss: the vehicle is moved in the rollout by one rigid motion fitted to the predicted
	displacements of its nodes (Sec.~\ref{sec:rigid}), and a loss term penalises the change of length
	of the mesh edges (Sec.~\ref{sec:training}), where the edge loss of Crashtral compares the relative
	displacement of every pair of nodes that share an element \cite{holzschuh2026crashtral}
	(Sec.~3.3). A measure of the deformed shape, such as ``the mean error in the fold angle between
	adjacent shell elements'' that Crashtral reports \cite{holzschuh2026crashtral} (Sec.~5.1), would show the effect of these two elements better than the position error; it is not computed here.

	\subsection{Limitations}\label{sec:limitations}
	\begin{itemize}
		\item \emph{Accuracy.} Akhare et al.\ report a lower relative L2 on this design with time schemes that predict the states directly: according to the README of their code, all states at once, without an autoregressive rollout; the set-ups differ (Sec.~\ref{sec:comparison}).
		\item \emph{Scope of the evidence.} One component and 135 runs; 14 test runs with three of
		the five geometries; one trained model and one seed, selected on 13 validation runs. The
		contributions of the elements of the method are not separated.
		\item \emph{Generalisation.} Every test run is a new combination of factor levels that occur
		in training, on one mesh scaled in five ways: the test measures interpolation within the
		design, not generalisation to unseen geometries (Sec.~\ref{sec:generalisation}).
		\item \emph{Contact.} The search is node to node within 20~mm: a node near a face whose
		nodes are farther away gets no contact edge to it. At the pole, meshed in elements of 10~mm, every node
		within about 18~mm of its surface has a pole node within this radius, so the penetration does not come from the
		search: nothing in the rollout enforces the contact constraint,
		so nodes enter the pole by up to 13.5~mm. In tight folds a contact edge between two nodes
		describes the contact only coarsely. The contact calculation is one of the points of the
		modelling to improve.
		\item \emph{Rebound.} The crash boxes open at their joint to the beam after the reversal, the
		rebound is too slow in the thick runs, and the force fluctuates more than in the simulation;
		the two fast thin runs are too soft.
		\item \emph{Small motions.} The error depends little on the size of the motion, so it is
		largest relative to it in the runs that move least (run71: 68~\%).
		\item \emph{Reach within a step.} The coupling over the structure within a step rests on
		the transformer stage of MGN-T, with 16 tokens; whether it suffices for structures with longer
		load paths is not measured (Sec.~\ref{sec:model}).
		\item \emph{Time step and mesh.} The model steps at the output interval of 2~ms it was trained on, and its graph keeps every element, also the few shells that fail in 48 of the runs (Sec.~\ref{sec:generation}): the failure of elements is not represented.
		\item \emph{Data.} Mass scaling adds up to 5.6~kg in the runs with half width or height; the
		relative L2 depends on the origin of the coordinates and on the nodes it covers; the data are
		licensed for non-commercial use only (CC~BY-NC~4.0).
		\item \emph{Scale.} Full-vehicle crash is the goal of CrashDefNet; this work trains and
		tests on one component. How memory and time scale with larger graphs is measured on copies
		of its states (Sec.~\ref{sec:scalability}), with the contact density of the component;
		accuracy on a full vehicle is not shown.
	\end{itemize}

\section{Scalability}\label{sec:scalability}
	The bumper beam has 18{,}712 nodes. The recent work on learned crash simulation works on
	bodies in white and full vehicles with $10^5$ nodes
	\cite{iparraguirre2026mgnt} and more \cite{nabian2025crash,akhare2026crash,curtosi2026crash}, and full-vehicle
	crash is the goal of CrashDefNet. Crashtral is trained on public full-vehicle models of 0.73 to
	2.69~M nodes and fine-tuned on a refined mesh of 11.6~M nodes \cite{holzschuh2026crashtral}
	(Sec.~4, App.~C.1). Four things decide whether the graph processing carries to such sizes: the GPU memory of one training sample, the time of a step as the graph grows, the
	training time over several GPUs, and the data and their loading. CrashDefNet addresses them
	as follows.
	\begin{itemize}
		\item \emph{Graph building} on the device, every step: the contact search by a cell list,
		linear in the number of nodes, and contact edges only between bodies and across a material
		path (Sec.~\ref{sec:graph}).
		\item \emph{Model}: message passing is local, with a cost of $O(L(N+E))$ for $L$ message passing iterations, $N$ nodes
		and $E$ edges \cite{iparraguirre2026mgnt}, and the physics attention pools the nodes into a fixed
		number of tokens, at linear complexity in the nodes \cite{wu2024transolver}, so both grow
		linearly with the nodes.
		\item \emph{Memory of one sample}: activation checkpointing recomputes the activations of
		every block in the backward pass \cite{chen2016sublinear}; bfloat16 halves most of them;
		and a graph too large for one GPU runs in subgraphs, patches by recursive coordinate
		bisection of the rest geometry, each with the halo its predictions depend on (as many hops
		as the model has message passing steps), with the same predictions as on the whole graph (Sec.~\ref{sec:scaling-exact}) and, by construction, the same gradients,
		as in the halo partitioning of X-MeshGraphNet, which for local computations makes training across partitions ``equivalent to processing the
		entire graph at once'' \cite{nabian2024xmeshgraphnet}, and in the consistent distributed graph networks of Barwey et
		al., ``arithmetically equivalent'' on one large graph and on a partitioned one \cite{barwey2024consistent}. The contact edges are searched on the whole graph before the cut; MGN-T runs
		its transformer stage on all nodes at once between the patches of its two message passing
		stages.
		\item \emph{Several GPUs}: data-parallel training, one process per GPU, each on its share
		of the batch, with the gradients summed, so that the optimizer step equals that of one
		process with the same batch.
		\item \emph{Data}: the dataset stays on disk; a sample reads only the states it needs, so
		the memory of a process does not depend on the number of runs.
	\end{itemize}
	This section measures them with the model of this work, \mainmodel, on graphs built from copies of states of the component (Sec.~\ref{sec:scaling-setup}); it measures memory and time, not the accuracy on larger structures.

	\subsection{Measurements}\label{sec:scaling-setup}
	All measurements ran on three \scaleval{GpuMachine} GPUs, connected by PCIe, in one virtual
	machine with 8~vCPU and 21.4~GiB of main memory.
	\begin{itemize}
		\item \emph{Graph size (E1).} Graphs of $k = 1, 2, 4, \dots, 128$ copies of one state of the
		training split during the impact, side by side as one graph of \scaleval{BenchBaseNodes} to
		2.4~M nodes: the model, its transformer stage and the subgraphs see one graph, while the
		copies do not touch, so the number of contact edges per node stays that of the bumper beam.
		Measured on one GPU are the peak memory and the median time of three training steps (one
		step from the simulated state with noise, contact search, loss terms, backward pass and
		optimizer step) and of three rollout steps (the graph rebuilt from moved positions and the
		prediction without gradients). The training step is measured in four variants: the whole
		graph in float32, as \mainmodel{} was trained; activation checkpointing with bfloat16;
		subgraphs of at most 20{,}000 nodes; and both. The rollout step, without a backward pass, is
		measured on the whole graph and in subgraphs. Each variant runs up to the first graph that no
		longer fits into the memory of the GPU, or up to 128 copies.
		\item \emph{Several GPUs (E2).} The training of \mainmodel{} (data, model, loss terms, noise,
		scheduled sampling over three steps) on 1, 2 and 3 GPUs, with a batch of 12 graphs in
		micro-batches of 2, so that every GPU count does the same work per pass and the same
		optimizer step, over two epochs: the first without scheduled sampling, the second at the
		final share of \mainmodel, in which 70~\% of the samples take the rolled-out state, as in its
		epochs 13 to 25. Every process reads its samples from the dataset on disk with two loading
		workers. Measured are the time of the training per epoch, without the validation, which one
		process runs alone, and the validation loss after every epoch.
		\item \emph{Exactness of the subgraphs (E3).} The test rollout of \mainmodel{} in subgraphs of
		at most 4{,}000 nodes, five patches per graph, against the same rollout on the whole graphs.
	\end{itemize}
	The copies stand for a larger structure of the same kind; how far this carries, to a
	connected mesh and to denser contact, is checked in Supplementary S7.

	\begin{figure}[htbp]
		\centering
		\IfFileExists{figures/fig_scaling.pdf}{\includegraphics[width=\linewidth]{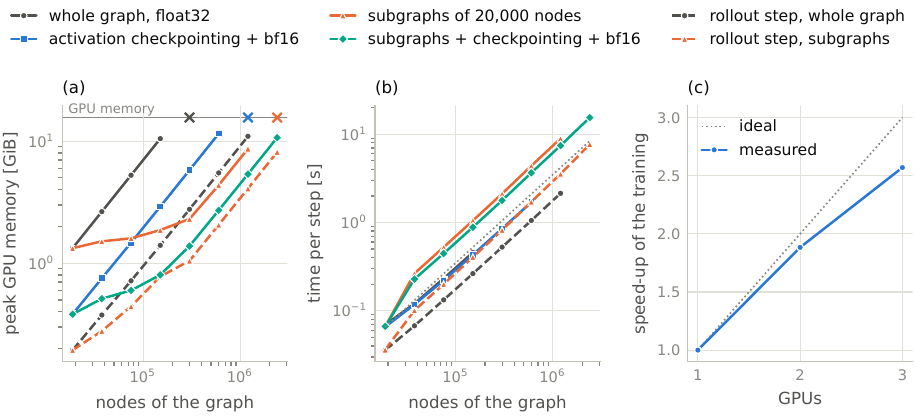}}%
			{\figpending{5.5cm}{(a) peak GPU memory and (b) time of a training step (solid) and a
			rollout step (dashed) over the nodes of the graph, per variant, with the memory of the GPU
			and the first graph that no longer fits (x); (c) speed-up of the training over the GPUs.
			Written by \texttt{figures/fig\_scaling.py} from E1 and E2.}}
		\caption{Scaling of \mainmodel. (a) Peak GPU memory and (b) time of a training step (solid)
		and of a rollout step (dashed, in float32 on the whole graph and in subgraphs, in the colour of
		the training variant of the same name) over the number of nodes, for graphs of 1 to 128 copies of a
		state of the bumper beam on one \scaleval{BenchMachine}; x: the first graph whose training
		step no longer fits; dotted in (b): linear growth. (c) Speed-up of the training over the
		number of GPUs, an epoch with scheduled sampling without the validation; dotted: ideal.}
		\label{fig:scaling}
	\end{figure}

	\subsection{Memory of one sample}\label{sec:scaling-memory}
	In the state of E1, a training step of \mainmodel{} on the whole graph in float32 needs
	\scaleval{KiBPerNodeWhole}~KiB of GPU memory per node, and the largest graph that fits on one
	\scaleval{BenchMachine} has \scaleval{MaxNodesWhole} nodes, eight copies of the bumper beam
	(Fig.~\ref{fig:scaling}a). With activation checkpointing and bfloat16 it needs
	\scaleval{KiBPerNodeCkpt}~KiB per node, up to \scaleval{MaxNodesCkpt} nodes; in subgraphs
	\scaleval{KiBPerNodeSub}~KiB, up to \scaleval{MaxNodesSub} nodes; with both
	\scaleval{KiBPerNodeSubCkpt}~KiB, and every graph measured fits, up to
	\scaleval{MaxNodesSubCkpt} nodes, 128 copies, in \scaleval{MaxGiBSubCkpt}~GiB. A rollout step,
	without gradients, needs \scaleval{KiBPerNodeWholeRollout}~KiB per node on the whole graph, up to
	\scaleval{MaxNodesWholeRollout} nodes, and \scaleval{KiBPerNodeSubRollout}~KiB in subgraphs, up to
	the largest graph measured, \scaleval{MaxNodesSubRollout} nodes in
	\scaleval{MaxGiBSubRollout}~GiB. The memory per node is the growth between the two largest graphs
	of each variant; over the larger graphs it is nearly constant, so the memory grows linearly with
	the nodes. A complete training peaks higher than such a step: the states with the most contact raise
	the peak, and the prepared batches and the lists of the contact search come on top. The trainings of
	E2 peaked at \scaleval{TrainPeakGiB3} to \scaleval{TrainPeakGiB1}~GiB with two graphs per pass
	(Table~\ref{tab:scaling}). The 5.2~GiB of the training of this work (Sec.~\ref{sec:cost}) were measured
	with an earlier version of the code, which needed more memory per node.

	For large graphs in subgraphs, the memory does not grow because of the patches. With checkpointing and
	bfloat16 the graph of one copy, a single patch, needs \scaleval{PatchGiB}~GiB, and every further
	node adds \scaleval{KiBPerNodeSubCkpt}~KiB. What grows is what the model holds for all nodes at
	once: the inputs and edges of the whole graph, on which the contact search runs before the cut,
	the node latents between the two message passing stages of MGN-T, and its transformer stage,
	which pools all nodes into its tokens. At this rate every GiB of GPU memory holds about
	\scaleval{NodesPerGiBSubCkpt} more nodes, so that GPUs of 40 and 80~GB would train graphs of the
	order of $10^7$ nodes, if the growth stays linear beyond the graphs measured here.

	\subsection{Time over the size of the graph}\label{sec:scaling-time}
	The time of a training step grows with the number of nodes with the exponent
	\scaleval{TimeExponentWhole} on the whole graph, \scaleval{TimeExponentCkpt} with checkpointing
	and bfloat16, \scaleval{TimeExponentSub} in subgraphs and \scaleval{TimeExponentSubCkpt} with
	both, fitted from four copies on (Fig.~\ref{fig:scaling}b; on the whole graph two sizes); the rollout step with the exponent
	\scaleval{TimeExponentWholeRollout} on the whole graph and \scaleval{TimeExponentSubRollout} in
	subgraphs. The time is linear in the nodes, the graph building with the contact search
	included: with subgraphs, checkpointing and bfloat16 a training step takes
	\scaleval{MicrosPerNodeSubCkpt}~$\mu$s per node, \scaleval{SecondsMaxSubCkpt}~s at
	\scaleval{MaxNodesSubCkpt} nodes, and a rollout step in subgraphs
	\scaleval{SecondsMaxSubRollout}~s at the same size.

	Activation checkpointing with bfloat16 saves memory without costing time; subgraphs save more and
	cost time. At \scaleval{RatioNodes} nodes, the largest graph all four
	variants train, checkpointing with bfloat16 takes \scaleval{TimeRatioCkpt} times the time of the
	whole graph in float32: the faster passes in bfloat16 pay for the recomputed forward pass. For the
	recomputation alone, Chen et al.\ measured about 30~\% more run time on a residual and a recurrent
	network \cite{chen2016sublinear} (Sec.~5.4); the two effects are not separated here.
	Subgraphs take \scaleval{TimeRatioSub} times as long, with checkpointing and bfloat16
	\scaleval{TimeRatioSubCkpt} times: every patch is computed again in the backward pass, together
	with its halo, which its neighbours compute as well, and MGN-T computes its patches in three
	rounds around the transformer stage. A rollout step in subgraphs takes
	\scaleval{TimeRatioSubRollout} times as long as on the whole graph at
	\scaleval{RatioNodesRollout} nodes. Subgraphs are therefore for the graphs that do not fit
	whole: on this GPU, checkpointing and bfloat16 alone train graphs of up to
	\scaleval{MaxNodesCkpt} nodes at the speed of the whole graph, and subgraphs take over beyond.

	\subsection{Training on several GPUs}\label{sec:scaling-gpus}
	\begin{table}[htbp]
		\centering
		\caption{Training of \mainmodel{} over the number of GPUs (E2): time of the training per
		epoch without the validation, epoch 1 without and epoch 2 with scheduled sampling; speed-up
		and efficiency of epoch 2 against one GPU; the training time of the 25 epochs of
		\mainmodel{} that follows, with its rising share of scheduled sampling, without the
		validation; validation loss after epoch 2; peak GPU memory per process.}
		\label{tab:scaling}
		\IfFileExists{figures/table_scaling.tex}{\input{figures/table_scaling.tex}}%
			{\pending{Table written by \texttt{figures/fig\_scaling.py} from E2.}}
	\end{table}
	On two and three GPUs the training of an epoch with scheduled sampling is
	\scaleval{Speedup2} and \scaleval{Speedup3} times as fast as on one, an efficiency of
	\scaleval{Efficiency2} and \scaleval{Efficiency3}~\% (Table~\ref{tab:scaling},
	Fig.~\ref{fig:scaling}c). The processes exchange only the gradients, 0.51~M values once per
	optimizer step. The optimizer step is the same for every number of GPUs, up to the order of
	floating-point sums; after two epochs the validation losses of the three trainings, which see
	the samples in different orders, differ by \scaleval{ValLossSpread}~\%.

	The training time of \mainmodel{} follows from the two epochs: an epoch takes the time of the
	first plus the extra time of the rollouts in proportion to the share of micro-batches that
	scheduled sampling rolls out, $1 - r^2$ for a teacher-forcing ratio $r$ and two graphs per
	micro-batch. This model reproduces the 25 epoch times of \mainmodel{} within
	\scaleval{RecipeModelDeviation}~\%. With the share of \mainmodel, which rises over its first 12
	epochs, its training takes \scaleval{RecipeTrainHours1}, \scaleval{RecipeTrainHours2} and
	\scaleval{RecipeTrainHours3}~h on one, two and three GPUs. The validation after every epoch
	comes on top: one process runs it while the others wait. It took
	\scaleval{RecipeValidationHours}~h of the \scaleval{RecipeReferenceHours}~h of the run of this
	work on one GPU of the same type, so that the whole run would take
	\scaleval{RecipeTotalHours2}~h on two and \scaleval{RecipeTotalHours3}~h on three GPUs.

	Two effects keep the efficiency below 100~\%. First, every optimizer step waits for the
	slowest process. Scheduled sampling draws for every sample whether it takes the rolled-out
	state; a micro-batch is rolled out if one of its graphs does, at the final share in 91~\% of
	the micro-batches, and the process that drew the most rollouts sets the time of the step.
	From the draws and the measured times of a pass with and without rollout, this costs
	\scaleval{WaitLoss2}~\% on two and \scaleval{WaitLoss3}~\% on three GPUs, most of the loss on
	two. Second, the rest of the loss on three GPUs lies most likely with the processors: three
	training processes, each driving its GPU, and six loading workers share the 8~vCPU of the
	machine. The epoch without scheduled sampling, which needs the most samples per second, shows
	the limit: it reaches \scaleval{LoadRate1}, \scaleval{LoadRate2} and \scaleval{LoadRate3}
	samples per second on one, two and three GPUs, so the third GPU adds little there. Larger
	graphs shift the balance towards the GPUs: the work of a pass grows with the nodes, the
	exchanged gradients stay 0.51~M values, and the graphs are built on the GPU. The loading of a
	sample grows with the nodes as well, so the processors per GPU remain a parameter in sizing
	the machine.

	\subsection{What each method is for}\label{sec:scaling-choice}
	Subgraphs and several GPUs solve different problems. Subgraphs save memory: the patches of one
	graph run one after another on the same GPU, so a graph fits that does not fit whole, and the
	training step takes longer. Several GPUs save time: every GPU trains other graphs and holds each
	of them completely, so the epoch becomes shorter, and the memory per GPU does not fall. The two
	can be combined; every GPU then cuts its own graphs into subgraphs.

	For a graph of \scaleval{ExampleNodes} nodes, 16 copies of the bumper beam, the whole graph in
	float32 does not fit on one GPU; checkpointing and bfloat16 train it in
	\scaleval{ExampleCkptGiB}~GiB, and subgraphs need less again, at two to two and a half times the
	time. The order that follows is bfloat16 and activation checkpointing first, then smaller
	micro-batches, and subgraphs for the graphs that still do not fit; more GPUs shorten the epoch.
	Supplementary S7 gives the numbers and the direction for graphs that do not fit on one GPU even in
	subgraphs.

	\subsection{Exactness of the subgraphs}\label{sec:scaling-exact}
	In subgraphs, the test rollout of \mainmodel{} (E3) reproduces the rollout on the whole graphs
	up to rounding: over all 14 test runs and 50 steps, the position error per step differs by at most
	\scaleval{SubMetricDiff}~mm. Subgraphs cost time where they are not needed, so they are meant for
	the graphs that do not fit whole (Supplementary S7).

	\subsection{Data and loading}\label{sec:scaling-data}
	The dataset of this work takes 30.5~bytes per node and state; a design of 300 runs of 1~M nodes
	and 51 states would take about 470~GB on disk. The training reads every sample from the dataset on
	disk, so the memory of a process grows with the size of a run, not with the number of runs
	(Supplementary S7).

	\subsection{Towards a full vehicle}\label{sec:scaling-vehicle}
	The public full-vehicle models of Crashtral have ``0.73M to 2.69M nodes'', about the size of the
	graphs measured here; industrial models are larger: ``Industrial crash models have more than 20M
	nodes'' \cite{holzschuh2026crashtral} (Sec.~4, 5.3.1). A complete vehicle also has far more parts
	and contact interfaces than the component. The learned crash simulation cited at the start of this
	section works on meshes of $10^5$ nodes and more; a next goal is structures of several million nodes,
	such as the load-carrying structure of a vehicle together with its main components, and beyond
	them the mesh sizes of industrial models. On one GPU of 16~GB, training
	and rollout steps of \mainmodel{} fit graphs of \scaleval{MaxNodesSubCkpt} nodes, with memory and
	time linear in the nodes;
	GPUs with more memory hold larger graphs (Sec.~\ref{sec:scaling-memory}). A training sample
	takes about
	\scaleval{SampleSecondsE5}~s at $10^5$ nodes, on the whole graph with checkpointing and
	bfloat16, and \scaleval{SampleSecondsE6}~s at $10^6$ nodes in subgraphs. An epoch of a design of
	100 runs of 30 steps, 3{,}000 samples, would take \scaleval{DesignHoursE5} and
	\scaleval{DesignHoursE6}~h on one such GPU without scheduled sampling, which makes an epoch about
	twice as long (Table~\ref{tab:scaling}); the time divides over the GPUs
	(Sec.~\ref{sec:scaling-gpus}), and the dataset stays on disk (Sec.~\ref{sec:scaling-data}).

	These measurements give a first, indicative estimate. For actual crash datasets of this size they
	have to be checked again: more parts and more contact interfaces raise the number of contact edges
	per node, and with them memory and time per node; finer time steps give more states per run, more
	samples per epoch and longer rollouts. Whether the accuracy of this work carries over to such structures is open and needs
	data of them.

\section{Conclusion}\label{sec:conclusion}
	On the public OpenRadioss bumper beam design of experiments, CrashDefNet predicts the whole
	impact autoregressively, 50 steps of 2~ms from the undeformed state, with contact from the
	predicted geometry. With respect to the five objectives:
	\begin{enumerate}
		\item The rollout does not diverge: the validation error falls over the training, and in all 14 test runs the error stays below the
		displacement each run has reached. Where it is largest relative to the motion, in two
		springback runs, the rollout is inaccurate, not unstable.
		\item The rollout is built on the physical modelling of the data: contact edges between the nodes of
		the shells from the predicted geometry, the analytic pole, the signed membrane and bending
		stress and the plastic strain as the state of the material, thickness and yield stress on
		nodes and mesh edges, and the vehicle as a rigid body. The vehicle springs back in all 9 test runs in which it does in the simulation.
		\item The mean position error is 11.5~mm. Pooled over the runs, the error is 9.5~\% of the displacement (median of the runs 8~\%), and the relative L2 error is 0.024. Akhare et al.\ report a lower relative L2 on this design with time schemes that predict the states directly; Section~\ref{sec:comparison} sets out how the set-ups differ.
		Most of the error arises during the first contact, the folding of the crash boxes and the
		main load; the contact response at the pole and the joint of the crash boxes in the rebound are the points the next steps address.
		\item Dataset, code and configurations are public. The model has 0.51~M parameters, trains in
		7.3~h on one GPU and predicts a run in about 8~s.
		\item The graph processing scales beyond the component: on one \scaleval{BenchMachine}, training
		and rollout steps of \mainmodel{} fit graphs of \scaleval{MaxNodesSubCkpt} nodes, 128 times the
		bumper beam, in subgraphs with activation checkpointing and bfloat16; memory and time grow
		linearly with the nodes; on three GPUs an epoch trains \scaleval{Speedup3} times as fast as on one; and
		in subgraphs the predictions stay those of the whole graph (Sec.~\ref{sec:scalability}).
	\end{enumerate}

	The comparison with the time-conditional scheme (Sec.~\ref{sec:pros-cons}) separates two kinds of
	propagation in a crash: the deformation, which the rollout carries on from step to step, and the
	transmission of the load within a step, which needs a coupling over the structure. This is the reasoning of this work for a graph network with a global stage in the autoregressive scheme; it is
	not measured here.

	Whether the physical modelling also helps with new geometries is still open. It can be tested by
	counting how many simulations a model needs to reach a given accuracy on a geometry it has not seen:
	if the modelling helps, it needs fewer
	(Sec.~\ref{sec:generalisation}).

	The work continues in several directions: from components towards the full vehicle, the goal
	of CrashDefNet, with crash data closer to vehicle development; data whose geometry varies, with
	splits that hold out geometries, to train and test a geometry-aware model, measured by the number
	of simulations needed for a given accuracy (Sec.~\ref{sec:generalisation}); models with parameter
	counts like those of other recent work; contact between faces instead of nodes and a contact
	response that keeps the structure out of rigid obstacles; the coupling within a step along the
	physical paths of the load, and a measure of the deformed shape next to the position error
	(Sec.~\ref{sec:pros-cons}); training methods and schedules for longer rollouts; and further
	physics, such as the failure of elements and further load cases. The evaluations planned next
	are ablations of the elements of the method, several seeds with their spread, splits that hold
	out a geometry, a thickness or a velocity, rollouts beyond the 50 steps, and, on the same data, a
	time-conditional model and an interpolation over the design parameters as baselines.

\clearpage
\section*{Supplementary}
\setcounter{figure}{0}
\renewcommand{\thefigure}{S\arabic{figure}}
\renewcommand{\theHfigure}{S\arabic{figure}}
\setcounter{table}{0}
\renewcommand{\thetable}{S\arabic{table}}
\renewcommand{\theHtable}{S\arabic{table}}
	\subsection*{S1: Configuration}
	The configuration files of \mainmodel{} (\texttt{export.toml}, \texttt{train.toml},
	\texttt{rollout.toml}) are in the folder \nolinkurl{examples/bumper_beam_doe/} of the CrashDefNet
	repository; Table~\ref{tab:config} lists the settings that differ from the defaults or matter
	for the results.
	\begin{table}[htbp]
		\centering
		\footnotesize
		\caption{Settings of \mainmodel.}
		\label{tab:config}
		\begin{tabular}{L{2.6cm}L{12.4cm}}
			\toprule
			Group & Settings \\
			\midrule
			Export & 51 states (0--100~ms, 2~ms), history of one state; components: crash boxes, beam and spot welds deformable, \texttt{Body\_in\_White} free rigid body, pole (\texttt{RWALL}) actuator at rest; contact radius 20~mm; distance to the analytic wall of the deck; contact gap; node features thickness and yield stress; targets velocity, von Mises stress, plastic strain, mean stress, bending stress; edge features thickness and yield stress; units mm and GPa; split 108/13/14 \\
			Graph & contact edges \texttt{self\_contact\_aware}, excluded below a material path of $2r = 40$~mm \\
			Model & MGN-T: latent 80, token dimension 48, 16 tokens, 4 heads, 2 transformer blocks, 2 + 2 message passing steps, MLPs with 2 hidden layers, sum aggregation, transformer over the structure, \texttt{tau\_init}~0.31 ($\tau_0 = 1.0$ under softplus), 4 frequencies of the positional encoding, feed-forward ratio 4; residual targets; 512{,}537 parameters \\
			Training & 25 epochs, batch 2, Adam, learning rate $2\cdot10^{-4}$, cosine to $10^{-6}$, no weight decay, gradient clipping 1.0, seed 42; noise 0.05~mm on positions and 5~MPa on the previous von Mises stress; scheduled sampling over 3 steps, share of rolled-out samples from 0 to 70~\% over 12 epochs; loss terms edge stretch and rigid body, weight 1 each \\
			Selection & validation rollouts of all 13 runs after every epoch; criteria: position error over the rollout and at the last step; no early stopping \\
			Rollout & test split, 50 steps from the undeformed state \\
			\bottomrule
		\end{tabular}
	\end{table}
	\rtmodel{} differs in the training only: rollout training over windows of 4 steps instead of
	scheduled sampling, 50 epochs, batch 4, learning rate $2.8\cdot10^{-4}$, validation rollouts
	every 2 epochs.
	\subsection*{S2: Metrics per test run}
	\begin{table}[H]
		\centering
		\footnotesize
		\caption{The 14 test runs: initial velocity $v_x$ [m/s], thickness factor $t$, geometry, pole
		position $y$ [mm]; position error, mean over the steps / last step [mm]; RMS error over the
		rollout relative to the RMS displacement [\%]; reversal of the vehicle, the first state after a
		step in which it moves back, simulation / prediction [ms] (--: none); peak force on the vehicle, largest 10~ms moving mean, simulation /
		prediction [kN]; largest penetration into the pole in the prediction [mm].}
		\label{tab:runs-test}
		\input{figures/table_runs.tex}
	\end{table}
	\subsection*{S3: Features, normalisation, units}
	\paragraph{Units.} The data keep the units of the simulation: length in mm, time in ms, mass in
	kg, so velocities in mm/ms (= m/s), forces in kN and stresses in GPa. Velocities enter as the
	displacement over one output interval (mm per 2~ms step). Results are reported in mm and MPa.

	\paragraph{Node inputs.} The node type is one-hot over free nodes (structure and vehicle),
	actuator nodes (the pole) and clamped nodes (none here); the prescribed velocity is the motion
	of actuator nodes over the next step, zero here. The fields at the nodes are the shell results
	averaged over the five integration points and then over the shells around the node. The mean
	stress is the mean normal stress of the membrane part of the stress tensor through the
	thickness (tension positive), the bending stress the von Mises stress of the bending part; both
	are independent of the orientation of the shell normal. Nodes without shells, the spot-weld
	nodes and the nodes of the rigid vehicle, have no field values: they carry a flag, and the loss
	skips the targets they do not have. The distance to the pole is the radial distance to the axis
	of the analytic cylinder minus its radius, clipped to $\pm 100$~mm, with the radial unit vector
	as normal.

	\paragraph{Contact gap.} The node normal of the contact gap is the eigenvector of the largest
	eigenvalue of the area-weighted sum $\sum A\,\mathbf{n}\mathbf{n}^\top$ over the shells around the
	node, with $A$ the area and $\mathbf{n}$ the unit normal of a shell. It is the dominant direction
	of these normals and does not depend on their orientation. For a sender without shells the
	distance along the normal is the distance of the two nodes, and a node without shells adds no
	thickness to the clearance.

	\paragraph{Normalisation.} Every column of the node inputs, the mesh-edge and contact-edge
	features and the targets is standardised with its mean and standard deviation over the training
	split; for the residual outputs also the changes of the targets from one state to the next. Values
	that a node does not have are left out of the statistics. The statistics are stored with the
	model, so a rollout uses those of its training.
	\subsection*{S4: Dataset generation and differences from the recipe}
	The starter deck is the OpenRadioss Bumper Beam example, unchanged; the generator is the
	PhysicsNeMo recipe \texttt{openradioss\_dataset\_gen} (commit \texttt{22bb35e})
	\cite{nvidia_physicsnemo_openradioss}; the solver the last official OpenRadioss Linux package
	\texttt{latest-20260728}, starter and engine in double precision, one thread per run; the
	animation files are converted to d3plot with Vortex-Radioss (commit \texttt{a16ab0c}) as in the
	recipe. The differences from the recipe:
	\begin{itemize}
		\item \emph{Shell property card.} To scale the thickness, the recipe rewrites the line
		of the shell property card that holds it, but not in the fixed columns of the card. The
		starter then no longer reads the two flags that follow (starter warning 100214) and falls
		back to its defaults: constant thickness and radial return instead of the template's
		thickness change and iterative plasticity. Here the line keeps the columns of the card, so
		every run keeps the settings of the template deck; the element parameter table of the
		starter confirms it for all 135 runs.
		\item \emph{Output interval.} The training configurations of the PhysicsNeMo crash example use 51 time steps, whereas the engine deck writes a state every 10~ms; \texttt{/ANIM/DT} is set to 2~ms for 51 states.
		\item \emph{Split.} Own random split, seed 42.
		\item \emph{Solver build.} \texttt{latest-20260728}.
	\end{itemize}
	All 135 runs terminate normally; checks and the run report are part of the dataset
	\cite{stocker_openradioss_bumperbeam_doe135_2026}.
	\subsection*{S5: Further rollouts}
\begin{figure}[htbp]
		\centering
		\includegraphics[width=\linewidth]{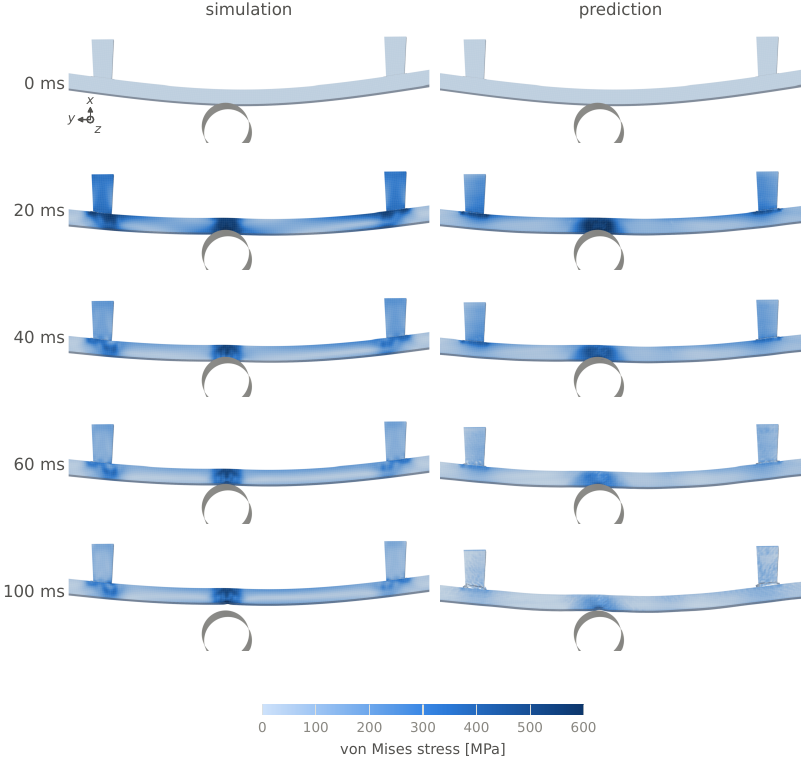}
		\caption{Simulation and prediction of run71 ($v_x=-3$~m/s, thickness $\times 1.3$, half
		height, pole at $y=120$~mm), the test run with the largest error relative to its motion
		(68~\%). The vehicle reverses at 30~ms in the simulation and at 36~ms in the prediction and
		rebounds more slowly: at 100~ms it has moved back 20~mm beyond its initial position in the
		simulation, but is still 9~mm short of it in the prediction. \datacredit}
		\label{fig:run71}
	\end{figure}

	Figure~\ref{fig:run71} shows run71, the test run with the largest error relative to its motion;
	the most accurate test run is run12 (3.9 / 4.8~mm, mean / last step). An animation of a test
	rollout is on the results page of CrashDefNet
	(\url{https://stofe94.github.io/crash-def-net/results/bumper-beam-doe/}).
	\subsection*{S6: Metric definitions}
	For a run with loss nodes $i = 1, \dots, N$ (structure and vehicle, without the pole), simulated
	positions $\mathbf{x}_{i,t}$ and predicted positions $\hat{\mathbf{x}}_{i,t}$ at the steps
	$t = 1, \dots, T$ ($T=50$):
	\begin{align}
		e_t &= \Big(\tfrac{1}{N}\textstyle\sum_i \lVert\hat{\mathbf{x}}_{i,t}-\mathbf{x}_{i,t}\rVert^2\Big)^{1/2},
		&
		d_t &= \Big(\tfrac{1}{N}\textstyle\sum_i \lVert\mathbf{x}_{i,t}-\mathbf{x}_{i,0}\rVert^2\Big)^{1/2},
	\end{align}
	the position error and the displacement at step $t$, averaged over the runs per step and
	reported as the mean over the steps and at $t = T$. The ratio of error to displacement of a run
	is $\big(\sum_t e_t^2\big)^{1/2} / \big(\sum_t d_t^2\big)^{1/2}$; pooled over the runs, both sums
	run over runs and steps. RMSE-1 and RMSE-all follow \cite{iparraguirre2026mgnt}: the squared
	errors of every coordinate component are averaged over nodes, components, steps and runs, then the
	root is taken; RMSE-1 for single steps from the simulated state, RMSE-all for the rollout;
	R-RMSE divides each error by the largest absolute value of the simulated quantity in the run.
	The same holds for the von Mises stress over the nodes that have it. The relative L2 error,
	per step and run as computed by the evaluation script of the PhysicsNeMo crash example
	\cite{nvidia_physicsnemo_crash}, is
	\begin{equation}
		\epsilon_t = \frac{\lVert\hat{\mathbf{X}}_t-\mathbf{X}_t\rVert_F}{\lVert\mathbf{X}_t\rVert_F},
	\end{equation}
	with the matrices $\mathbf{X}_t$ of all node positions in absolute coordinates, averaged over the
	runs and then over the steps. It depends on the origin of the coordinates: a shift of the origin
	away from the structure lowers it at the same error.

	\subsection*{S7: Scalability, details of the measurements}
	Further details on Sections~\ref{sec:scaling-setup}, \ref{sec:scaling-choice},
	\ref{sec:scaling-exact} and \ref{sec:scaling-data}.

	\paragraph{How far the copies of E1 carry.} The copies of E1 stand for a larger structure of the same kind: \scaleval{CopyMeshEdges} directed
	mesh edges per node, the value of a mesh of quadrilateral shells, and \scaleval{CopyContactEdges}
	contact edges per node, somewhat less than the median of the 5{,}400 training states
	(\scaleval{TrainContactMedian}). Single states have far more contact: the training split reaches
	from \scaleval{TrainContactMin} to \scaleval{TrainContactMax} contact edges per node. Two checks, without training, show how
	far this carries. First, the copies are not connected to each other: a patch at the border of a copy
	has no neighbours beyond it, so its halo is smaller than that of a patch inside a connected mesh,
	and the measurements could understate the cost of the halos. One connected mesh of \scaleval{ConnectedNodes} nodes, the same state with every shell split
	into four twice, is cut into \scaleval{ConnectedPatches} patches like the 16 copies; with the halo
	for two and four hops, its subgraphs hold \scaleval{OverlapConnectedTwo} and
	\scaleval{OverlapConnectedFour}~\% more nodes than the graph, those of the copies
	\scaleval{OverlapCopiesTwo} and \scaleval{OverlapCopiesFour}~\%, so subgraphs of a connected
	structure cost slightly more than measured here. Second, every additional contact edge per node
	adds about \scaleval{ContactKiB}~KiB per node, \scaleval{ContactPercent}~\%, to the memory a
	training step on the whole graph in float32 keeps. The graph sizes of E1 hold for the contact density
	of the copied state; the largest one uses \scaleval{MaxGiBSubCkpt} of 15.6~GiB, and what denser contact
	costs in subgraphs is not measured. The copies thus show how memory and time
	grow with the size of the structure; Section~\ref{sec:scaling-vehicle} says what this means for
	larger crash data.

	\paragraph{What each method is for.} Table~\ref{tab:choice} shows the effect on one GPU for the graph of
	Section~\ref{sec:scaling-choice}; the whole graph in float32 would need about
	\scaleval{ExampleWholeGiB}~GiB. One
	graph runs on one GPU here. Spreading a single graph over several GPUs, so that each holds only a
	part of it, is a direction for graphs that do not fit on one GPU even in subgraphs. For the physics
	attention Luo et al.\ show such a way: in Transolver++ every GPU holds a part of the mesh points, and
	the GPUs exchange only sums over the tokens, a volume ``invariant to input size''
	\cite{luo2025transolverpp} (Sec.~4.2). The message passing stages of MGN-T would need the halos of the
	parts in addition.

	\begin{table}[htbp]
		\centering
		\caption{One training step of a graph of \scaleval{ExampleNodes} nodes on one
		\scaleval{BenchMachine} (E1). The memory of the whole graph is extrapolated from the growth per
		node of the smaller graphs.}
		\label{tab:choice}
		\begin{tabular}{lrr}
			\toprule
			Variant & peak GPU memory [GiB] & time [s] \\
			\midrule
			Whole graph, float32 & $\approx$ \scaleval{ExampleWholeGiB} (does not fit) & -- \\
			Activation checkpointing and bfloat16 & \scaleval{ExampleCkptGiB} & \scaleval{ExampleCkptSeconds} \\
			Subgraphs of at most 20{,}000 nodes & \scaleval{ExampleSubGiB} & \scaleval{ExampleSubSeconds} \\
			Subgraphs, checkpointing and bfloat16 & \scaleval{ExampleSubCkptGiB} & \scaleval{ExampleSubCkptSeconds} \\
			\bottomrule
		\end{tabular}
	\end{table}

	For the training of this work this means that it should fit on a considerably smaller GPU than the
	one used: with activation checkpointing and bfloat16, a training step of its graph needs less than a
	third of the memory, at about the same time. This is an estimate; the complete training was not run
	in this configuration.

	\paragraph{Exactness of the subgraphs.} In subgraphs of at most 4{,}000 nodes, five patches per graph, the
	node positions of run12 differ from the rollout on the whole graphs by at
	most \scaleval{SubNodeDiff}~mm over the whole impact. The rollout of the 14 runs took
	\scaleval{SubRolloutSeconds}~s in subgraphs and \scaleval{WholeRolloutSeconds}~s on the whole
	graphs. The whole-graph rollout on the machine of these measurements gives the results of
	this work again: \scaleval{WholePosError} and \scaleval{WholePosErrorLast}~mm, relative L2
	\scaleval{WholeRelL}, against \scaleval{PublishedPosError}, \scaleval{PublishedPosErrorLast}~mm
	and \scaleval{PublishedRelL} (Sec.~\ref{sec:results}).

	The differences are rounding. A patch evaluates the same operations as the whole graph, but on
	tensors of other shapes and with the sums in another order, which round differently in
	float32; the rollout carries these differences from step to step, and after 50 steps they are,
	in run12, still more than three orders of magnitude below the error of the model. Where they are not
	needed, the subgraphs cost time: the halo of every patch is computed again by its neighbours,
	and the patches run one after the other. They are meant for the graphs that do not fit whole
	(Sec.~\ref{sec:scaling-memory}).

	\paragraph{Data and loading.} The 30.5~bytes per node and state follow from 3.94~GB for 135 runs of 51 states
	of 18{,}712 nodes; a run of 1~M nodes and 51 states would take 1.6~GB. The trainings of E2
	read every sample from the dataset on disk, the states it needs and nothing else; the main process
	of a training peaked at \scaleval{RamPerProcess}~GiB of main memory and a loading worker at
	\scaleval{RamPerWorker}~GiB.
	A design of 300 runs of such size would be read as here, sample by sample: a process holds the samples in work and a cache of static
	data of fixed size (1~GB per loading worker here), so its memory grows with the size of a run,
	not with the number of runs, and the operating system keeps in its page cache what fits of the
	rest.

\section*{Data and code availability}
	The dataset OpenRadioss Bumper Beam DoE (135 runs, 6.9~GB packed, 17~GB unpacked) is on Hugging Face,
	\url{https://huggingface.co/datasets/stofe94/OpenRadioss-BumperBeam-DoE135}, under CC~BY-NC~4.0,
	the licence of the template model \cite{stocker_openradioss_bumperbeam_doe135_2026}. CrashDefNet
	is open-source software under AGPL-3.0, \url{https://github.com/stofe94/crash-def-net}; the
	version that belongs to this paper is 1.2.0, archived on Zenodo
	(\href{https://doi.org/10.5281/zenodo.23575635}{10.5281/zenodo.23575635}, all versions)
	\cite{stocker_crashdefnet_2026}. The configurations of export, training and rollout are in
	\texttt{examples/bumper\_beam\_doe/} of the repository.

	This paper, version 1.0 of December 2026, is licensed under CC~BY~4.0, except
	the figures that show the Bumper Beam model or data of its runs: as their credit states, they
	are under CC~BY-NC~4.0. Cite as: F.~Stocker, CrashDefNet: Autoregressive Crash Prediction on
	Finite Element Meshes with Contact and Material State in the Loop, preprint, 2026,
	\allowbreak\href{https://doi.org/10.5281/zenodo.25070424}{doi:10.5281/zenodo.25070424}.

\section*{Acknowledgment}
	The Bumper Beam model is by Altair Engineering, licensed under
	CC~BY-NC~4.0 \cite{altair2022bumperbeam}. The runs were generated with the dataset recipe of
	NVIDIA PhysicsNeMo (Apache License 2.0) \cite{nvidia_physicsnemo_openradioss}, the open-source
	solver OpenRadioss and the converter Vortex-Radioss. Thanks to Altair Engineering for
	releasing OpenRadioss as open source under the GNU AGPL~v3, which made it possible to compute and
	publish the runs of this work, and to the community that continues it as OpenCourant since the
	project was discontinued on 1~October 2026 \cite{opencourant2026,holzschuh2026crashtral}. The model is CrashDefNet's implementation
	of the MeshGraphNet-Transformer; thanks to its authors, M.~M.~Iparraguirre, I.~Alfaro,
	D.~González and E.~Cueto, for the detailed description of their architecture
	\cite{iparraguirre2026mgnt}. Thanks also to D.~Akhare, M.~A.~Nabian, C.~Adams, S.~Chavare and
	S.~Choudhry for their study of temporal prediction strategies, which gave this work its
	question, and for the public example in PhysicsNeMo
	\cite{akhare2026crash,nvidia_physicsnemo_example}. Thanks also to B.~Holzschuh, C.~Diaconu,
	Y.~Dreze, L.~Serrano, M.~Marchenko, B.~Stadlbauer, Q.~Hern\'andez and their co-authors at Mistral
	AI, whose paper on Crashtral, with its openly stated results on time-conditional prediction, scaling
	and transfer across vehicles, informed the discussion of time schemes, reach and generalisation in
	this work \cite{holzschuh2026crashtral}.

	CrashDefNet and this paper are independent work. They are not affiliated with or endorsed
	by the authors and organisations of the works they build on or compare with, in particular the
	authors of MGN-T and of Akhare et al., NVIDIA (PhysicsNeMo), Mistral AI (Crashtral)
	and Altair (the Bumper Beam model); none of them has reviewed this work.

\section*{Conflict of Interest}
	The author develops CrashDefNet as open-source software and declares no further competing
	interests.

\bibliographystyle{unsrtnat}
\bibliography{references}

\end{document}

%% file: figures/scaling_values.tex
\scaledef{BenchBaseNodes}{18{,}712}
\scaledef{BenchMachine}{NVIDIA RTX A4000, 15.6 GiB}
\scaledef{ConnectedNodes}{295{,}536}
\scaledef{ConnectedPatches}{15}
\scaledef{ContactKiB}{9}
\scaledef{ContactPercent}{13}
\scaledef{CopyContactEdges}{0.76}
\scaledef{CopyMeshEdges}{4.0}
\scaledef{DesignHoursE5}{0.24}
\scaledef{DesignHoursE6}{5.4}
\scaledef{Efficiency1}{100}
\scaledef{Efficiency2}{94}
\scaledef{Efficiency3}{86}
\scaledef{ExampleCkptGiB}{5.8}
\scaledef{ExampleCkptSeconds}{0.85}
\scaledef{ExampleNodes}{299{,}392}
\scaledef{ExampleSubCkptGiB}{1.4}
\scaledef{ExampleSubCkptSeconds}{1.78}
\scaledef{ExampleSubGiB}{2.3}
\scaledef{ExampleSubSeconds}{2.12}
\scaledef{ExampleWholeGiB}{21}
\scaledef{GpuCounts}{1, 2, 3}
\scaledef{GpuMachine}{NVIDIA RTX A4000, 15.6 GiB}
\scaledef{KiBPerNodeCkpt}{20.1}
\scaledef{KiBPerNodeSub}{7.5}
\scaledef{KiBPerNodeSubCkpt}{4.6}
\scaledef{KiBPerNodeSubRollout}{3.5}
\scaledef{KiBPerNodeWhole}{73.1}
\scaledef{KiBPerNodeWholeRollout}{9.6}
\scaledef{LoadRate1}{11}
\scaledef{LoadRate2}{24}
\scaledef{LoadRate3}{27}
\scaledef{MaxGiBCkpt}{11.5}
\scaledef{MaxGiBSub}{8.7}
\scaledef{MaxGiBSubCkpt}{10.7}
\scaledef{MaxGiBSubRollout}{8.1}
\scaledef{MaxGiBWhole}{10.5}
\scaledef{MaxGiBWholeRollout}{10.9}
\scaledef{MaxNodesCkpt}{598{,}784}
\scaledef{MaxNodesSub}{1{,}197{,}568}
\scaledef{MaxNodesSubCkpt}{2{,}395{,}136}
\scaledef{MaxNodesSubRollout}{2{,}395{,}136}
\scaledef{MaxNodesWhole}{149{,}696}
\scaledef{MaxNodesWholeRollout}{1{,}197{,}568}
\scaledef{MicrosPerNodeCkpt}{2.8}
\scaledef{MicrosPerNodeSub}{7.5}
\scaledef{MicrosPerNodeSubCkpt}{6.5}
\scaledef{MicrosPerNodeSubRollout}{3.2}
\scaledef{MicrosPerNodeWhole}{3.1}
\scaledef{MicrosPerNodeWholeRollout}{1.8}
\scaledef{NodesPerGiBCkpt}{52{,}000}
\scaledef{NodesPerGiBSub}{139{,}000}
\scaledef{NodesPerGiBSubCkpt}{226{,}000}
\scaledef{NodesPerGiBSubRollout}{296{,}000}
\scaledef{NodesPerGiBWhole}{14{,}000}
\scaledef{NodesPerGiBWholeRollout}{110{,}000}
\scaledef{OverlapConnectedFour}{16.6}
\scaledef{OverlapConnectedTwo}{8.5}
\scaledef{OverlapCopiesFour}{12.4}
\scaledef{OverlapCopiesTwo}{6.1}
\scaledef{PatchGiB}{0.38}
\scaledef{PublishedPosError}{11.5}
\scaledef{PublishedPosErrorLast}{18.6}
\scaledef{PublishedRelL}{0.0237}
\scaledef{RamPerProcess}{4.3}
\scaledef{RamPerWorker}{3.1}
\scaledef{RatioNodes}{149{,}696}
\scaledef{RatioNodesRollout}{1{,}197{,}568}
\scaledef{RecipeModelDeviation}{1}
\scaledef{RecipeReferenceHours}{7.3}
\scaledef{RecipeTotalHours1}{7.3}
\scaledef{RecipeTotalHours2}{4.1}
\scaledef{RecipeTotalHours3}{3.2}
\scaledef{RecipeTrainHours1}{6.7}
\scaledef{RecipeTrainHours2}{3.5}
\scaledef{RecipeTrainHours3}{2.6}
\scaledef{RecipeValidationHours}{0.6}
\scaledef{SampleSecondsE5}{0.28}
\scaledef{SampleSecondsE6}{6.5}
\scaledef{SecondsMaxCkpt}{1.7}
\scaledef{SecondsMaxSub}{8.9}
\scaledef{SecondsMaxSubCkpt}{15.5}
\scaledef{SecondsMaxSubRollout}{7.7}
\scaledef{SecondsMaxWhole}{0.5}
\scaledef{SecondsMaxWholeRollout}{2.1}
\scaledef{Speedup1}{1.0}
\scaledef{Speedup2}{1.9}
\scaledef{Speedup3}{2.6}
\scaledef{SubMetricDiff}{0.0043}
\scaledef{SubNodeDiff}{0.014}
\scaledef{SubRolloutSeconds}{103}
\scaledef{TestContactMax}{2.05}
\scaledef{TestContactMedian}{1.00}
\scaledef{TestContactMin}{0.53}
\scaledef{TimeExponentCkpt}{0.98}
\scaledef{TimeExponentSub}{1.02}
\scaledef{TimeExponentSubCkpt}{1.02}
\scaledef{TimeExponentSubRollout}{1.05}
\scaledef{TimeExponentWhole}{0.98}
\scaledef{TimeExponentWholeRollout}{1.00}
\scaledef{TimeRatioCkpt}{0.94}
\scaledef{TimeRatioSub}{2.30}
\scaledef{TimeRatioSubCkpt}{1.93}
\scaledef{TimeRatioSubRollout}{1.66}
\scaledef{TrainContactMax}{5.6}
\scaledef{TrainContactMedian}{0.84}
\scaledef{TrainContactMin}{0.4}
\scaledef{TrainPeakGiB1}{5.1}
\scaledef{TrainPeakGiB2}{4.6}
\scaledef{TrainPeakGiB3}{4.3}
\scaledef{ValLossSpread}{1.1}
\scaledef{ValidationSeconds1}{34}
\scaledef{ValidationSeconds2}{34}
\scaledef{ValidationSeconds3}{34}
\scaledef{WaitLoss1}{0}
\scaledef{WaitLoss2}{4}
\scaledef{WaitLoss3}{5}
\scaledef{WholePosError}{11.5}
\scaledef{WholePosErrorLast}{18.6}
\scaledef{WholeRelL}{0.0237}
\scaledef{WholeRolloutSeconds}{62}

%% file: figures/table_scaling.tex
\begin{tabular}{rrrrrrrr}
\toprule
GPUs & epoch 1 & epoch 2 & speed-up & efficiency & 25 epochs & val loss & GPU \\
 & [min] & [min] & & & [h] & & [GiB] \\
\midrule
1 & 8.5 & 18.2 & 1.00 & 100~\% & 6.7 & 0.1741 & 5.1 \\
2 & 3.7 & 9.6 & 1.88 & 94~\% & 3.5 & 0.1738 & 4.6 \\
3 & 3.3 & 7.1 & 2.57 & 86~\% & 2.6 & 0.1722 & 4.3 \\
\bottomrule
\end{tabular}

%% file: figures/table_runs.tex
\begin{tabular}{lrrlrrrrrr}
\toprule
Run & $v_x$ & $t$ & Geometry & $y$ & Error & Ratio & Reversal & Peak force & Penetr. \\
\midrule
run71 & $-3$ & 1.3 & half height & 120 & 13.3 / 35.1 & 68 & 30 / 36 & 62 / 57 & 1.6 \\
run12 & $-3$ & 1.0 & nominal & 240 & 3.9 / 4.8 & 9 & 50 / 50 & 43 / 47 & 2.4 \\
run58 & $-5$ & 0.7 & half height & 0 & 9.6 / 15.7 & 6 & -- / -- & 20 / 26 & 6.6 \\
run55 & $-5$ & 1.0 & half height & 0 & 8.4 / 10.1 & 7 & 90 / 92 & 36 / 45 & 4.0 \\
run63 & $-5$ & 1.3 & half height & 240 & 10.2 / 12.6 & 13 & 58 / 56 & 60 / 66 & 5.4 \\
run28 & $-5$ & 1.0 & half width & 0 & 18.3 / 25.7 & 21 & 66 / 60 & 55 / 61 & 3.6 \\
run29 & $-5$ & 1.0 & half width & 120 & 14.1 / 23.7 & 18 & 62 / 54 & 58 / 61 & 6.1 \\
run36 & $-5$ & 1.3 & half width & 240 & 16.3 / 24.8 & 36 & 30 / 38 & 111 / 89 & 9.3 \\
run4 & $-5$ & 0.7 & nominal & 0 & 10.4 / 16.8 & 7 & -- / -- & 21 / 29 & 4.6 \\
run5 & $-5$ & 0.7 & nominal & 120 & 9.7 / 15.0 & 6 & -- / -- & 21 / 27 & 2.0 \\
run7 & $-5$ & 1.3 & nominal & 0 & 12.3 / 11.2 & 15 & 58 / 56 & 56 / 70 & 2.7 \\
run76 & $-7$ & 0.7 & half height & 0 & 14.1 / 31.1 & 7 & -- / -- & 36 / 24 & 13.5 \\
run23 & $-7$ & 0.7 & nominal & 120 & 12.4 / 24.5 & 6 & -- / -- & 40 / 28 & 3.0 \\
run27 & $-7$ & 1.3 & nominal & 240 & 8.2 / 9.8 & 5 & 72 / 76 & 55 / 66 & 6.8 \\
\bottomrule
\end{tabular}

%% file: crashdefnet_whitepaper.bbl
\begin{thebibliography}{47}
\providecommand{\natexlab}[1]{#1}
\providecommand{\url}[1]{\texttt{#1}}
\expandafter\ifx\csname urlstyle\endcsname\relax
  \providecommand{\doi}[1]{doi: #1}\else
  \providecommand{\doi}{doi: \begingroup \urlstyle{rm}\Url}\fi

\bibitem[Nabian et~al.(2026{\natexlab{a}})Nabian, Chavare, Akhare, Ranade,
  Cherukuri, and Tadepalli]{nabian2025crash}
Mohammad~Amin Nabian, Sudeep Chavare, Deepak Akhare, Rishikesh Ranade, Ram
  Cherukuri, and Srinivas Tadepalli.
\newblock Automotive crash dynamics modeling accelerated with machine learning.
\newblock SAE Technical Paper 2026-01-0568, SAE International,
  2026{\natexlab{a}}.
\newblock \href{https://arxiv.org/pdf/2510.15201}{PDF} (arXiv:2510.15201,
  version 3).

\bibitem[Akhare et~al.(2026)Akhare, Nabian, Adams, Chavare, and
  Choudhry]{akhare2026crash}
Deepak Akhare, Mohammad~Amin Nabian, Corey Adams, Sudeep Chavare, and Sanjay
  Choudhry.
\newblock High-fidelity industrial crash dynamics prediction via geometry-aware
  operator learning with memory-efficient low-rank attention.
\newblock \emph{arXiv preprint arXiv:2605.27758}, 2026.
\newblock \href{https://arxiv.org/pdf/2605.27758}{PDF} (arXiv:2605.27758,
  version 1).

\bibitem[Holzschuh et~al.(2026)Holzschuh, Diaconu, Dreze, Serrano, Marchenko,
  Stadlbauer, Hern{\'a}ndez, et~al.]{holzschuh2026crashtral}
Benjamin Holzschuh, Cristiana Diaconu, Yann Dreze, Louis Serrano, Maria
  Marchenko, Bernhard Stadlbauer, Quercus Hern{\'a}ndez, et~al.
\newblock {Crashtral}: A foundation model for full-vehicle crash simulation.
\newblock \emph{arXiv preprint arXiv:2612.04257}, 2026.
\newblock \href{https://arxiv.org/pdf/2612.04257}{PDF} (arXiv:2612.04257,
  version 1).

\bibitem[Fang et~al.(2005)Fang, Rais-Rohani, Liu, and
  Horstemeyer]{fang2005metamodeling}
H.~Fang, M.~Rais-Rohani, Z.~Liu, and M.~F. Horstemeyer.
\newblock A comparative study of metamodeling methods for multiobjective
  crashworthiness optimization.
\newblock \emph{Computers \& Structures}, 83\penalty0 (25--26):\penalty0
  2121--2136, 2005.
\newblock \doi{10.1016/j.compstruc.2005.02.025}.

\bibitem[Kohar et~al.(2021)Kohar, Greve, Eller, Connolly, and
  Inal]{kohar2021crash}
Christopher~P. Kohar, Lars Greve, Tom~K. Eller, Daniel~S. Connolly, and Kaan
  Inal.
\newblock A machine learning framework for accelerating the design process
  using {CAE} simulations: An application to finite element analysis in
  structural crashworthiness.
\newblock \emph{Computer Methods in Applied Mechanics and Engineering},
  385:\penalty0 114008, 2021.
\newblock \doi{10.1016/j.cma.2021.114008}.

\bibitem[Lu et~al.(2019)Lu, Jin, and Karniadakis]{lu2021deeponet}
Lu~Lu, Pengzhan Jin, and George~Em Karniadakis.
\newblock {DeepONet}: Learning nonlinear operators for identifying differential
  equations based on the universal approximation theorem of operators.
\newblock \emph{arXiv preprint arXiv:1910.03193}, 2019.
\newblock \href{https://arxiv.org/pdf/1910.03193}{PDF} (arXiv:1910.03193,
  version 3).

\bibitem[Li et~al.(2021)Li, Kovachki, Azizzadenesheli, Liu, Bhattacharya,
  Stuart, and Anandkumar]{li2021fno}
Zongyi Li, Nikola Kovachki, Kamyar Azizzadenesheli, Burigede Liu, Kaushik
  Bhattacharya, Andrew Stuart, and Anima Anandkumar.
\newblock Fourier neural operator for parametric partial differential
  equations.
\newblock In \emph{International Conference on Learning Representations
  (ICLR)}, 2021.
\newblock \href{https://arxiv.org/pdf/2010.08895}{PDF} (arXiv:2010.08895,
  version 3).

\bibitem[Wu et~al.(2024)Wu, Luo, Wang, Wang, and Long]{wu2024transolver}
Haixu Wu, Huakun Luo, Haowen Wang, Jianmin Wang, and Mingsheng Long.
\newblock Transolver: A fast transformer solver for {PDEs} on general
  geometries.
\newblock In \emph{Proceedings of the 41st International Conference on Machine
  Learning (ICML)}, volume 235 of \emph{Proceedings of Machine Learning
  Research}, pages 53681--53705, 2024.
\newblock \href{https://arxiv.org/pdf/2402.02366}{PDF} (arXiv:2402.02366,
  version 2).

\bibitem[Adams et~al.(2025)Adams, Ranade, Nidhan, Nabian, Akhare, Cherukuri,
  and Choudhry]{adams2025geotransolver}
Corey Adams, Rishikesh Ranade, Sheel Nidhan, Mohammad~Amin Nabian, Deepak
  Akhare, Ram Cherukuri, and Sanjay Choudhry.
\newblock {GeoTransolver}: Learning physics on irregular domains using
  multi-scale geometry aware physics attention transformer.
\newblock \emph{arXiv preprint arXiv:2512.20399}, 2025.
\newblock \href{https://arxiv.org/pdf/2512.20399}{PDF} (arXiv:2512.20399,
  version 3).

\bibitem[Puri et~al.(2025)Puri, Joglekar, Bandreddi, Ferguson, Chen, Zhang, and
  Kara]{puri2025flare}
Vedant Puri, Aditya Joglekar, Sri Datta~Ganesh Bandreddi, Kevin Ferguson,
  Yu-hsuan Chen, Yongjie~Jessica Zhang, and Levent~Burak Kara.
\newblock {FLARE}: Fast low-rank attention routing engine.
\newblock \emph{arXiv preprint arXiv:2508.12594}, 2025.
\newblock \href{https://arxiv.org/pdf/2508.12594}{PDF} (arXiv:2508.12594,
  version 3).

\bibitem[Elrefaie et~al.(2026)Elrefaie, Shu, Klenk, and
  Ahmed]{elrefaie2026carcrashnet}
Mohamed Elrefaie, Dule Shu, Matt Klenk, and Faez Ahmed.
\newblock {CarCrashNet}: A large-scale dataset and hierarchical neural solver
  for data-driven structural crash simulation.
\newblock \emph{arXiv preprint arXiv:2605.07098}, 2026.
\newblock \href{https://arxiv.org/pdf/2605.07098}{PDF} (arXiv:2605.07098,
  version 2).

\bibitem[Li et~al.(2026{\natexlab{a}})Li, Lehrer, Zhao, Zhou, Stocker, Pfaff,
  Wagner, and Li]{li2026maskmorph}
Haoran Li, Tobias Lehrer, Yingxue Zhao, Haosu Zhou, Philipp Stocker, Tobias
  Pfaff, Marcus Wagner, and Nan Li.
\newblock {Mask-Morph Graph U-Net}: A generalisable mesh-based surrogate for
  crashworthiness field prediction under large geometric variation.
\newblock \emph{arXiv preprint arXiv:2605.15231}, 2026{\natexlab{a}}.
\newblock \href{https://arxiv.org/pdf/2605.15231}{PDF} (arXiv:2605.15231,
  version 2).

\bibitem[Battaglia et~al.(2018)Battaglia, Hamrick, Bapst, Sanchez-Gonzalez,
  Zambaldi, Malinowski, Tacchetti, Raposo, Santoro, Faulkner, Gulcehre, Song,
  Ballard, Gilmer, Dahl, Vaswani, Allen, Nash, Langston, Dyer, Heess, Wierstra,
  Kohli, Botvinick, Vinyals, Li, and Pascanu]{battaglia2018relational}
Peter~W. Battaglia, Jessica~B. Hamrick, Victor Bapst, Alvaro Sanchez-Gonzalez,
  Vinicius Zambaldi, Mateusz Malinowski, Andrea Tacchetti, David Raposo, Adam
  Santoro, Ryan Faulkner, Caglar Gulcehre, Francis Song, Andrew Ballard, Justin
  Gilmer, George Dahl, Ashish Vaswani, Kelsey Allen, Charles Nash, Victoria
  Langston, Chris Dyer, Nicolas Heess, Daan Wierstra, Pushmeet Kohli, Matt
  Botvinick, Oriol Vinyals, Yujia Li, and Razvan Pascanu.
\newblock Relational inductive biases, deep learning, and graph networks.
\newblock \emph{arXiv preprint arXiv:1806.01261}, 2018.
\newblock \href{https://arxiv.org/pdf/1806.01261}{PDF} (arXiv:1806.01261,
  version 3).

\bibitem[Sanchez-Gonzalez et~al.(2020)Sanchez-Gonzalez, Godwin, Pfaff, Ying,
  Leskovec, and Battaglia]{sanchezgonzalez2020learning}
Alvaro Sanchez-Gonzalez, Jonathan Godwin, Tobias Pfaff, Rex Ying, Jure
  Leskovec, and Peter~W. Battaglia.
\newblock Learning to simulate complex physics with graph networks.
\newblock In \emph{Proceedings of the 37th International Conference on Machine
  Learning (ICML)}, volume 119 of \emph{Proceedings of Machine Learning
  Research}, pages 8459--8468, 2020.
\newblock \href{https://arxiv.org/pdf/2002.09405}{PDF} (arXiv:2002.09405,
  version 2).

\bibitem[Pfaff et~al.(2021)Pfaff, Fortunato, Sanchez-Gonzalez, and
  Battaglia]{pfaff2021learning}
Tobias Pfaff, Meire Fortunato, Alvaro Sanchez-Gonzalez, and Peter~W. Battaglia.
\newblock Learning mesh-based simulation with graph networks.
\newblock In \emph{International Conference on Learning Representations
  (ICLR)}, 2021.
\newblock \href{https://arxiv.org/pdf/2010.03409}{PDF} (arXiv:2010.03409,
  version 4).

\bibitem[Iparraguirre et~al.(2026)Iparraguirre, Alfaro, Gonz{\'a}lez, and
  Cueto]{iparraguirre2026mgnt}
Mikel~M. Iparraguirre, Iciar Alfaro, David Gonz{\'a}lez, and El{\'i}as Cueto.
\newblock {MeshGraphNet-Transformer}: Scalable mesh-based learned simulation
  for solid mechanics.
\newblock \emph{arXiv preprint arXiv:2601.23177}, 2026.
\newblock \doi{10.48550/arXiv.2601.23177}.
\newblock \href{https://arxiv.org/pdf/2601.23177}{PDF} (arXiv:2601.23177,
  version 4).

\bibitem[Allen et~al.(2023)Allen, Rubanova, Lopez-Guevara, Whitney,
  Sanchez-Gonzalez, Battaglia, and Pfaff]{allen2023fignet}
Kelsey~R. Allen, Yulia Rubanova, Tatiana Lopez-Guevara, William Whitney, Alvaro
  Sanchez-Gonzalez, Peter Battaglia, and Tobias Pfaff.
\newblock Learning rigid dynamics with face interaction graph networks.
\newblock In \emph{International Conference on Learning Representations
  (ICLR)}, 2023.
\newblock \href{https://arxiv.org/pdf/2212.03574}{PDF} (arXiv:2212.03574,
  version 1).

\bibitem[Yu et~al.(2024)Yu, Choi, Cho, Lee, Kim, Chang, Woo, Kim, Lee, Yang,
  Yoon, and Park]{yu2024hcmt}
Youn-Yeol Yu, Jeongwhan Choi, Woojin Cho, Kookjin Lee, Nayong Kim, Kiseok
  Chang, Chang-Seung Woo, Ilho Kim, Seok-Woo Lee, Joon-Young Yang, Sooyoung
  Yoon, and Noseong Park.
\newblock Learning flexible body collision dynamics with hierarchical contact
  mesh transformer.
\newblock In \emph{International Conference on Learning Representations
  (ICLR)}, 2024.
\newblock \href{https://arxiv.org/pdf/2312.12467}{PDF} (arXiv:2312.12467,
  version 3).

\bibitem[Curtosi et~al.(2026)Curtosi, Ruiz~Ruiz, Cavaliere, and
  Larr{\'a}yoz~Izcara]{curtosi2026crash}
Gabriel Curtosi, Carlos~Manuel Ruiz~Ruiz, Fabiola Cavaliere, and Xabier
  Larr{\'a}yoz~Izcara.
\newblock Crash assessment via mesh-based graph neural networks and
  physics-aware attention.
\newblock \emph{arXiv preprint arXiv:2605.11784}, 2026.
\newblock \href{https://arxiv.org/pdf/2605.11784}{PDF} (arXiv:2605.11784,
  version 1).

\bibitem[Mozaffar et~al.(2019)Mozaffar, Bostanabad, Chen, Ehmann, Cao, and
  Bessa]{mozaffar2019plasticity}
M.~Mozaffar, R.~Bostanabad, W.~Chen, K.~Ehmann, J.~Cao, and M.~A. Bessa.
\newblock Deep learning predicts path-dependent plasticity.
\newblock \emph{Proceedings of the National Academy of Sciences}, 116\penalty0
  (52):\penalty0 26414--26420, 2019.
\newblock \doi{10.1073/pnas.1911815116}.
\newblock \href{https://www.pnas.org/doi/pdf/10.1073/pnas.1911815116}{PDF}.

\bibitem[Bakhshan et~al.(2026)Bakhshan, Farshbaf, Ramirez~Machado,
  Rastellini~Canela, and Carbonell]{bakhshan2026plasticity}
Hadi Bakhshan, Sima Farshbaf, Junior Ramirez~Machado, Fernando
  Rastellini~Canela, and Josep~Maria Carbonell.
\newblock {AI} meets plasticity: A comprehensive survey.
\newblock \emph{arXiv preprint arXiv:2602.01215}, 2026.
\newblock \href{https://arxiv.org/pdf/2602.01215}{PDF} (arXiv:2602.01215,
  version 1).

\bibitem[Tao et~al.(2025)Tao, Feng, Sun, Zhu, and Liu]{tao2025ladeep}
Shilong Tao, Zhe Feng, Haonan Sun, Zhanxing Zhu, and Yunhuai Liu.
\newblock {LaDEEP}: A deep learning-based surrogate model for large deformation
  of elastic-plastic solids.
\newblock In \emph{Proceedings of the 31st ACM SIGKDD Conference on Knowledge
  Discovery and Data Mining (KDD)}, pages 4901--4912, 2025.
\newblock \doi{10.1145/3711896.3737238}.
\newblock \href{https://arxiv.org/pdf/2506.06001}{PDF} (arXiv:2506.06001,
  version 1).

\bibitem[Bengio et~al.(2015)Bengio, Vinyals, Jaitly, and
  Shazeer]{bengio2015scheduled}
Samy Bengio, Oriol Vinyals, Navdeep Jaitly, and Noam Shazeer.
\newblock Scheduled sampling for sequence prediction with recurrent neural
  networks.
\newblock In \emph{Advances in Neural Information Processing Systems},
  volume~28, 2015.
\newblock \href{https://arxiv.org/pdf/1506.03099}{PDF} (arXiv:1506.03099,
  version 3).

\bibitem[Brandstetter et~al.(2022)Brandstetter, Worrall, and
  Welling]{brandstetter2022message}
Johannes Brandstetter, Daniel~E. Worrall, and Max Welling.
\newblock Message passing neural {PDE} solvers.
\newblock In \emph{International Conference on Learning Representations
  (ICLR)}, 2022.
\newblock \href{https://arxiv.org/pdf/2202.03376}{PDF} (arXiv:2202.03376,
  version 3).

\bibitem[List et~al.(2022)List, Chen, and Thuerey]{list2022turbulence}
Bj{\"o}rn List, Li-Wei Chen, and Nils Thuerey.
\newblock Learned turbulence modelling with differentiable fluid solvers:
  physics-based loss functions and optimisation horizons.
\newblock \emph{Journal of Fluid Mechanics}, 949:\penalty0 A25, 2022.
\newblock \doi{10.1017/jfm.2022.738}.
\newblock \href{https://arxiv.org/pdf/2202.06988}{PDF} (arXiv:2202.06988,
  version 2).

\bibitem[List et~al.(2025)List, Chen, Bali, and Thuerey]{list2025unrolled}
Bjoern List, Li-Wei Chen, Kartik Bali, and Nils Thuerey.
\newblock Differentiability in unrolled training of neural physics simulators
  on transient dynamics.
\newblock \emph{Computer Methods in Applied Mechanics and Engineering},
  433:\penalty0 117441, 2025.
\newblock \doi{10.1016/j.cma.2024.117441}.
\newblock \href{https://arxiv.org/pdf/2402.12971}{PDF} (arXiv:2402.12971,
  version 2).

\bibitem[Lam et~al.(2023)Lam, Sanchez-Gonzalez, Willson, Wirnsberger,
  Fortunato, Alet, Ravuri, Ewalds, Eaton-Rosen, Hu, Merose, Hoyer, Holland,
  Vinyals, Stott, Pritzel, Mohamed, and Battaglia]{lam2023graphcast}
Remi Lam, Alvaro Sanchez-Gonzalez, Matthew Willson, Peter Wirnsberger, Meire
  Fortunato, Ferran Alet, Suman Ravuri, Timo Ewalds, Zach Eaton-Rosen, Weihua
  Hu, Alexander Merose, Stephan Hoyer, George Holland, Oriol Vinyals, Jacklynn
  Stott, Alexander Pritzel, Shakir Mohamed, and Peter Battaglia.
\newblock Learning skillful medium-range global weather forecasting.
\newblock \emph{Science}, 382\penalty0 (6677):\penalty0 1416--1421, 2023.
\newblock \doi{10.1126/science.adi2336}.
\newblock \href{https://arxiv.org/pdf/2212.12794}{PDF} (arXiv:2212.12794,
  version 2).

\bibitem[Fortunato et~al.(2022)Fortunato, Pfaff, Wirnsberger, Pritzel, and
  Battaglia]{fortunato2022multiscale}
Meire Fortunato, Tobias Pfaff, Peter Wirnsberger, Alexander Pritzel, and Peter
  Battaglia.
\newblock {MultiScale MeshGraphNets}.
\newblock In \emph{2nd AI4Science Workshop at the 39th International Conference
  on Machine Learning (ICML)}, 2022.
\newblock \href{https://arxiv.org/pdf/2210.00612}{PDF} (arXiv:2210.00612,
  version 1).

\bibitem[Tes{\'a}n et~al.(2026)Tes{\'a}n, Iparraguirre, Gonz{\'a}lez, Martins,
  and Cueto]{tesan2026underreaching}
L.~Tes{\'a}n, M.~M. Iparraguirre, D.~Gonz{\'a}lez, P.~Martins, and E.~Cueto.
\newblock On the under-reaching phenomenon in message passing neural {PDE}
  solvers: revisiting the {CFL} condition.
\newblock \emph{Computer Methods in Applied Mechanics and Engineering},
  449:\penalty0 118476, 2026.
\newblock \doi{10.1016/j.cma.2025.118476}.
\newblock \href{https://arxiv.org/pdf/2507.08861}{PDF} (arXiv:2507.08861,
  version 1).

\bibitem[Lippe et~al.(2023)Lippe, Veeling, Perdikaris, Turner, and
  Brandstetter]{lippe2023pderefiner}
Phillip Lippe, Bastiaan~S. Veeling, Paris Perdikaris, Richard~E. Turner, and
  Johannes Brandstetter.
\newblock {PDE-Refiner}: Achieving accurate long rollouts with neural {PDE}
  solvers.
\newblock In \emph{Advances in Neural Information Processing Systems},
  volume~36, pages 67398--67433, 2023.
\newblock \href{https://arxiv.org/pdf/2308.05732}{PDF} (arXiv:2308.05732,
  version 2).

\bibitem[Li et~al.(2026{\natexlab{b}})Li, Zhao, Zhou, Pfaff, and
  Li]{li2026regunet}
Haoran Li, Yingxue Zhao, Haosu Zhou, Tobias Pfaff, and Nan Li.
\newblock A graph neural network surrogate model for mesh-based crashworthiness
  prediction of vehicle panel components.
\newblock \emph{Results in Engineering}, 30:\penalty0 110925,
  2026{\natexlab{b}}.
\newblock \doi{10.1016/j.rineng.2026.110925}.
\newblock \href{https://arxiv.org/pdf/2503.17386}{PDF} (arXiv:2503.17386,
  version 2).

\bibitem[Li et~al.(2026{\natexlab{c}})Li, Zhao, Zhou, Ziane, Culiere, Pfaff,
  and Li]{li2026batno}
Haoran Li, Yingxue Zhao, Haosu Zhou, Mustapha Ziane, Pierre Culiere, Tobias
  Pfaff, and Nan Li.
\newblock {BAT-NO}: A boundary-condition-aware transformer neural operator for
  crashworthiness prediction of vehicle components.
\newblock \emph{arXiv preprint arXiv:2610.03854}, 2026{\natexlab{c}}.
\newblock \href{https://arxiv.org/pdf/2610.03854}{PDF} (arXiv:2610.03854,
  version 1).

\bibitem[{NVIDIA}(2026{\natexlab{a}})]{nvidia_physicsnemo_example}
{NVIDIA}.
\newblock {PhysicsNeMo}: crash example, {README} and configurations.
\newblock
  \url{https://github.com/NVIDIA/physicsnemo/tree/22bb35e/examples/structural_mechanics/crash},
  2026{\natexlab{a}}.
\newblock Apache License 2.0; commit 22bb35e of 6 November 2026.

\bibitem[{NVIDIA}(2026{\natexlab{b}})]{nvidia_physicsnemo_openradioss}
{NVIDIA}.
\newblock {PhysicsNeMo}: {OpenRadioss} dataset generation recipe (bumper beam).
\newblock
  \url{https://github.com/NVIDIA/physicsnemo/tree/22bb35e/examples/structural_mechanics/openradioss_dataset_gen},
  2026{\natexlab{b}}.
\newblock Apache License 2.0; commit 22bb35e of 6 November 2026.

\bibitem[{Altair Engineering Inc.}(2022)]{altair2022bumperbeam}
{Altair Engineering Inc.}
\newblock {OpenRadioss} example: Bumper beam.
\newblock Starter and engine deck, CC BY-NC 4.0, published on the {OpenRadioss}
  wiki,
  \url{https://openradioss.atlassian.net/wiki/spaces/OPENRADIOSS/pages/11075585/Bumper+Beam},
  2022.
\newblock No longer accessible on 8 December 2026; the decks of every run of
  the dataset of this work are adaptations of these decks and keep their
  copyright notice.

\bibitem[Stocker(2026{\natexlab{a}})]{stocker_openradioss_bumperbeam_doe135_2026}
Felix Stocker.
\newblock {OpenRadioss} bumper beam {DoE} (135 runs).
\newblock
  \url{https://huggingface.co/datasets/stofe94/OpenRadioss-BumperBeam-DoE135},
  2026{\natexlab{a}}.
\newblock Bumper Beam model (C) 2022 Altair Engineering Inc., CC BY-NC 4.0;
  revision 1e6c76a of 3 December 2026.

\bibitem[Allen et~al.(2022)Allen, Lopez-Guevara, Rubanova, Stachenfeld,
  Sanchez-Gonzalez, Battaglia, and Pfaff]{allen2022contact}
Kelsey~R. Allen, Tatiana Lopez-Guevara, Yulia Rubanova, Kimberly Stachenfeld,
  Alvaro Sanchez-Gonzalez, Peter Battaglia, and Tobias Pfaff.
\newblock Graph network simulators can learn discontinuous, rigid contact
  dynamics.
\newblock In \emph{Proceedings of the 6th Conference on Robot Learning (CoRL)},
  volume 205 of \emph{Proceedings of Machine Learning Research}, pages
  1157--1167, 2022.
\newblock \href{https://proceedings.mlr.press/v205/allen23a/allen23a.pdf}{PDF}.

\bibitem[Stocker(2026{\natexlab{b}})]{stocker_crashdefnet_2026}
Felix Stocker.
\newblock {CrashDefNet}: Graph neural network surrogates for crash simulation.
\newblock Software, version 1.2.0,
  \url{https://github.com/stofe94/crash-def-net}, 2026{\natexlab{b}}.

\bibitem[Luo et~al.(2025)Luo, Wu, Zhou, Xing, Di, Wang, and
  Long]{luo2025transolverpp}
Huakun Luo, Haixu Wu, Hang Zhou, Lanxiang Xing, Yichen Di, Jianmin Wang, and
  Mingsheng Long.
\newblock {Transolver++}: An accurate neural solver for {PDEs} on million-scale
  geometries.
\newblock In \emph{Proceedings of the 42nd International Conference on Machine
  Learning (ICML)}, volume 267 of \emph{Proceedings of Machine Learning
  Research}, pages 41432--41449, 2025.
\newblock \href{https://arxiv.org/pdf/2502.02414}{PDF} (arXiv:2502.02414,
  version 2).

\bibitem[Vaswani et~al.(2017)Vaswani, Shazeer, Parmar, Uszkoreit, Jones, Gomez,
  Kaiser, and Polosukhin]{vaswani2017attention}
Ashish Vaswani, Noam Shazeer, Niki Parmar, Jakob Uszkoreit, Llion Jones,
  Aidan~N. Gomez, {\L}ukasz Kaiser, and Illia Polosukhin.
\newblock Attention is all you need.
\newblock In \emph{Advances in Neural Information Processing Systems},
  volume~30, pages 5998--6008, 2017.
\newblock \href{https://arxiv.org/pdf/1706.03762}{PDF} (arXiv:1706.03762,
  version 7).

\bibitem[Robertson et~al.(2026)Robertson, Lenau, Shimanek, Jasperson, Oommen,
  Damm, Garikipati, and Dingreville]{robertson2026latent}
Andreas~E. Robertson, Ashley~T. Lenau, John~D. Shimanek, Benjamin~A. Jasperson,
  Vivek Oommen, David~L. Damm, Krishna Garikipati, and R{\'e}mi Dingreville.
\newblock Beyond compression: Training latent representations for stable
  long-horizon rollout in neural surrogate solvers.
\newblock \emph{arXiv preprint arXiv:2609.30198}, 2026.
\newblock \href{https://arxiv.org/pdf/2609.30198}{PDF} (arXiv:2609.30198,
  version 1).

\bibitem[Chen et~al.(2016)Chen, Xu, Zhang, and Guestrin]{chen2016sublinear}
Tianqi Chen, Bing Xu, Chiyuan Zhang, and Carlos Guestrin.
\newblock Training deep nets with sublinear memory cost.
\newblock \emph{arXiv preprint arXiv:1604.06174}, 2016.
\newblock \href{https://arxiv.org/pdf/1604.06174}{PDF} (arXiv:1604.06174,
  version 2).

\bibitem[{NVIDIA}(2026{\natexlab{c}})]{nvidia_physicsnemo_crash}
{NVIDIA}.
\newblock {PhysicsNeMo}: crash example, evaluation script.
\newblock
  \url{https://github.com/NVIDIA/physicsnemo/blob/22bb35e/examples/structural_mechanics/crash/post_processing/compute_l2_error.py},
  2026{\natexlab{c}}.
\newblock Apache License 2.0; commit 22bb35e of 6 November 2026.

\bibitem[Nabian et~al.(2026{\natexlab{b}})Nabian, Matveev, Ataei, Ranade,
  Ghasemi, Shokar, Wheater, Thakar, McDevitt, and Choudhry]{nabian2026deformer}
Mohammad~Amin Nabian, Albert Matveev, Mohammadmehdi Ataei, Rishikesh Ranade,
  Abouzar Ghasemi, Ira Shokar, David Wheater, Shamal Thakar, Todd McDevitt, and
  Sanjay Choudhry.
\newblock {DeFormer}: Deformation transformers with contact-aware local
  corrections for full-vehicle crash simulation.
\newblock \emph{arXiv preprint arXiv:2612.13879}, 2026{\natexlab{b}}.
\newblock \href{https://arxiv.org/pdf/2612.13879}{PDF} (arXiv:2612.13879,
  version 1).

\bibitem[Nabian et~al.(2024)Nabian, Liu, Ranade, and
  Choudhry]{nabian2024xmeshgraphnet}
Mohammad~Amin Nabian, Chang Liu, Rishikesh Ranade, and Sanjay Choudhry.
\newblock {X-MeshGraphNet}: Scalable multi-scale graph neural networks for
  physics simulation.
\newblock \emph{arXiv preprint arXiv:2411.17164}, 2024.
\newblock \href{https://arxiv.org/pdf/2411.17164}{PDF} (arXiv:2411.17164,
  version 2).

\bibitem[Barwey et~al.(2024)Barwey, Balin, Lusch, Patel, Balakrishnan, Pal,
  Maulik, and Vishwanath]{barwey2024consistent}
Shivam Barwey, Riccardo Balin, Bethany Lusch, Saumil Patel, Ramesh
  Balakrishnan, Pinaki Pal, Romit Maulik, and Venkatram Vishwanath.
\newblock Scalable and consistent graph neural networks for distributed
  mesh-based data-driven modeling.
\newblock In \emph{SC24-W: Workshops of the International Conference for High
  Performance Computing, Networking, Storage and Analysis}, pages 1058--1070,
  2024.
\newblock \doi{10.1109/SCW63240.2024.00146}.
\newblock \href{https://arxiv.org/pdf/2410.01657}{PDF} (arXiv:2410.01657,
  version 1).

\bibitem[{OpenCourant}(2026)]{opencourant2026}
{OpenCourant}.
\newblock {OpenCourant}: open-source explicit finite element solver.
\newblock \url{https://github.com/OpenCourant/OpenCourant}, 2026.
\newblock GNU AGPL v3; README at commit b86362f of 19 November 2026, accessed 4
  December 2026.

\end{thebibliography}
